\pdfoutput=1
\documentclass[11pt]{article}
\usepackage[letterpaper,margin=1in]{geometry}
\usepackage[T1]{fontenc}
\usepackage{lmodern}
\usepackage{natbib}
\setcitestyle{authoryear,round,citesep={;},aysep={,},yysep={;}}
\usepackage{authblk}

\usepackage[utf8]{inputenc}
\usepackage{microtype}
\usepackage{amsmath,amssymb,bm}
\usepackage{graphicx}
\usepackage{booktabs}
\usepackage{multirow}
\usepackage{siunitx}
\usepackage{xcolor}
\usepackage{subcaption}
\usepackage{algorithm}
\usepackage{algpseudocode}

\usepackage{tikz}
\usetikzlibrary{positioning,arrows.meta,fit,backgrounds,calc,shapes.geometric}
\usepackage{pgfplots}
\pgfplotsset{compat=1.18}
\usepackage[colorlinks=true,linkcolor=blue!50!black,citecolor=blue!50!black,urlcolor=blue!50!black]{hyperref}
\usepackage[capitalise,noabbrev]{cleveref}

\newcommand{\GeoCostTrain}{2.9}
\newcommand{\GeoCostHeldout}{0.0}

\newcommand{\CompressMin}{11}
\newcommand{\CompressMax}{27}

\newcommand{\GaotRatio}{4.1}
\newcommand{\GaotCount}{14}

\newcommand{\GaotBRatio}{3.1}

\newcommand{\GaotNRatio}{3.0}

\newcommand{\GeoAccShapesMin}{0.094}
\newcommand{\GeoAccShapesMax}{0.111}

\newcommand{\GeoBitsShapesMin}{2.3}
\newcommand{\GeoBitsShapesMax}{2.6}
\newcommand{\GeoAccSW}{0.026}
\newcommand{\GeoAccDN}{0.096}
\newcommand{\GeoAccCRM}{0.132}
\newcommand{\CodesUsedMin}{2{,}873}
\newcommand{\CodesUsedMax}{8{,}191}
\newcommand{\LevelsUsedMin}{259}
\newcommand{\LevelsUsedMax}{1{,}022}
\newcommand{\TokenEntropyMin}{12.1}
\newcommand{\TokenEntropyMax}{20.6}

\newcommand{\SPCount}{28}
\newcommand{\SPWins}{25}
\newcommand{\SPRatioTrain}{1.6}
\newcommand{\SPRatioHeldout}{2.0}
\newcommand{\SPBypassRatio}{1.8}

\newcommand{\SPContRatio}{1.6}
\newcommand{\SPContWins}{25}

\newcommand{\GeoMainGpccRatio}{3.3}
\newcommand{\GeoMainDracoRatio}{8.9}
\newcommand{\TsCount}{28}
\newcommand{\TsMeanCodeMax}{0.5}
\newcommand{\TsStdAmpMax}{1.7}
\newcommand{\TsMeanAmpMin}{1.9}
\newcommand{\TsStdCodeMin}{1.9}
\newcommand{\TsCorrMeanMin}{0.97}
\newcommand{\TsCorrStdMin}{0.99}
\newcommand{\TsRMeanAmpMed}{0.97}
\newcommand{\TsRStdCodeMed}{0.98}
\newcommand{\TsRMeanCodeMed}{0.04}
\newcommand{\TsRStdAmpMed}{0.16}
\newcommand{\InrCount}{24}

\newcommand{\InrFtOptWins}{19}
\newcommand{\InrFtOptFaster}{14}

\newcommand{\InrAriTimeMin}{5.3\,ms}
\newcommand{\InrAriTimeMax}{1.6\,s}
\newcommand{\InrSirenTimeMin}{21}
\newcommand{\InrSirenTimeMax}{166}
\newcommand{\InrSpeedupMin}{46}
\newcommand{\InrSpeedupMax}{8{,}080}

\newcommand{\InrShortRatioMin}{1.4}
\newcommand{\InrShortRatioMax}{7.3}
\newcommand{\InrMatchPreMin}{0.7}
\newcommand{\InrMatchPreMax}{26}
\newcommand{\InrMatchPreRatioMin}{10}
\newcommand{\InrMatchPreRatioMax}{280}

\newcommand{\InrOptTimeTwoMin}{2.0\,s}
\newcommand{\InrOptTimeTwoMax}{11\,s}
\newcommand{\InrOptTimeThreeMin}{37\,s}
\newcommand{\InrOptTimeThreeMax}{19\,min}
\newcommand{\InrOptSlowMax}{14}

\newcommand{\InrOptRatioCNS}{2.07}

\newcommand{\InrFtFullCNS}{0.395}
\newcommand{\InrFtSampleFullCNS}{0.213}

\newcommand{\InrOptRatioGCERT}{1.10}

\newcommand{\InrOptRatioHeat}{1.08}

\newcommand{\InrFtFullHeat}{0.432}
\newcommand{\InrFtSampleFullHeat}{0.391}

\newcommand{\InrOptRatioSuperWing}{3.43}

\newcommand{\InrCoinBeatsPre}{9}
\newcommand{\InrSampleCount}{12}
\newcommand{\InrSampleNoWorse}{12}

\newcommand{\InrSharpCount}{12}
\newcommand{\InrNewHeldCount}{6}
\newcommand{\InrBetaCut}{2.5}
\newcommand{\InrTiePct}{3}

\newcommand{\InrPreSiren}{14}
\newcommand{\InrFtAri}{11}
\newcommand{\InrFtTie}{3}
\newcommand{\InrFtSiren}{10}

\newcommand{\InrRoughCount}{13}
\newcommand{\InrRoughAri}{11}

\newcommand{\InrSmoothCount}{4}

\newcommand{\InrPointCount}{7}

\newcommand{\InrPointSiren}{6}
\newcommand{\InrPointWarp}{5}

\newcommand{\InrBetaPointMax}{2.4}
\newcommand{\InrFtWinMax}{5.8}
\newcommand{\InrFtLossMax}{8.3}

\newcommand{\EeItems}{23}
\newcommand{\EeBitsMin}{8.4}
\newcommand{\EeBitsMax}{10.5}
\newcommand{\EeRatioMin}{21}
\newcommand{\EeRatioMax}{25}
\newcommand{\EeRatioEcMin}{25}
\newcommand{\EeRatioEcMax}{30}
\newcommand{\EeRatioAllMin}{18}
\newcommand{\EeRatioAllMax}{27}

\newcommand{\EePointsRatioMin}{1.9}
\newcommand{\EePointsRatioMax}{2.2}
\newcommand{\EeFieldShareMin}{69}
\newcommand{\EeFieldShareMax}{74}
\newcommand{\EeGeoShareMin}{21}
\newcommand{\EeGeoShareMax}{26}
\newcommand{\EeSideShareMin}{4}
\newcommand{\EeSideShareMax}{5}

\newcommand{\EeCodecFactorMin}{2.9}
\newcommand{\EeCodecFactorMax}{7.2}
\newcommand{\EeCodecRatioMin}{9}
\newcommand{\EeCodecRatioMax}{19}
\newcommand{\EeErrDecodedMin}{1.9}
\newcommand{\EeErrDecodedMax}{4.3}
\newcommand{\EeErrTrueMin}{1.8}
\newcommand{\EeErrTrueMax}{3.6}
\newcommand{\EeErrAreaMin}{1.8}
\newcommand{\EeErrAreaMax}{4.1}

\newcommand{\EeGeoCostMin}{4}
\newcommand{\EeGeoCostMax}{21}
\newcommand{\EeOptDecodedMin}{27}
\newcommand{\EeOptDecodedMax}{37}
\newcommand{\EeOptStoredMin}{45}
\newcommand{\EeOptStoredMax}{60}
\newcommand{\EeFloorMin}{1.9}
\newcommand{\EeFloorMax}{4.1}
\newcommand{\EeNoCountsSW}{1.8}
\newcommand{\EeNoCountsCRM}{2.0}
\newcommand{\EeNoCountsDN}{1}

\newcommand{\GeoMainPcgcRatio}{3.3}
\newcommand{\GeoPcgcGainMin}{12}
\newcommand{\GeoPcgcGainMax}{21}

\newcommand{\GeoSirenOverOptMin}{1.4}
\newcommand{\GeoSirenOverOptMax}{7.5}
\newcommand{\GeoSirenOverEncMin}{1.1}
\newcommand{\GeoSirenOverEncMax}{5.4}

\newcommand{\GeoSirenBeatsCodec}{4}
\newcommand{\GeoSirenStrayMin}{0.06}
\newcommand{\GeoSirenStrayMax}{3.9}
\newcommand{\GeoAriStrayMax}{0.54}
\newcommand{\GeoRdEncABC}{2.8, 3.3 and 3.5}
\newcommand{\GeoRdEncThingi}{2.8, 3.2 and 3.7}
\newcommand{\GeoRdEncGSO}{2.5, 2.8 and 2.9}
\newcommand{\GeoRdEncSW}{8.9, 9.9 and 8.3}
\newcommand{\GeoRdEncDN}{1.9, 2.4 and 1.9}
\newcommand{\GeoRdEncCRM}{3.3, 3.6 and 3.0}
\newcommand{\GeoRdEncMin}{1.9}
\newcommand{\GeoRdEncMax}{9.9}
\newcommand{\GeoRdOptMin}{2.1}
\newcommand{\GeoRdOptMax}{14}
\newcommand{\GeoRdPtsEncMin}{0.9}
\newcommand{\GeoRdPtsEncMax}{1.8}
\newcommand{\GeoRdPtsOptMin}{1.3}
\newcommand{\GeoRdPtsOptMax}{3.0}
\newcommand{\GeoRdLearnedOptMin}{2.0}
\newcommand{\GeoRdLearnedOptMax}{14}
\newcommand{\GeoRdBitsMin}{1.1}
\newcommand{\GeoRdBitsMax}{5}
\newcommand{\GeoPcgcGainDN}{7}
\newcommand{\GeoPcgcLossSW}{75}

\newcommand{\TabNumDatasets}{29}
\newcommand{\TabNumHeldout}{7}
\newcommand{\TabCnnWins}{9}
\newcommand{\TabCnnCount}{11}
\newcommand{\TabSpWins}{26}
\newcommand{\TabSpCount}{29}

\newcommand{\TabFtGain}{17}
\newcommand{\TabSirenOverFt}{0.85}
\newcommand{\TabSirenWinsFt}{17}
\newcommand{\TabFtWinsSiren}{12}
\newcommand{\TabSirenCount}{29}
\newcommand{\TabOptWinsSiren}{19}

\newcommand{\CmbTimeRelSirenAll}{265}  %

\newcommand{\R}{\mathbb{R}}
\newcommand{\relLone}{\mathrm{rel}\text{-}L^1}

\title{\textbf{Ariadne}: Discrete Tokenization for the Physical Sciences on Arbitrary Domains}
\author[1,2]{Levi Lingsch}
\author[2,3]{Sepehr Mousavi}
\author[1,3]{Laura De Lorenzis}
\author[1,2]{Siddhartha Mishra}
\affil[1]{ETH AI Center, Zurich, Switzerland}
\affil[2]{Seminar for Applied Mathematics, ETH Zurich, Switzerland}
\affil[3]{Department of Mechanical and Process Engineering, ETH Zurich, Switzerland}
\date{}
\begin{document}
\maketitle

\begin{abstract}
Discrete tokens are widely known as the fundamental representation in next-token prediction models for language, image, and video generation. Simultaneously, they are highly compressed units of information. For scientific computing tasks, both properties are advantageous, enabling cost-efficient storage of simulation data as well as acting as representations for downstream learning tasks. Discrete tokens for scalar physical fields and numerical solutions to PDEs have recently been developed, but these rely on convolutions for regular grids. Much of the data in science and engineering, meanwhile, lies on unstructured meshes and point clouds, and contains geometry which is itself part of the data. To address this gap, we present \emph{Ariadne}, a discrete tokenizer for physical fields and geometries on arbitrary domains, generating tokens from a common vocabulary for data from many solvers and discretizations. Ariadne divides a sample into patches, refined according to the point density, and represents each patch with a 23-bit token. Tokens are decoded as neural fields which may be queried anywhere within the support of the patch. Surface geometries are defined by signed distance functions, where the surface itself is represented by the zero level set. One model is trained jointly on 22 datasets of 2D fields, 3D fields, surface fields, and 3 geometric shape datasets. We compare our approach against CNN-based tokenizers on \TabCnnCount{} datasets on regular grids and transformer-based tokenizers on \TabNumDatasets{} PDE datasets, where Ariadne is more accurate on \TabCnnWins{} and \TabSpWins{} of them, respectively. We also demonstrate that our discrete tokenizer is a competitive alternative to implicit neural representations, reconstructing with similar accuracy, while encoding $20\times$ to $8,000\times$ faster and into one vocabulary shared by all samples rather than one network per sample. On geometries, Ariadne reconstructs surfaces more accurately than both classical codecs and learned approaches at identical bit rates.  

\end{abstract}

\addtocontents{toc}{\protect\setcounter{tocdepth}{-1}}
\section{Introduction}
\label{sec:intro}

Modern foundation models in vision and language rely on a preprocessing step, known as tokenization, which converts the raw inputs into a highly compressed code before training a large processor for downstream tasks, such as text-to-image generation~\citep{ramesh2021dalle,chang2023muse,tian2024var,agarwal2025cosmos}. For image tokenization, creating these representations requires training a completely different model, generally an autoencoder, and rounding each latent embedding at the bottleneck layer to the nearest discrete code from a finite codebook~\citep{vandenoord2017vqvae,esser2021taming,mentzer2024fsq}. A tokenizer concurrently acts as a lossy compressor, with an exactly known number of bits per token, and defines the vocabulary from which a downstream model learns. Discreteness is the mechanism which enables both: the finite vocabulary significantly reduces the size of the latent representations, and the tokens may be modeled by next-token prediction algorithms with the same machinery as language or vision. 

Scientific computing applications such as weather reanalysis, magneto-hydrodynamics (MHD), and computational fluid dynamics can easily produce petabytes of data. Neural compression algorithms have the potential to significantly lower storage costs. Implicit neural representations (INRs) have been developed precisely for such tasks: PINC uses a physics-informed loss for gyrokinetic simulations of plasma turbulence~\citep{galletti2026pinc}; NeurComp for scalar fields on grids~\citep{lu2021neurcomp}; SIREN for general geometries and fields~\citep{sitzmann2020siren}. While accurate, INRs train a separate neural network for each field/geometry. This may take seconds for a small 2D field but hours for a large 3D field (\cref{app:inr}). Moreover, each sample is encoded into its own neural network, whose weights are a file rather than a representation that a downstream model can learn from. Recently, discrete tokenizers have been investigated for scalar physical fields, demonstrating the ability to accurately reconstruct such fields with similarly impressive compression rates~\citep{serrano2025zebra, lingsch2026phaedra}. Phaedra proposed a new quantization scheme using an \emph{amplitude} token to capture local average magnitude and a \emph{morphology} token to capture a normalized, local shape. This proved to be more suitable than standard image tokenizers for the heavy-tailed distributions of physics, but the model itself relies on the same convolutional backbone used by many image tokenizers. As much of the data in science and engineering lives on meshes refined at walls, shocks, and surfaces or in volume point clouds whose density may vary by orders of magnitude, grid-based convolutional neural networks (CNNs) are an unsuitable architecture for building a general-purpose tokenizer. 

\begin{figure}[!t]
  \centering
  \input{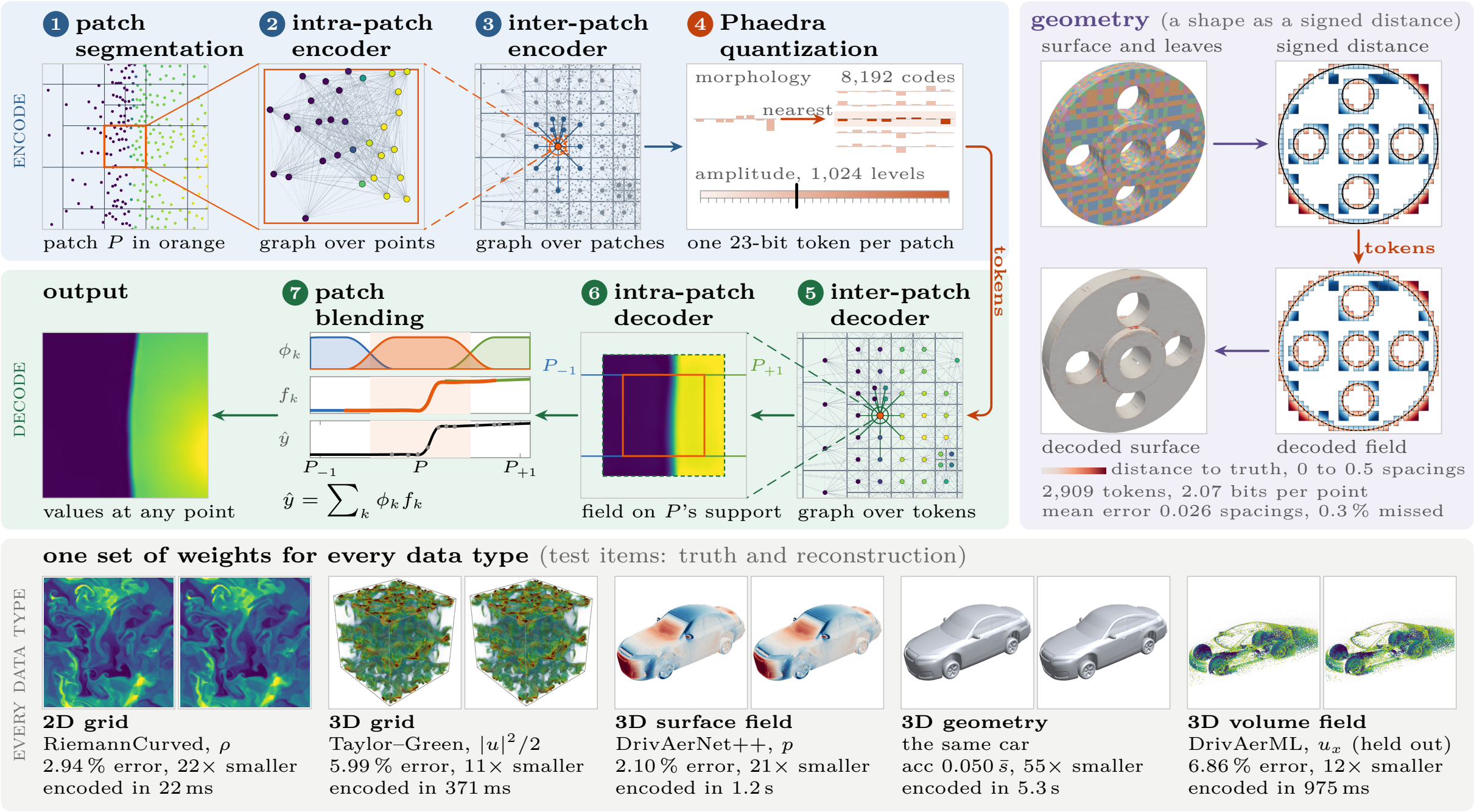}
  \caption[The Ariadne pipeline]{The Ariadne pipeline on a test sample of supersonic flow past a NACA 2412 airfoil
  (density at scattered points; patch $P$ in orange). \textbf{Encode}: \plBadge{encC}{1} the points are split into the
  leaves of an adaptive quadtree of at most 32 points (fixed blocks on grids); \plBadge{encC}{2} a graph network encodes
  each patch; \plBadge{encC}{3} messages pass between neighboring patches; \plBadge{quaC}{4} each patch becomes one
  23-bit token (8{,}192 morphologies $\times$ 1{,}024 amplitude levels). \textbf{Decode}: \plBadge{decC}{5} each token
  is read with its neighbors; \plBadge{decC}{6} a neural field evaluates the patch anywhere in its support (dashed), which overlaps the
  neighbors $P_{\pm1}$;
  \plBadge{decC}{7} along a line through $P_{-1}$, $P$ and $P_{+1}$, the weight $\phi_k=w_k/\sum_j w_j$ of each patch
  (top), one where the patch covers alone, multiplies its field $f_k$ (middle), and the products sum to one continuous
  field $\hat y$ (bottom; dots: the true values). \textbf{Geometry}: a flange from
  ABC~\citep{koch2019abc} (test set), coded as its signed distance with the same weights; the decoded surface is colored
  by its distance to the truth (right: a slice through the plate). \textbf{Bottom}: one test item per data type (truth,
  reconstruction) with its relative $L^1$ error, the compression of its tokens against single precision and the mean
  encoding time per sample of its dataset; the 3D geometry is the surface field's car as level-set tokens, with its decoded
  surface as it is (acc in median point spacings $\bar s$, compression against single-precision coordinates, encoding
  time of this item). DrivAerML is held out from training. Flange: Onshape Terms of Use; DrivAerML: CC~BY-SA~4.0.}
  \label{fig:pipeline}
\end{figure}

To address this gap, we introduce \emph{Ariadne}\footnote{In Greek mythology, Ariadne is the sister of Phaedra; her thread guided Theseus out of the labyrinth.}, a single discrete tokenizer for physical fields and geometries on arbitrary domains (\cref{fig:pipeline}). Our model adaptively decomposes a domain into patches, embeds each patch via graph neural networks (GNNs), tokenizes each patch embedding by a 13-bit morphology code and a 10-bit amplitude level, and decodes tokens as neural fields which may be queried anywhere inside their patch support. Our contributions are as follows:
\begin{itemize}
    \item One architecture, with one vocabulary of 8,192 morphologies and 1,024 amplitudes, capable of tokenizing fields on 2D grids and meshes, 3D surface fields, point clouds, and geometries (\cref{sec:method}). In addition to the graph-based backbone, we propose a modified quantization scheme which improves upon the accuracy achievable by the standard Phaedra quantizer. 
    \item The Ariadne model, trained on 22 field and 3 geometry datasets, more accurate than convolutional and transformer tokenizers with the same number of tokens and at least as many bits (\cref{sec:main-results}), with strong generalization performance to held-out datasets (\cref{sec:generalization}).
    \item We demonstrate that the pre-trained model may be fine-tuned for a given dataset, encoding the test set with similar accuracy to the best INR, while remaining 1-4 orders faster. Similarly, amortization-gap optimization can generally encode more accurately than INRs at the same encoding-time cost. 
    \item Representing surface geometry as a signed distance, Ariadne is more accurate than every tested classical and learned codec at matched compression.
\end{itemize}
Code and trained weights are available at \url{https://github.com/LeviLingsch/Ariadne}.

\section{Method}
\label{sec:method}

A sample is a set of points $\{p_j\}\subset\R^d$, $d\in\{2,3\}$, with one or more scalar fields $x(p_j)$ attached: the
cells of a regular grid, the nodes of an unstructured mesh, samples of a surface embedded in three dimensions, or a
volume point cloud. The model is fundamentally an autoencoder for fields on general geometries, with one set of weights to encode all fields and all datasets. A field is first split into a set of patches, and one token is created for the encoded representation of each patch. The set of tokens is subsequently decoded to reconstruct the input field, as shown in \cref{fig:pipeline}. 

\paragraph{Normalization.} Fields of different datasets differ in units and by many orders of magnitude, so each field is first brought to a common scale that one model can read: a fixed affine map $z=(x-a_f)/b_f$ per dataset, where $a_f$ and $b_f$ are the mean and standard deviation. Fields with values $|z|>100$ are further transformed by the invertible map $y=c\,\operatorname{asinh}(z/c)$ with $c=32$; all other fields use $y=z$. All errors are reported in the original physical units, inverting these maps.

\paragraph{Patches.} Our goal is to create a model with one set of weights for fields of any size, resolution, and geometry. To accomplish this, we represent a field by many local tokens, where each token corresponds to a precomputed patch. The patch decomposition is useful for several reasons. Reconstruction is a local problem as the value of a field at a point is best estimated by its closest data points. While global coupling is necessary to understand the physics for predicting future solutions, it is not necessary for the reconstruction and representation tasks presented here. Additionally, local structures such as shocks, fronts, and vortices recur across equations and geometries, so a vocabulary of local shapes can be shared by all datasets and reused on unseen ones (\cref{sec:generalization}). Patching also enables the number of tokens to grow with the sample. Whether the sample has thousands or hundreds of millions of points, the number of patches grows linearly under a fixed budget of points per patch. 

On grids, a patch is a fixed block of cells, chosen so that a field has $32^2$ tokens in 2D and $32^3$ in 3D: $4\times4$ pixels on a $128\times128$ grid, $2^3$ cells on a $64^3$ grid. On meshes, surfaces and point clouds, the patches are the leaves of an adaptive quadtree (2D) or octree (3D): a square or cube with more than $n_{\max}\in\{16,32,64\}$ points is split into 4 or 8 children. Since points are generally denser near walls, shocks, and sharp gradients, this places more tokens where the field needs more precision, and $n_{\max}$ trades accuracy against storage (\cref{sec:main-results,app:nmax}). Every patch stores its center $c_P$ and half-size $h_P$, and its points are given local coordinates $u=(p-c_P)/h_P\in[-1,1]^d$, so a patch looks the same to the network regardless of the size and resolution of its domain. \Cref{app:architecture,app:training} give the full architecture and training. An example of quadtree patch segments is illustrated in \cref{fig:pipeline} (item 1).

\subsection{Encoder}
\label{sec:encoder}
The objective of the encoder is to produce a single vector per patch $\xi'_P$ which represents the values of the scalar field at the input locations. It must accept patches with any number and arrangement of input points. We construct the encoder as a 2-scale GNN. The first GNN, which we call the \emph{intra-patch} encoder, only processes points within its patch, giving a single vector as the output. The second GNN, which we call the \emph{inter-patch} encoder, updates this vector with information from the neighboring patches.

\paragraph{Intra-patch encoder.} Each patch is first normalized by its own mean and standard deviation,
\begin{equation}
  \mu_P = \frac{1}{|P|}\sum_{j\in P} y_j, \qquad
  \sigma_P = \Big(\frac{1}{|P|}\sum_{j\in P}(y_j-\mu_P)^2 + \epsilon^2\Big)^{1/2}, \qquad
  r_j = \frac{y_j-\mu_P}{\sigma_P},
  \label{eq:patchnorm}
\end{equation}
which separates the level and scale of the field from its shape. Because the points of a patch are unordered and their number varies, a GNN provides the necessary flexibility for learning representations on these inputs. The GNN uses three message-passing layers on the fully-connected input graph and a pooling step summarizes the patch in one vector. This vector stores the normalized shape and is concatenated with $\mu_P$ and $\log\sigma_P$ to form the patch feature $\xi_P$ (\cref{app:intra-encoder}). The intra-patch graph is visualized in \cref{fig:pipeline} (item 2).

\paragraph{Inter-patch encoder.} A second GNN lets each patch see its 12 nearest neighboring patches and adds what it learns to the patch's vector, $\xi'_P=\xi_P+\Delta\xi_P$; an example is highlighted in \cref{fig:pipeline} (item 3). For each neighbor, it reads the neighbor's vector, size and number of points, and the offset between the patch centers. This keeps neighboring patches consistent, so that the reconstruction transitions smoothly between them.

\subsection{Quantization}
\label{sec:quant}
Quantization turns each patch embedding into a symbol from a finite vocabulary, which fixes the number of bits per patch and gives a downstream model a discrete vocabulary. Following Phaedra~\citep{lingsch2026phaedra}, we use two codes to represent each embedding. The embedding $\xi'_P$ is mapped by a multi-layer perceptron (MLP) to 9 channels and split into eight \emph{morphology} channels $v_P\in\R^8$ and one \emph{amplitude} channel. The amplitude channel is discretized very finely into 1024 levels, using 10 bits. This captures the level of each patch with high precision. Phaedra uses finite scalar quantization for morphology; in contrast, we use a learned codebook of $K=8{,}192$ unit vectors $e_1,\dots,e_K\in S^7$ (13 bits)~\citep{yu2022vitvqgan}, and the morphology $v_P$ receives the code it points closest to, i.e. the one with the largest cosine similarity.
The final encoded representation for a given patch is one 23-bit token comprising a 10-bit amplitude level and a 13-bit codebook index, as illustrated by \cref{fig:pipeline} (item 4).

\subsection{Decoder}
\label{sec:decoder}
The purpose of the decoder is to turn the tokens back into a field. The decoder does not output a list of points; it outputs a field that can be sampled anywhere inside a patch's support. Mirroring the encoder, the decoder also works in two steps. First, the \emph{inter-patch} decoder performs a residual update on every token, given its neighbors. Next, the \emph{intra-patch} decoder evaluates each patch as a neural field at any coordinate. The patches have overlapping support and are blended as partitions of unity. 

\paragraph{Inter-patch decoder.} The quantization step is fundamentally a rounding operation which acts as lossy compression, saving space at the cost of removing information. Directly decoding these tokens produces fields with large errors at the boundary between patches and a visible ``tiling'' effect. The inter-patch decoder is a GNN with four message-passing layers, updating the latent embedding based on the same local neighborhood that was used in the encoder (\cref{fig:pipeline} item 5), which reduces error at patch boundaries. In our ablation studies, this part of the model proves to be the most effective for decreasing reconstruction error (\cref{sec:ablations}).

\paragraph{Intra-patch decoder.} The points of a patch vary in number and position, and the field should also be defined between them, so each patch is decoded as a neural field: a network that takes a position $u$ inside the patch and returns the normalized field $g_P(u)$ there. One network is shared by all patches, and the token decides which shape it draws by scaling and shifting the hidden features of every layer (FiLM~\citep{perez2018film}), much like setting the knobs of a single shared function. A network that reads the raw coordinates tends to produce overly smooth fields, so $u$ is first expanded into sines and cosines of increasing frequency, from one to 32 periods across the patch~\citep{tancik2020fourierfeaturesletnetworks}; by combining these waves, the network can form sharp fronts and fine detail inside a patch. Concurrently, a small MLP estimates the mean $m_P$ and log standard deviation $s_P$ from the token, and the patch field $f_P(u)=m_P+e^{s_P}g_P(u)$ restores the level and scale removed by the encoder.

\paragraph{Blending.} Each patch is evaluated on a support larger than the patch, $|u|_\infty\le1.5$. The patches whose supports overlap are blended by a partition of unity, as in the partition-of-unity finite element method~\citep{babuska1997pum} and visualized in \cref{fig:pipeline} (item 7),
\begin{equation}
  \hat y(p) = \frac{\sum_P w_P(p)\, f_P(u_P(p))}{\sum_P w_P(p)}, \qquad
  w_P(p) = \prod_{i=1}^{d} b\!\left(\frac{u_{P,i}(p)}{1.5}\right), \qquad b(t)=\max(1-t^2,0)^2 .
  \label{eq:pou}
\end{equation}
The bump $b$ has zero value and slope at the edge of the support, so every weight, and with it the reconstruction, is continuous across patch borders. The field can be queried at any point inside a patch. For PDE solution reconstruction, we evaluate the fields at the same locations as the input points.  

\subsection{Geometry as a field}
\label{sec:geometry-method}
Storing the coordinates of a point in single precision costs 96 bits, far more than the tokens of its fields.
Following work on neural signed distance functions~\citep{park2019deepsdf,chabra2020deepls}, we tokenize the
geometry itself as a field: the signed distance $\psi$ to the surface, positive outside. It is sampled on a
$3\times3\times3$ lattice in each leaf of the octree of the surface points and divided by the size of the leaf, so that
a plane gives the same values in a leaf of any size. A shape is stored as its octree and one token per leaf, and the
surface is recovered as the zero level set of the decoded field. The goal is not to predict the exact locations of the input points, but to predict the field $\psi$, on which the input points lie on the zero level-set. The geometry is trained like a field, on the values of $\psi$ in each leaf, plus a term $\mathcal L_{\mathrm{geo}}$ that pulls the decoded zero level set onto the input points (\cref{app:geometry-training}).

\subsection{Training}
\label{sec:loss}
The model is trained end to end on the absolute error of the blended field (\cref{eq:pou}) at the input points. Two small terms help the tokens: one ties the mean and log standard deviation that the decoder reads from each token to those of its patch (\cref{eq:patchnorm}), and a commitment term pulls each encoder output towards its code~\citep{vandenoord2017vqvae}; shapes add a term that pulls the decoded zero level set onto the input points. One model with 14.3M parameters (\cref{tab:params}) is trained on all data types at once for 300,000 steps, about 66 hours on a single RTX 4090 GPU. The loss, its weights and the schedule are given in \cref{app:training}.

\subsection{Optimized tokens}
\label{sec:optimized-tokens} 
The encoder chooses all tokens in a single forward pass, which is fast but rarely gives the best tokens for the decoder; this is the \emph{amortization gap}~\citep{cremer2018inference}. Since only the tokens are stored, they can instead be chosen per sample through the frozen decoder. Starting from the encoder's output, we run gradient descent on the reconstruction error, with the morphology of each patch a soft mixture of its nearest codes that sharpens into a single code during the descent~\citep{agustsson2017softtohard}; a final pass tries the nearest codes of each patch and keeps a change only if it lowers the error. The result is again one 23-bit token per patch, never worse than the encoder's. Optimizing the latents in the same way without quantization shows how accurate the frozen decoder can be, which separates the errors of the encoder, the codebook and the decoder (\cref{sec:analysis}).

\section{Experiments}
\label{sec:experiments}

\subsection{Setup}
\label{sec:setup}

\paragraph{Datasets.} We assemble \TabNumDatasets{} datasets of solutions to PDEs, using 22 for training and \TabNumHeldout{} as held-out generalization tests. These are categorized into 5 data types: 2D grids~\citep{herde2024poseidon,takamoto2022pdebench}, 3D grids~\citep{raonic2026gencfd,ohana2024well}, 2D meshes and point clouds~\citep{mousavi2025rigno,wen2025gaot,mousavi2026olbc,bonnet2022airfrans}, 3D surface fields~\citep{bekemeyer2025aasm,elrefaie2024drivaernetpp,yang2025superwing,paischer2025emmi,ashton2026hiliftaeroml,luminary2026shiftcrash,luminary2026shiftpump,ashton2024drivaerml}, and 3D volume point clouds. The largest samples, the volumes of the held-out DrivAerML cars with about 140 million points each and the HiLiftAeroML surfaces and volumes with up to 240 million, are used as random subsets of 262,144 points; \cref{tab:main} also reports whole test samples. Additionally, we train on 3 geometry datasets of closed shapes from CAD models, 3D-printing designs, and scanned meshes of household objects~\citep{koch2019abc,zhou2016thingi10k,downs2022gso}, as well as the surfaces of wings and cars from the PDE data. NASA CRM geometry is a held-out test case. Additional details are in \cref{app:datasets}. The ablations (\cref{sec:ablations}) and the four latent settings (\cref{sec:analysis}) use the 28 datasets other than the convective boundary layer.

\paragraph{Metrics.}  We present relative $L^1$ errors in physical units, pooled over the items $i$ and points $j$ of
a test set,
\begin{equation}
  \relLone = 100\,\frac{\sum_{i,j}|\hat x_{ij}-x_{ij}|}{\sum_{i,j}|x_{ij}|},
\end{equation}
and averaged over the fields of a dataset. We report compression rate as the total size of the raw fields in single precision divided by the total size of the tokenized field without entropy coding and without tracking the coordinates. The coordinates of sample points are not counted in compression rate for fields, and this is fixed across all baselines. Entropy coding can further improve compression (\cref{tab:codebook}). Encoding times are averaged per sample on one RTX 4090, except for SP on the Emmi-Wing surface, which was run on an RTX Pro 6000 due to excessive memory requirements. For geometry, we report the mean distance from every vertex of the decoded surface to the true surface, in units of the median spacing of the true surface points $\bar{s}$. 

\paragraph{Baselines.} All baselines are compared at matched compression rates on identical items and points (\cref{app:baselines}). All tokenizers use the same number of tokens per field and at least 23 bits per token. We train the 2D/3D Phaedra tokenizers on the same 2D/3D grids as Ariadne. We do not consider the Phaedra tokenizer off the grid, as interpolating points onto a grid and back already costs more than Ariadne's reconstruction error on all but two datasets (\cref{app:cnn}). To our knowledge, Ariadne is the first tokenizer for general fields and geometries; however, we also consider the encoding and decoding layers of UPT~\citep{alkin2024upt} and AROMA~\citep{serrano2024aroma} to construct a \emph{supernode perceiver} (SP) baseline, with one supernode per Ariadne patch. SP uses the same quantization, data, and training budget, so that it differs from Ariadne only in how a field becomes tokens and back. This serves strictly as a comparison between the graph-based and transformer-based processing, and it does not necessarily imply Ariadne is better for end-to-end operator learning. A tokenizer built from GAOT's encoder and decoder~\citep{wen2025gaot} and trained per dataset has \GaotRatio{} times Ariadne's error at the same tokens and bits, far above the other tokenizers, so we report it only in \cref{app:gaot}. 

We also consider INRs, namely \textbf{SIREN} and \textbf{NeurComp} fitted to each sample~\citep{sitzmann2020siren, lu2021neurcomp}, whose weights are stored in Ariadne's bits as in COIN~\citep{dupont2021coin}. In these cases, we fit Ariadne per-dataset, fine-tuning for 10,000 steps on the respective training split, as well as a per-sample fit via optimized tokens (\cref{sec:optimized-tokens}). 

\subsection{Main results}
\label{sec:main-results}

\begin{table}[!p]
  \centering
  \captionsetup{font=footnotesize}\footnotesize
  \caption{Relative $L^1$ error (\%) at Ariadne's rate, as compression against single precision without entropy
  coding (geometry: against the coordinates, octree included). \textbf{Left of the rule}: the pre-trained Ariadne and the other
  tokenizers, on the full test splits; \textbf{right}: encodings fitted to a dataset or a sample, on 32 test samples per dataset
  (16 on surfaces and volumes, all 251 on the rubber plate): Ariadne fine-tuned on the dataset, its optimized tokens,
  and SIREN and NeurComp fitted to each sample with the same bits. Phaedra and NeurComp: grids only,
  footer over them. $^{\dagger}$A $128^3$ grid; twice the resolution of the training data
  (\cref{app:datasets}). Bold: the lowest error per group; $^{*}$held out. $^{\S}$Whole native test samples instead of the
  262,144-point subsets (compression from their leaves; ``10 items'': 10 of the 16 fitted samples, scored at the subsets'
  points); n.r.: not run; not in the footer. \textbf{Footer}: error relative to the pre-trained
  Ariadne on the same samples (geometric mean); datasets on which Ariadne is more accurate (left: than Phaedra and SP; right:
  its fine-tuned and optimized tokens than SIREN); encoding time per sample relative to the pre-trained Ariadne
  (geometric mean) and its median over the 2D (grids, meshes) and 3D datasets. \textbf{Geometry}: surface error (acc, median
  point spacings) at leaves of 32 points, every codec at Ariadne's bits per point (G-PCC: best mode per item;
  SparsePCGC: fine-tuned on the shapes; SIREN: fitted to each signed distance; \cref{app:geometry-rd}); wins:
  Ariadne's tokens against the codecs, its optimized tokens against SIREN.}
  \label{tab:main}
  \fontsize{7}{8}\selectfont\setlength{\tabcolsep}{3.2pt}\renewcommand{\arraystretch}{0.85}
  \begin{tabular}{@{}lrrrr|rrrr@{}}
\toprule
 & & \multicolumn{3}{c|}{one model (full test sets)} & \multicolumn{4}{c}{fitted (test subset)} \\
\cmidrule(lr){3-5}\cmidrule(l){6-9}
 & & & & & \multicolumn{2}{c}{Ariadne} & & \\
\cmidrule(lr){6-7}
dataset & compression & Ariadne & Phaedra & SP & fine-tuned & optimized & SIREN & NeurComp \\
\midrule
\multicolumn{5}{@{}l|}{\textbf{\emph{2D grids}}} & & & & \\
RiemannCurved & 22$\times$ & 4.06 & \textbf{3.04} & 7.32 & 3.62 & \textbf{3.05} & 6.66 & 8.50 \\
IEU Gauss & 22$\times$ & 0.446 & \textbf{0.351} & 0.911 & 0.277 & \textbf{0.187} & 0.206 & 0.733 \\
Acoustic, layered & 22$\times$ & \textbf{0.486} & 0.495 & 1.21 & 0.332 & \textbf{0.235} & 0.242 & 1.18 \\
PDEBench CNS & 22$\times$ & \textbf{0.399} & 0.583 & 0.821 & 0.395 & 0.227 & \textbf{0.107} & 0.561 \\
Allen--Cahn$^{*}$ & 22$\times$ & \textbf{0.560} & 0.644 & 1.47 & 0.248 & \textbf{0.166} & 0.242 & 0.767 \\
\multicolumn{5}{@{}l|}{\textbf{\emph{3D grids}}} & & & & \\
Cylindrical shear & 11$\times$ & \textbf{5.32} & 5.79 & 12.8 & 5.01 & \textbf{4.20} & 6.32 & 11.0 \\
Taylor--Green (GenCFD) & 11$\times$ & \textbf{5.49} & 5.94 & 14.8 & 5.03 & \textbf{4.27} & 8.74 & 11.1 \\
Cloud--shock & 11$\times$ & \textbf{2.13} & 2.60 & 6.86 & 2.09 & \textbf{1.34} & 2.27 & 10.9 \\
The Well, gravity cooling & 11$\times$ & \textbf{2.00} & 2.39 & 4.59 & 1.87 & \textbf{1.53} & 2.68 & 11.6 \\
The Well MHD$^{*}$ & 11$\times$ & \textbf{4.76} & 7.77 & 13.9 & 4.03 & \textbf{3.28} & 7.23 & 10.2 \\
Convective boundary layer$^{*\dagger}$ & 11$\times$ & \textbf{2.91} & 5.79 & 8.73 & 2.29 & \textbf{1.84} & 4.39 & 4.69 \\
\multicolumn{5}{@{}l|}{\textbf{\emph{2D meshes and point clouds}}} & & & & \\
Acoustic, disk & 27$\times$ & \textbf{3.40} & -- & 6.42 & 2.91 & \textbf{2.33} & 4.92 & -- \\
NACA 2412 (GAOT) & 20$\times$ & \textbf{0.235} & -- & 0.341 & 0.211 & \textbf{0.125} & 1.23 & -- \\
Elasticity, linear & 18$\times$ & \textbf{1.24} & -- & 1.85 & 0.971 & \textbf{0.634} & 1.48 & -- \\
Elasticity, rubber & 18$\times$ & \textbf{3.82} & -- & 4.57 & 3.11 & \textbf{1.19} & 4.16 & -- \\
AirfRANS & 21$\times$ & \textbf{0.976} & -- & 1.75 & 1.31 & 0.600 & \textbf{0.448} & -- \\
Heat, L-domain$^{*}$ & 25$\times$ & \textbf{0.851} & -- & 2.60 & 0.432 & 0.282 & \textbf{0.246} & -- \\
\multicolumn{5}{@{}l|}{\textbf{\emph{3D surfaces}}} & & & & \\
NASA CRM & 16$\times$ & 4.64 & -- & \textbf{4.46} & 3.81 & \textbf{2.11} & 2.52 & -- \\
DrivAerNet++ & 20$\times$ & \textbf{3.69} & -- & 4.96 & 3.30 & \textbf{2.08} & 2.11 & -- \\
SuperWing & 17$\times$ & 3.64 & -- & \textbf{3.35} & 2.66 & 1.26 & \textbf{0.349} & -- \\
Emmi-Wing surface & 23$\times$ & \textbf{1.28} & -- & 1.53 & 1.15 & 0.854 & \textbf{0.816} & -- \\
HiLiftAeroML surface & 16$\times$ & \textbf{6.59} & -- & 7.07 & 6.47 & 4.44 & \textbf{4.02} & -- \\
\quad\emph{whole samples, 10 items}$^{\S}$ & 18$\times$ & 2.33 & -- & n.r. & 2.05 & n.r. & n.r. & -- \\ %
SHIFT crash & 14$\times$ & \textbf{13.5} & -- & 16.1 & 12.2 & \textbf{9.20} & 9.82 & -- \\
SHIFT pump$^{*}$ & 15$\times$ & \textbf{11.0} & -- & 17.7 & 6.95 & 3.89 & \textbf{3.31} & -- \\
DrivAerML surface$^{*}$ & 14$\times$ & \textbf{12.9} & -- & 17.4 & 10.8 & \textbf{6.25} & 6.87 & -- \\
\quad\emph{whole samples}$^{\S}$ & 17$\times$ & 2.51 & -- & n.r. & 2.53 & n.r. & n.r. & -- \\ %
\multicolumn{5}{@{}l|}{\textbf{\emph{3D volume point clouds}}} & & & & \\
Emmi-Wing volume & 13$\times$ & \textbf{1.94} & -- & 2.47 & 1.80 & 1.12 & \textbf{1.08} & -- \\
\quad\emph{whole samples}$^{\S}$ & 13$\times$ & 1.52 & -- & n.r. & 1.15 & n.r. & n.r. & -- \\ %
HiLiftAeroML volume & 13$\times$ & \textbf{3.70} & -- & 3.95 & 3.76 & 2.06 & \textbf{1.86} & -- \\
\quad\emph{whole samples, 10 items}$^{\S}$ & 18$\times$ & 0.949 & -- & n.r. & 0.825 & n.r. & n.r. & -- \\ %
SuperWing volume & 13$\times$ & 6.71 & -- & \textbf{6.17} & 6.18 & 4.48 & \textbf{2.27} & -- \\
\quad\emph{whole samples}$^{\S}$ & 18$\times$ & 5.39 & -- & n.r. & 4.94 & n.r. & n.r. & -- \\ %
DrivAerML volume$^{*}$ & 12$\times$ & \textbf{9.90} & -- & 14.2 & 8.06 & \textbf{5.02} & 8.08 & -- \\
\quad\emph{whole samples, 10 items}$^{\S}$ & 13$\times$ & 1.68 & -- & n.r. & 1.25 & n.r. & n.r. & -- \\ %
\midrule
\multicolumn{2}{@{}l}{error / Ariadne (geom.\ mean)} & 1 & 1.2 & 1.7 & 0.83 & 0.54 & 0.70 & 2.2 \\
\multicolumn{2}{@{}l}{Ariadne more accurate} & & 9/11 & 26/29 & 12/29 & 19/29 & & \\
\midrule
\multicolumn{2}{@{}l}{encoding time / Ariadne (geom.\ mean)} & 1 & 0.30 & 1.8 & 1.0 & 85 & 265 & 606 \\
\multicolumn{2}{@{}l}{median encoding time, 2D} & 22\,ms & 9.0\,ms & 16\,ms & 21\,ms & 1.2\,s & 31\,s & 34\,s \\
\multicolumn{2}{@{}l}{median encoding time, 3D} & 874\,ms & 55\,ms & 2.7\,s & 898\,ms & 74\,s & 88\,s & 65\,s \\
\midrule
geometry & compression & Ariadne & G-PCC & Draco & SparsePCGC & Ariadne opt. & SIREN \\
\midrule
ABC & 37$\times$ & \textbf{0.096} & 0.246 & 0.724 & 0.213 & \textbf{0.078} & 0.427 \\
Thingi10K & 37$\times$ & \textbf{0.094} & 0.261 & 0.628 & 0.229 & \textbf{0.068} & 0.163 \\
GSO & 42$\times$ & \textbf{0.111} & 0.271 & 0.607 & 0.214 & \textbf{0.081} & 0.117 \\
SuperWing & 44$\times$ & \textbf{0.026} & 0.262 & 0.710 & 0.459 & \textbf{0.019} & 0.143 \\
DrivAerNet++ & 51$\times$ & \textbf{0.085} & 0.186 & 0.680 & 0.173 & \textbf{0.077} & 0.141 \\
NASA CRM$^{*}$ & 41$\times$ & \textbf{0.133} & 0.479 & 1.112 & 0.431 & \textbf{0.071} & 0.532 \\
\midrule
\multicolumn{2}{@{}l}{error / Ariadne (geom.\ mean)} & 1 & 3.3 & 8.9 & 3.3 & 0.73 & 2.58 \\
\multicolumn{2}{@{}l}{Ariadne more accurate} & & 6/6 & 6/6 & 6/6 & & 6/6 \\
\bottomrule
\end{tabular}

\end{table}

The results for all datasets are presented in \cref{tab:main}. The Ariadne model, using a single set of weights, is able to compress all five datatypes at \CompressMin{} to \CompressMax{} times less storage than the values in single precision, while maintaining low reconstruction errors. The largest errors are on the crash surfaces, whose plastic strain has heavy tails, the pump surfaces, and the point subsets of the large CFD datasets; whole samples of the latter have a lower error on every dataset (rows marked $^{\S}$).

\paragraph{Other tokenizers.} At matched bit and token rates, Ariadne generally surpasses both Phaedra and SP. Even on grids, Phaedra's native domain, Ariadne is more accurate on 9 of 11 datasets. In geometric mean, SP has $1.7\times$ the reconstruction error, and Ariadne is more accurate on \TabSpWins/\TabSpCount{} datasets. The gap between these models is largest on grids and held-out datasets, and this persists without quantization (\cref{app:sp}).

\paragraph{Effort per dataset and per sample.} Fine-tuning on the training split of each dataset for $10,000$ steps results in a \TabFtGain\% lower error across all datasets. Between SIREN and NeurComp, SIREN showed better performance in every test case and may also be fit to data off the grid. Fitting SIREN models to 32 samples of the test split of each dataset, SIREN shows on average $\TabSirenOverFt\times$ the error of the fine-tuned Ariadne models and is more accurate on \TabSirenWinsFt/\TabSirenCount{} datasets; however, this comes at the cost of encoding $20\times$ to $8,000\times$ slower, depending on the problem size (\cref{tab:main-times}). Using the token optimization procedure, Ariadne compresses data with lower reconstruction error on \TabOptWinsSiren/\TabSirenCount{} datasets, while remaining $17\times$ and $1.1\times$ faster in 2D and 3D. We observe SIREN is generally more accurate on smoother datasets, and we expand upon this in \cref{sec:inr}.

\paragraph{Error against rate.} On point data, the number of points per leaf $n_{\max}$ sets the rate. Evaluated without retraining with leaves of 8 to 128 points, the error falls as the number of tokens to a power between $-0.27$ and $-0.64$ on 17 of the 18 point datasets; leaves of 16 instead of 32 points lower it by 20 to 26\% for 1.6 to 3.8 times the tokens (\cref{app:nmax}). Modifying $n_{\max}$ enables one to decide the optimal encoded memory cost and reconstruction error for a given task. 

\subsection{Generalization}
\label{sec:generalization}
The \TabNumHeldout{} held-out datasets are tokenized without re-training or fine-tuning. We use a small calibration split to compute the statistics for the affine normalization. On four of the \TabNumHeldout{} held-out datasets, the error lies within the range of the training datasets of the same data type. In general, Ariadne shows strong transfer capabilities to these new datasets. This may be observed by the relative improvement after fine-tuning. Considerably difficult datasets like DrivAerML volume or surface show improvement about equal to the geometric mean of all training datasets, indicating the zero-shot performance was not limited by a lack of training on these datasets, while easier datasets are tokenized with errors already below 1\%. SHIFT pump is a notable exception, starting with 11\% error, reduced by 37\% after fine-tuning. 

\subsection{Geometry}
\label{sec:geometry}
On randomly rotated test shapes of the three corpora, a shape costs \GeoBitsShapesMin{} to \GeoBitsShapesMax{} bits per surface point at $n_{\max}=32$, including its octree, and the decoded surface lies on average \GeoAccShapesMin{} to \GeoAccShapesMax{} $\bar{s}$ from the true surface. On SuperWing, DrivAerNet++ and the held-out NASA CRM, it is \GeoAccSW{}, \GeoAccDN{} and \GeoAccCRM{}~$\bar{s}$ (\cref{tab:geometry}); error is generally the highest at sharp corners and thin-walled structures. 
Among classical codecs, G-PCC~\citep{graziosi2020gpcc}, the MPEG standard, has
\GeoMainGpccRatio{} times Ariadne's surface error in geometric mean, and Draco~\citep{draco} \GeoMainDracoRatio{} times,
on all six sets. The learned SparsePCGC~\citep{wang2023sparsepcgc} codec is slightly more accurate on average than its classical counterpart but has \GeoMainPcgcRatio{} times Ariadne's error. Among the baselines, SIREN fitted to the SDF of each shape is the best but still has larger errors than even the base Ariadne model without token optimization (\cref{app:geometry-rd}). 
Storing both surface fields and surface geometry as Ariadne's tokens, the SuperWing, DrivAerNet++, and NASA CRM data use 21--25$\times$ less memory than in single precision. The decoded geometry adds little, \EeGeoCostMin{} to \EeGeoCostMax\% relative to the true geometry's field error (\cref{app:e2e}). Training jointly on fields and geometry costs relatively little. Compared to a model trained only on fields, Ariadne's error on the fields is \GeoCostTrain\% higher on the training datasets and \GeoCostHeldout\% on the held-out datasets, in geometric mean (\cref{tab:full}).

\subsection{Ablations}
\label{sec:ablations}

\begin{figure}[!tb]
  \centering
  \includegraphics[width=\textwidth]{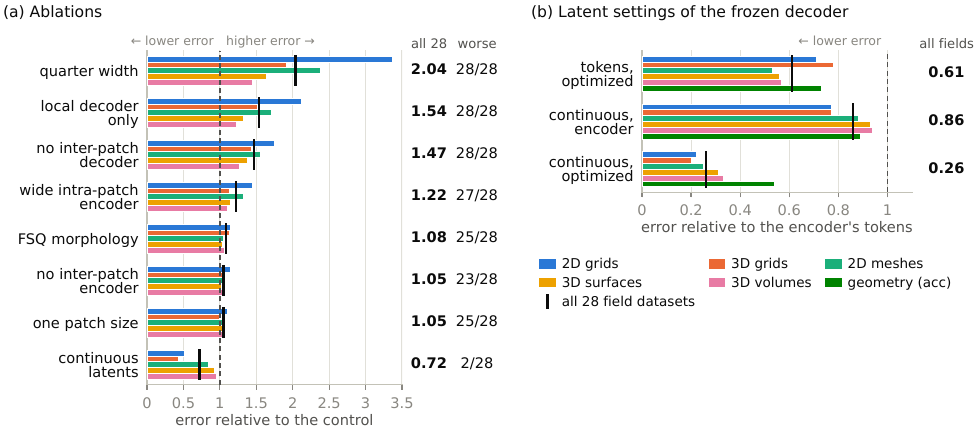}
  \caption[Ablations and latent settings]{Error relative to a reference (dashed line): geometric mean over the
  datasets of each type (bars) and over all 28 field datasets (black ticks; values on the right). \textbf{(a)}~Each
  ablation against a control trained in the same way, both at 100,000 steps, and the number of datasets on which the
  ablation is worse. Each model is trained once; paired bootstrap intervals over the test items are narrower than
  $\pm1\%$ but do not include the variation between training runs. \textbf{(b)}~Ariadne's frozen decoder with optimized
  tokens, the encoder's continuous latents and optimized continuous latents, against its error with the encoder's tokens
  (fields: relative $L^1$ error; geometry: acc). Values in \cref{tab:ablations,tab:latent-types}, per dataset in
  \cref{tab:ablations-datasets,tab:latent-datasets}.}
  \label{fig:ablations-latents}
\end{figure}

We train eight variants on the field datasets alone and compare each with a control trained in the same way
(\cref{fig:ablations-latents}a; per dataset in \cref{tab:ablations-datasets}). Width matters most: at a quarter of the width, with
1.1M instead of 14.3M parameters, the error doubles. Naively widening only the intra-patch encoder four times, without
retuning, raises it by 22\%. Among the components, the inter-patch decoder matters most: without
its messages between patches, or with only the patch-local decoder, the error rises by 47--54\% on every dataset, while
the inter-patch encoder contributes 5\%. A finite scalar quantizer instead of the learned codebook, at the same 23 bits,
costs 8\%, and training with a single leaf size instead of three costs 5\%. A model trained without quantization, with
continuous latents of the same nine channels, has half the error on the grids but only 4--16\% less on meshes,
surfaces and volume point clouds.

\section{Analysis}
\label{sec:analysis}
Errors may arise from several sources: \emph{quantization} error from the rounding of continuous latents to one of $2^{23}$ tokens; \emph{approximation} error, determined by the expressiveness of the decoder to reconstruct the input given the information bottleneck; and the \emph{amortization} error, which manifests as a misalignment between the encoder's latent representation of the input and the optimized latent representation which, when passed to the decoder, provides the most accurate reconstruction~\citep{cremer2018inference}. To separate the quantization error, we evaluate Ariadne's reconstructions without the quantization step, passing the encoder's latents directly to the decoder without rounding. We analyze amortization error by freezing the decoder and optimizing the encoder's latent representations. This produces four representations (\cref{fig:ablations-latents}b): the encoder's tokens, its continuous latents before rounding, and both optimized for the item (\cref{sec:optimized-tokens}). We optimize the discrete tokens with 200 gradient steps and one discrete sweep and the continuous latents with 400 gradient steps (\cref{app:latent}), on 32 test items per dataset (16 on surfaces and volumes).

\paragraph{The encoder limits the accuracy more than quantization.} For fields on meshes, volumes, and surfaces, skipping quantization results in a slight improvement, lowering the error by approximately 10\%. Optimizing the discrete representations, perhaps surprisingly, provided more substantial benefits. The optimal tokens are able to reconstruct fields with 53--57\% of the error of the encoder's tokens, without adding any overhead to compression rate. Our analysis shows the encoder's latents land close to the best possible token, a few codes away, but rarely on it (\cref{fig:latent-patch}). On a 2D RiemannCurved test sample, over 90\% of all tokens are changed after optimization (\cref{app:latent-results}). This trend holds for geometry, although with a less significant difference. From this, we may interpret that the decoder is capable of representing considerably more accurate fields from the same vocabulary than the encoder asks it to. In other words, the amortization error is generally larger than the quantization error. Nonetheless, the codebook is itself also a limit. Optimizing the continuous latent embeddings provides reconstructions which are considerably more accurate than the encoder's tokens, with only 26\% of the error. 

On the 2D and 3D grids, the optimized tokens reach 0.71 and 0.78$\times$ the error of the encoder's tokens, about as much as the encoder's continuous latents (0.77 and 0.77). The model trained without quantization (\cref{sec:ablations}), however, sees more substantial improvement with 0.51 and 0.43$\times$ the error. For grids, quantization error plays a much larger role than it does for other data formats. The grid datasets also see substantial improvement following optimization of the continuous latent representations, showing the lowest error in the \emph{continuous optimized} setting of all data formats. 

\paragraph{Tokens or continuous latents at the same rate?}
The encoder's continuous latents are more accurate than its tokens, but their nine numbers take 12.5 times the bits in single and 6.3 times in half precision. In \cref{app:rate-distortion}, we analyze directly compressing the continuous latents. Decoded with the same decoder, all alternatives are less accurate than the tokens at every bit rate. Continuous latents also do not allow for generative modeling via next-token prediction. Instead, a model trained with continuous latents must be trained deterministically by regression or by a generative diffusion or flow matching scheme. 

From this analysis, the encoder stands as the largest contributor of error and the most promising component for future work. The intra-patch network is the smallest part of the model, with 0.1M of 14.3M total parameters; however, naively scaling it raised the error (\cref{sec:ablations}). 

\subsection{Amortized or per-sample encoding?}
\label{sec:inr}
The right half of \cref{tab:main} trades encoding time for accuracy. At the same bits, which encoding is more accurate
follows the frequency content of the fields, which we measure by an effective slope $\beta_{\mathrm{eff}}$ of their
energy spectrum (\cref{app:inr}). On fields with shocks, instabilities, turbulence or waves, Ariadne is more accurate
than SIREN fitted to each sample, as on RiemannCurved, the 3D grids, the acoustic disk and NACA 2412, where SIREN has
\InrFtWinMax{} times Ariadne's error, and on the Riemann problems and the Richtmyer--Meshkov and Kelvin--Helmholtz
instabilities of PDEgym, which Ariadne never saw. SIREN is more accurate on the Rayleigh--Taylor instability, on smooth
fields, such as heat on the L-domain and PDEBench CNS, and on most surfaces and volume point clouds, whose samplings are
refined strongly towards thin boundary layers. 

This may be attributed to how INRs compress data. SIREN and NeurComp store whole samples as one function and adapt all of their weights to that sample. Samples with primarily low frequency structure may be learned very accurately. To represent high frequency features, the model must allocate substantially more model parameters to an area which occupies a small physical space as compared to a space of the same dimension with only low frequency content. Alternatively, Ariadne adapts to such structures automatically through quad/octree splitting. SIREN also has the disadvantage of slow encoding, \CmbTimeRelSirenAll{} times slower than Ariadne's encoder. 

We view amortized and per-sample encoding as complementary. Accepting slightly higher errors, amortized encoding can be done in milliseconds or at most several seconds for the largest datasets in this work. Even in this case, Ariadne's fine-tuned encoder produces better representations for \TabFtWinsSiren/\TabSirenCount{} datasets, maintaining a clear advantage on data with shocks, thin filaments, and vortices. Per-sample encoding, whether through training an INR or amortization gap optimization of a tokenizer, provides more accurate reconstructions at the cost of speed. We argue that a discrete tokenizer offers a clear advantage by allowing for both possibilities, enabling the end-user to decide what is optimal for a given task. To our knowledge, Ariadne represents the first work exploring the advantages of both amortized and per-sample encoding for general scientific fields.

\section{Discussion}
\label{sec:discussion}
Ariadne tokenizes fields on grids, meshes, surfaces, point clouds and geometries from CAD models and point scans into 23-bit tokens of one amplitude and one morphology vocabulary with one set of 14.3M weights. It reconstructs inputs more accurately than other tokenizers at the same token and bit rate. Compared to INRs, Ariadne enables faster encoding with similar accuracy or more accurate encoding at similar encoding time. This advantage comes from a set of key design choices: adaptive patching with a bounded number of points, per-patch normalization to separate the shape of a field from its level and scale, tokens computed and decoded conditioned on neighboring patches, and partition of unity support over decoded patches with continuously queryable fields.

\subsection{Related work}
\label{sec:related}

\paragraph{Discrete tokenizers.} Discretization (also called \emph{quantization}) is fundamentally a rounding operation on the embedding vectors. Vector quantizers may learn the set of codes for this rounding operation~\citep{vandenoord2017vqvae, esser2021taming, yu2022vitvqgan} or may fix the codebook a priori~\citep{mentzer2024fsq, yu2024magvit2,zhao2024bsq,bar2026}. The quantized codes, more commonly \emph{``tokens''}, are the standard interface between images or videos and autoregressive generative models~\citep{tian2024var,agarwal2025cosmos}. In the context of PDEs, Zebra~\citep{serrano2025zebra} demonstrated discrete representations enable in-context learning. Phaedra~\citep{lingsch2026phaedra} introduced a new quantization approach, factorizing each latent into a morphology and an amplitude. Morphology is represented by a vector to capture the local shape, while amplitude is a finely discretized scalar to capture a precise average amplitude of the local shape, preserving the dynamic range of scientific data. Ariadne iterates upon this quantization scheme and replaces the CNN backbone with graph-based processing layers to encode fields on general geometries as well as geometry itself.  

\paragraph{Neural operators on arbitrary domains.} Several approaches for off-grid processing have been explored in the neural operator literature. Notable examples include domain deformation to a regular grid~\citep{li2023geofno}, spectral processing directly on input points~\citep{lingsch2024beyond}, multiscale graph processing~\citep{mousavi2025rigno, wen2025gaot}, and pooling via transformers~\citep{alkin2024upt,serrano2024aroma,wu2024transolver}. These approaches all learn continuous latents for end-to-end operator prediction; Ariadne, in contrast, learns discrete tokens with a reconstruction objective independent from downstream tasks. Recent work explores pretrained universal latent spaces as representations for downstream operator learning tasks, but does not consider discretization~\citep{mousavi2026daedalus}.

\paragraph{Compression of geometry.} Surface geometry may be represented by signed distance functions as a single global latent~\citep{park2019deepsdf} or a grid of local latents~\citep{chabra2020deepls}. For tokenizing 3D shapes, representations may be built from groups of points~\citep{yu2022pointbert}, grids of signed distances ~\citep{mittal2022autosdf} or the faces of a mesh~\citep{siddiqui2024meshgpt}. Point-cloud codecs encode the positions of points with octrees and entropy coding, classically~\citep{graziosi2020gpcc,draco} or with a learned model~\citep{wang2023sparsepcgc}. INRs encode the entire surface as a single function, fitting model weights to the geometry~\citep{dupont2021coin,sitzmann2020siren,lu2021neurcomp} or learning it as the modulations of a meta-learned network~\citep{dupont2022coinpp,dupont2022functa}; in either case, every sample is the result of an optimization. Ariadne uses signed distance fields, such that the same model encodes both surface fields and surface geometries. 

\paragraph{Amortized inference.} For any autoencoder, there is a ``mismatch'' between the encoder's latent for an input and the best latent for the decoder to reconstruct that input. This is the \emph{amortization gap}~\citep{cremer2018inference}. Freezing the decoder, it is possible to optimize the set of latents to lower the rate-distortion cost~\citep{campos2019content,yang2020improving}, with soft-to-hard annealing for quantized latents~\citep{agustsson2017softtohard}. We use these tools to measure and close Ariadne's amortization gap.

\subsection{Limitations and future work}
\label{sec:limitations} Across all datasets and data formats, amortization error represents a significant yet reducible gap between Ariadne's standard and optimal reconstruction quality. The most direct route to a better tokenizer is through improving the encoder architecture or the training process to minimize this gap. Naively scaling up the encoder does not yield improvements (\cref{sec:ablations}), and the search space of its size and training is too large for an exhaustive search; other options remain future work. Another direction for improving Ariadne is to consider different approaches to patching. Patches are adapted based on point density. While this serves as a good proxy for local field complexity, the two are not explicitly related. Other patching approaches, for example gradient-based patch decomposition, may enable better field reconstruction. Likewise, we only consider square or cubic patches, with fixed patch sizes on grids. Using more complex patch geometries that align with complex features of the field may enable further compression and more accurate reconstruction. 

\subsection{Beyond compression}
\label{sec:beyond-compression} In this work, we mainly investigated Ariadne's capabilities to learn accurate, compressed representations in comparison to other neural compression models. We reiterate, however, that tokens are also a viable representation for downstream learning. Because grids, meshes, surfaces, point clouds, and geometries tokenized by Ariadne all share one vocabulary, a single sequence model could feasibly learn across all of them, across many solvers and resolutions. Likewise, as the vocabulary is finite, the machinery of language models applies directly: discrete tokens of PDE solutions have been modeled autoregressively, one token at a time~\citep{serrano2025zebra}, and by predicting the tokens of an entire next solution at once~\citep{lingsch2026phaedra}. More broadly, operator learning pipelines are commonly split into encoding, processing and decoding. A tokenizer separates the first and last from the second, so the error of a model can be attributed to how well its latent space represents the fields and how well the operator is learned within it. We believe this separation--learning representations of solutions and their operators separately--is a strong basis for improving the design of foundation models for scientific computing by providing an enhanced understanding of how and where errors are generated in the model. Training processor models for operator learning on Ariadne's tokens is the natural next step, and we will investigate this in future work.

\section*{Acknowledgments}
L.L. gratefully acknowledges funding from IBM and the ETH AI Center.

\bibliographystyle{tmlr}
\bibliography{refs,paper/refs_extra}

\clearpage
\appendix
\addtocontents{toc}{\protect\setcounter{tocdepth}{2}}
\renewcommand{\contentsname}{Appendix}
\tableofcontents
\clearpage
\section{Datasets}
\label{app:datasets}

\begin{table}[!htbp]
  \centering
  \small
  \caption{The \TabNumDatasets{} datasets of physical fields. Points per item: the grid size or the mean number of points
  of an item. Train items: samples (members $\times$ time steps) in the training split. Tokens per field: the mean on
  the test split ($n_{\max}=32$ on point data). $^{*}$Held out from training: these datasets have only a test split and
  a small calibration split, from which the normalization of their fields is computed.}
  \label{tab:datasets}
  \resizebox{\textwidth}{!}{\begin{tabular}{@{}llrrrrll@{}}
\toprule
dataset & fields & points / item & train items & test items & tokens / field & source & license \\
\midrule
\multicolumn{8}{@{}l}{\emph{2D grids}} \\
RiemannCurved & 4 & 16{,}384 & 63{,}000 & 5{,}040 & 1{,}024 & \citep{herde2024poseidon} & CC BY-NC \\
IEU Gauss & 2 & 16{,}384 & 63{,}000 & 5{,}040 & 1{,}024 & \citep{herde2024poseidon} & CC BY-NC \\
Acoustic, layered & 1 & 16{,}384 & 63{,}000 & 5{,}040 & 1{,}024 & \citep{herde2024poseidon} & CC BY-NC \\
PDEBench CNS & 4 & 16{,}384 & 63{,}000 & 2{,}640 & 1{,}024 & \citep{takamoto2022pdebench} & CC BY \\
Allen--Cahn$^{*}$ & 1 & 16{,}384 & -- & 4{,}800 & 1{,}024 & \citep{herde2024poseidon} & CC BY-NC \\
\multicolumn{8}{@{}l}{\emph{3D grids}} \\
Cylindrical shear & 3 & 262{,}144 & 10{,}000 & 2{,}000 & 32{,}768 & \citep{raonic2026gencfd} & CC BY \\
Taylor--Green (GenCFD) & 3 & 262{,}144 & 10{,}000 & 720 & 32{,}768 & \citep{raonic2026gencfd} & CC BY \\
Cloud--shock & 5 & 262{,}144 & 6{,}000 & 720 & 32{,}768 & \citep{raonic2026gencfd,lye2020alsvinn} & CC BY \\
The Well, gravity cooling & 6 & 262{,}144 & 5{,}400 & 540 & 32{,}768 & \citep{ohana2024well,hirashima2023} & CC BY \\
The Well MHD$^{*}$ & 7 & 262{,}144 & -- & 100 & 32{,}768 & \citep{ohana2024well,burkhart2020cats} & CC BY \\
Convective boundary layer$^{*}$ & 4 & 2{,}097{,}152 & -- & 10 & 262{,}144 & \citep{raonic2026gencfd,raonic2026gencfddata} & CC BY \\
\multicolumn{8}{@{}l}{\emph{2D meshes and point clouds}} \\
Acoustic, disk & 1 & 16{,}431 & 23{,}940 & 5{,}040 & 848 & \citep{mousavi2025rigno} & CC BY \\
NACA 2412 (GAOT) & 1 & 8{,}000 & 5{,}000 & 256 & 568 & \citep{wen2025gaot} & none \\
Elasticity, linear & 5 & 15{,}074 & 16{,}384 & 512 & 1{,}145 & \citep{mousavi2026olbc} & CC BY \\
Elasticity, rubber & 5 & 15{,}074 & 8{,}192 & 251 & 1{,}145 & \citep{mousavi2026olbc} & CC BY \\
AirfRANS & 4 & 179{,}247 & 760 & 200 & 12{,}031 & \citep{bonnet2022airfrans} & ODbL 1.0 \\
Heat, L-domain$^{*}$ & 1 & 14{,}047 & -- & 5{,}040 & 768 & \citep{mousavi2025rigno} & CC BY \\
\multicolumn{8}{@{}l}{\emph{3D surfaces}} \\
NASA CRM & 4 & 454{,}404 & 95 & 44 & 38{,}523 & \citep{bekemeyer2025aasm,hines2023crm} & none \\
DrivAerNet++ & 4 & 443{,}106 & 500 & 150 & 31{,}234 & \citep{elrefaie2024drivaernetpp} & CC BY-NC \\
SuperWing & 3 & 32{,}768 & 8{,}000 & 1{,}000 & 2{,}718 & \citep{yang2025superwing} & CC BY-SA \\
Emmi-Wing surface & 4 & 353{,}019 & 500 & 100 & 21{,}756 & \citep{paischer2025emmi} & CC BY-NC \\
HiLiftAeroML surface & 4 & 262{,}144 & 500 & 100 & 22{,}394 & \citep{ashton2026hiliftaeroml} & CC BY \\
SHIFT crash & 6 & 376{,}593 & 800 & 160 & 37{,}551 & \citep{luminary2026shiftcrash} & CC BY-NC (gated) \\
SHIFT pump$^{*}$ & 4 & 286{,}968 & -- & 300 & 26{,}114 & \citep{luminary2026shiftpump} & CC BY-NC (gated) \\
DrivAerML surface$^{*}$ & 4 & 262{,}144 & -- & 50 & 25{,}410 & \citep{ashton2024drivaerml} & CC BY-SA \\
\multicolumn{8}{@{}l}{\emph{3D volume point clouds}} \\
Emmi-Wing volume & 5 & 262{,}144 & 500 & 100 & 28{,}635 & \citep{paischer2025emmi} & CC BY-NC \\
HiLiftAeroML volume & 6 & 262{,}144 & 500 & 100 & 28{,}760 & \citep{ashton2026hiliftaeroml} & CC BY \\
SuperWing volume & 5 & 262{,}144 & 500 & 100 & 27{,}201 & \citep{yang2025superwing} & CC BY-SA \\
DrivAerML volume$^{*}$ & 4 & 262{,}144 & -- & 50 & 31{,}550 & \citep{ashton2024drivaerml} & CC BY-SA \\
\bottomrule
\end{tabular}
}
\end{table}

We use only publicly available datasets, for training as well as for evaluation. \Cref{tab:datasets} lists them
with their licenses, as stated by their distributors in October 2026 (the Creative Commons licenses are version 4.0).
Every dataset is converted once into a common format of points, fields and splits; where a dataset comes with a
published split, we use it, so that our test items are the test items of the original benchmark.

\paragraph{Notices.} Figures and tables made from AirfRANS contain information from the AirfRANS dataset, which is made
available under the ODbL v1.0. Panels that show SuperWing or DrivAerML fields are adaptations of data licensed under
CC~BY-SA~4.0 and are shared under the same license.

\paragraph{2D grids.} All are $128^2$ and tokenized in $4\times4$ blocks (1,024 tokens per field).
\begin{itemize}
  \item \textbf{RiemannCurved, IEU Gauss, acoustic layered and Allen--Cahn}~\citep{herde2024poseidon}: compressible
        Euler flow from Riemann problems with curved interfaces (density, two velocities and pressure), incompressible
        flow from Gaussian vortices (two velocities), acoustic waves in a layered medium (the displacement; the wave
        speed is a static input and not tokenized) and Allen--Cahn dynamics (held out); IEU stands for incompressible Euler.
  \item \textbf{PDEBench CNS}~\citep{takamoto2022pdebench}: compressible Navier--Stokes with random periodic initial
        conditions, Mach number 1 and viscosities $\eta=\zeta=0.01$, the most compressible and least damped of the
        $128^2$ variants; density, pressure and two velocities at 21 times. Our test items lie within PDEBench's test
        split.
\end{itemize}

\paragraph{3D grids.} All are tokenized in $2^3$ blocks; all but the convective boundary layer (below) are $64^3$, with
32,768 tokens per field.
\begin{itemize}
  \item \textbf{Cylindrical shear}~\citep{raonic2026gencfd}: an incompressible cylindrical shear flow, three
        velocities.
  \item \textbf{Taylor--Green and cloud--shock}~\citep{raonic2026gencfd}: incompressible Taylor--Green vortices,
        simulated at $128^3$ and downsampled to $64^3$, at times 0.4 to 2.0 (three velocities), and the interaction of a
        shock with a cloud of high density, computed with the Alsvinn solver~\citep{lye2020alsvinn} (density, three
        momenta and energy). Our files of these three datasets are byte-identical to GenCFD's public release
        (Google Cloud bucket \texttt{gencfd}, CC~BY~4.0; ten trajectories of each also on
        Zenodo~\citep{raonic2026gencfddata}).
  \item \textbf{Gravity cooling}~\citep{ohana2024well,hirashima2023}: self-gravitating turbulence in the interstellar
        medium with radiative cooling, deposited from particle simulations onto $64^3$ (density, pressure, temperature
        and three velocities). The density spans many orders of magnitude, with sharp peaks where the gas collapses
        under gravity.
  \item \textbf{MHD}~\citep{ohana2024well,burkhart2020cats} (held out): compressible magnetohydrodynamic turbulence (density, three
        velocities and three magnetic field components).
\end{itemize}

\paragraph{2D meshes and point clouds.} Quadtree leaves with at most $n_{\max}$ nodes.
\begin{itemize}
  \item \textbf{Acoustic disk and heat L-domain}~\citep{mousavi2025rigno}: the wave equation on a disk (Wave-C-Sines in
        RIGNO, C for circle) and the heat equation in an L-shaped domain (held out), on fixed unstructured meshes of
        about 16,000 and 14,000 nodes.
  \item \textbf{NACA 2412}~\citep{wen2025gaot}: steady compressible Euler flow past 500 shape perturbations of the
        NACA 2412 airfoil at Mach 0.5 to 1.4, on adapted meshes subsampled to 8,000 points per case (density). We use
        GAOT's split.
  \item \textbf{Elasticity, linear and rubber}~\citep{mousavi2026olbc}: deformation of a plate with holes on a fixed
        mesh of 15,074 nodes under random boundary conditions on eight boundary segments (two displacements and three
        stresses). The linear set combines two materials with the same Poisson ratio; the rubber set is a compressible
        Neo-Hookean material at finite strain, whose stresses contain isolated spikes: the largest stress of an item
        has a median of 7.7 but reaches $1.6\times10^6$. We exclude the items with a stress above 1,000: 99 training
        samples and 5 of the 256 test samples, so that we test on 251.
  \item \textbf{AirfRANS}~\citep{bonnet2022airfrans}: Reynolds-averaged Navier--Stokes flow past NACA airfoils at
        Reynolds numbers $2$--$6\times10^6$ and angles of attack from $-5^\circ$ to $15^\circ$, on adapted meshes of
        about 180,000 nodes with a first wall cell of about $10^{-6}$ chords (two velocities, pressure and turbulent
        viscosity). We use the full regime of the original split.
\end{itemize}

\paragraph{3D surfaces.} Octree leaves with at most $n_{\max}$ points, built on the 3D coordinates.
\begin{itemize}
  \item \textbf{NASA CRM}: pressure and three skin-friction components on the wing--body surface of the Common
        Research Model, 454,404 points per item. All items are deformations of one surface mesh, with deflected
        control surfaces. It is case 4 of the AIAA applied aerodynamics surrogate modeling
        benchmark~\citep{bekemeyer2025aasm,hines2023crm}, whose public files ours equal bit for bit, and we use its split of 105 training items (95 for training and 10 for validation) and 44 test items.
  \item \textbf{DrivAerNet++}~\citep{elrefaie2024drivaernetpp}: pressure and wall shear stress on about 8,000 parametric
        car bodies, about 443,000 points per item.
  \item \textbf{SuperWing}~\citep{yang2025superwing}: pressure and skin friction on transonic wings, on a structured
        surface grid of $128\times256$ points.
  \item \textbf{Emmi-Wing}~\citep{paischer2025emmi}: pressure and wall shear stress on transonic wings in highly
        turbulent regimes, about 353,000 points per item.
  \item \textbf{HiLiftAeroML}~\citep{ashton2026hiliftaeroml}: pressure and wall shear stress on a high-lift aircraft
        configuration; each item is a uniform random subset of 262,144 of its 145 million surface nodes.
  \item \textbf{SHIFT crash and pump}~\citep{luminary2026shiftcrash,luminary2026shiftpump}: three displacements, the von Mises stress, the plastic
        strain and the thickness of the shell of a car in crash simulations (376,593 nodes), and pressure and wall shear stress in a pump (held
        out).
  \item \textbf{DrivAerML}~\citep{ashton2024drivaerml} (held out): pressure and wall shear stress on road cars; each
        item is a random subset of 262,144 of its 7.8 to 8.8 million surface points.
\end{itemize}

\paragraph{3D volume point clouds.} Octree leaves with at most $n_{\max}$ points. The volume fields of
Emmi-Wing~\citep{paischer2025emmi}, HiLiftAeroML~\citep{ashton2026hiliftaeroml} and SuperWing~\citep{yang2025superwing}
are used for training and those of DrivAerML~\citep{ashton2024drivaerml} are held out; each item is a subset of 262,144
points of the volume mesh, which keeps its refinement towards the body. HiLiftAeroML's far field is about 40 times
larger than the region that holds 99\% of its points, so a few far-field leaves are very large; its training windows
include their neighborhoods (\cref{app:windows}).

\paragraph{Geometry.} The shape corpora are ABC~\citep{koch2019abc} (CAD models), Thingi10K~\citep{zhou2016thingi10k}
(models for 3D printing) and Google Scanned Objects~\citep{downs2022gso} (scanned household items), under the Onshape
terms of use, a license per object, and CC~BY~4.0, respectively. We keep shapes that
are closed or orientable with at most 0.1\% boundary edges, repair up to eight non-manifold edges by removing their
faces, and drop shapes with touching or intersecting bodies and exact duplicates. This leaves 27,239 of 37,945 ABC
shapes, 5,102 of 9,996 Thingi10K shapes and 1,026 of 1,030 scanned objects. Each shape is sampled one to three times
on its surface by Poisson-disk sampling at one of three densities, uniformly, anisotropically or adaptively; candidates
on opposite-facing sheets do not suppress each other, so that thin parts keep points on both sides. The test benchmark
consists of 24 test shapes per corpus, each with a random rotation. The surfaces of SuperWing and DrivAerNet++ are used
with their own points. The NASA CRM geometry is held out of the geometry stream: every NASA CRM item, training or
test, is a deformation of the same aircraft, and about 63\% of the points of a test item coincide with those of a
training item, so training on them would leak the test geometry.

\paragraph{Convective boundary layer.} The held-out 3D grid at twice the resolution of every 3D training set
(\cref{tab:main}) is the dry convective planetary boundary layer of GenCFD~\citep{raonic2026gencfd}, a large-eddy
simulation with PyCLES~\citep{pressel2015pycles} in the setup of \citet{sullivan2011cbl}: three velocities and the
temperature on a $128^3$ grid that spans 5.12\,km horizontally with a spacing of 40\,m and 2.05\,km vertically with a
spacing of 16\,m, at 25 times 300\,s apart. We use only the ten trajectories of the public
release~\citep{raonic2026gencfddata}, which differ in their physical parameters. The test snapshots are those of
trajectories 1, 3, 5, 7 and 9 after one and two hours; the normalization of each field is computed from the same times
of trajectories 0, 2, 4, 6 and 8. Since the temperature varies by only about 1\% around its mean of 295\,K, we report the
relative $L^1$ error of the anomaly, $\sum|\hat u-u|/\sum|u-\bar u|$, with the sums over all cells of a snapshot and
$\bar u$ the mean of the field over the snapshot, averaged over the test snapshots. Blocks of $2^3$ cells give 262,144
tokens per field, 11 times fewer bits than 32-bit floats. The patch half-size $h_P$ is the only input of Ariadne that
depends on the absolute scale of the domain (\cref{app:inter-encoder}), and on every training grid it is $1/64$ of the
grid's side. With the $128^3$ grid in the unit cube, $2^3$ blocks would have $h_P=1/128$; we give them the training
value $h_P=1/64$, which lowers the error on trajectory 8 by 9\% against $h_P=1/128$ and by 6\% against $h_P=1/32$.
For the row of the boundary layer in \cref{tab:main}, every method is evaluated on the same test snapshots with the same
error and the mean over the four fields, at Ariadne's rate. Phaedra is the 3D convolutional tokenizer with $2^3$ cells
per token (\cref{app:cnn}), applied to the whole grid. SP is given its leaf size by the rule above, which selects
$h_P=1/64$ for it as well. The fine-tuned Ariadne is trained at $h_P=1/64$ on the 96 snapshots from 5 to 120 minutes of
trajectories 0, 2, 4 and 6, with the parameters, loss and peak learning rates of phase B (\cref{app:phases,tab:lr}):
10,000 steps of two windows of $16^3$ blocks with a rim of three blocks (\cref{app:windows}), a linear warm-up over 300
steps and a cosine decay to zero. Of the checkpoints every 1,000 steps, we keep the one with the lowest error on
trajectory 8, and its tokens are optimized with the recipe of \cref{tab:main} (\cref{app:inr}).
SIREN fits one network to the four fields of a snapshot, as on the other 3D grids, but to the fields minus their means,
which are stored in addition, so that its loss is the error reported; without this, the temperature, which varies by
only about 1\%, carries almost no weight in its loss. Its learning rate and number of steps are those with the lowest
error. NeurComp fits one network to each field, with 9-bit weight clusters (the better of 6 and 9 bits).

\section{Architecture}
\label{app:architecture}

\subsection{Field pre-processing}
\label{app:preprocess}
Each field is mapped once, before it reaches the model, by a fixed invertible transform. Its parameters are computed
from up to 262,144 values of the dataset's training split (the calibration split for held-out datasets) and stored
with the model. The first step is an affine normalization $z=(x-a_f)/b_f$:
\begin{itemize}
  \item by default, $a_f$ and $b_f$ are the mean and standard deviation;
  \item for datasets with spiky fields, such as surface pressure and shear-stress coefficients, they are the median
        and the interquartile-range estimate $b_f=(q_{0.75}-q_{0.25})/1.349$ of the standard deviation;
  \item where that range collapses (peaked or zero-inflated fields), they are the mean and standard deviation of the
        values clipped to their 0.1\% and 99.9\% quantiles.
\end{itemize}
Some fields still have extreme tails: near point loads, collapsing gas and geometric singularities, normalized values
reach $|z|$ of several hundred up to several million. Every field whose training values exceed $|z|=100$ is therefore
compressed by
\begin{equation}
  y=c\,\operatorname{asinh}(z/c),\qquad z=c\,\sinh(y/c),\qquad c=32 .
  \label{eq:asinh}
\end{equation}
For $|z|\ll c$ the map is the identity to first order, so ordinary values are untouched; in the tails it grows
logarithmically, $y\approx\operatorname{sign}(z)\,c\ln(2|z|/c)$. The rule selects 11 fields in five training datasets:
the density and pressure of the gravity-cooling turbulence, the three stresses of each of the two elastic plates, the
pressure and one wall-shear component of DrivAerNet++, and the plastic strain of the crash simulations. No field of
the held-out datasets crosses the threshold on its calibration split; the closest is the density of the
magnetohydrodynamic turbulence, with $\max|z|=94$. Ariadne is trained on $y$, and every reported error is computed after
inverting both maps, in physical units. The fixed transform complements the per-patch normalization of
\cref{eq:patchnorm}: it makes losses comparable across fields and datasets, and keeps the patch statistics, which the
tokens must encode, within a bounded range.

\subsection{Patch segmentation}
\label{app:patch-details}
A quadtree (2D) or octree (3D) partitions space recursively: a cell that is split is cut at its midpoint along every
axis into $2^d$ children with half its edge length. The construction starts from a uniform root grid of cells with edge
$h_0=L/b$ over the bounding box of the points, where $L$ is the box's longest side and $b=8$. Every cell that holds more
than $n_{\max}$ points is split, and its children are tested in turn, until every cell holds at most $n_{\max}$ points.
The cells that contain points are the leaves; empty cells are dropped. A maximum depth bounds the recursion: 12 by default, 16 on
the large surfaces and volumes, and 18 on AirfRANS, whose first wall cells are about $10^{-6}$ chords thick; a cell still too full at that depth
is cut into consecutive groups of $n_{\max}$ points, which happens for coincident points and for points closer together
than the finest cell. At $n_{\max}=32$,
a token summarizes on average 8--10 points on the volume point clouds, 10--16 on the surfaces and 13--19 on the 2D
meshes. For datasets whose samples share one geometry, training
also draws one of eight root grids shifted by a random fraction of $h_0$, so that patch boundaries do not always fall in
the same places; evaluation uses the unshifted grid. A leaf at depth $k$ has half-size $h_P=h_0/2^{k+1}$.

\subsection{Intra-patch encoder}
\label{app:intra-encoder}
Each point of a patch starts from its normalized value $r_j$ (\cref{eq:patchnorm}), a flag that marks 3D data, and a
Fourier encoding of its local coordinate $u_j$ with six octaves. Three message-passing layers of width 64 connect all
pairs of points in the patch, with edge features built from a Fourier encoding of the offset $u_k-u_j$ and its length.
Messages $m_{jk}=\mathrm{MLP}(W_q h_j + W_k h_k + W_e e_{jk})$ are averaged over the neighbors and added through a
residual MLP and a layer normalization. Attention pooling with four heads and mean pooling summarize the patch; together
with $(\mu_P,\log\sigma_P)$, with $\epsilon=10^{-4}$ in \cref{eq:patchnorm}, they form the patch feature $\xi_P$.

\subsection{Inter-patch encoder}
\label{app:inter-encoder}
Two message-passing layers of width 512 run over the patch graph, in which each patch is connected to its 12 nearest
patches by center distance, ties included. Node inputs are $[\xi_P,\log h_P,\log n_P,\delta_{3D}]$, where $n_P$ is the
number of points of the patch; edges carry a Fourier encoding of the center offset divided by the patch size, a signed
logarithm of the offset and the log ratio of the two patch sizes, all invariant to the absolute scale of the domain.
The update is residual, $\xi'_P=\xi_P+\mathrm{Mix}(\cdot)$, with a zero-initialized output, and runs in single precision.

\subsection{Phaedra quantization}
\label{app:quant}
A head maps $\xi'_P$ to a pre-quantization code with nine channels: eight morphology channels $v_P$ and one amplitude
channel. The amplitude channel passes through a finite scalar quantizer~\citep{mentzer2024fsq} with 1,024 levels, which
bounds it with a scaled $\tanh$, rounds it to the nearest level $a_P$ and passes gradients straight through the
rounding.

\paragraph{Learned morphology codebook.} The morphology channels are projected onto the unit sphere,
$\hat v_P=v_P/\max(\lVert v_P\rVert,10^{-6})$, so the morphology code keeps the direction of $v_P$ and discards its
length; the size of a patch's variation is carried by the patch statistics and the amplitude. Each patch is assigned
the code of largest cosine similarity (\cref{sec:quant}); since $\lVert\hat v_P-e_k\rVert^2=2-2\,e_k^\top\hat v_P$ for
unit vectors, this is also the nearest code on the sphere ($\hat v_P$ has unit norm whenever $\lVert v_P\rVert\ge10^{-6}$,
and the cosine similarity picks the same code in any case). The decoder reads the code itself, $z_P=[e_{k_P},a_P]$.

\paragraph{Gradients.} The encoder is trained with the straight-through estimator~\citep{vandenoord2017vqvae}: the
forward pass uses $e_{k_P}$, the backward pass treats it as $\hat v_P$, $\tilde v_P=\hat v_P+\mathrm{sg}(e_{k_P}-\hat
v_P)$, where $\mathrm{sg}$ is the stop-gradient. A commitment loss pulls each encoder output towards its code,
\begin{equation}
  \mathcal{L}_{\mathrm{commit}}=\frac{\beta}{|\mathcal{P}|}\sum_{P\in\mathcal{P}}\big\lVert\hat v_P-\mathrm{sg}(e_{k_P})\big\rVert^2,
  \qquad \beta=0.25,
\end{equation}
over the patches $\mathcal{P}$ of a micro-batch.

\paragraph{Codebook updates.} The codes receive no gradients. Each is the normalized exponential moving average of the
encoder outputs assigned to it~\citep{vandenoord2017vqvae}: with $n_k$ the number of patches of a micro-batch assigned
to code $k$,
\begin{equation}
  N_k\leftarrow\gamma N_k+(1-\gamma)\,n_k,\qquad
  S_k\leftarrow\gamma S_k+(1-\gamma)\sum_{P:\,k_P=k}\hat v_P,\qquad
  e_k=\frac{S_k}{\lVert S_k\rVert},\qquad \gamma=0.99 .
\end{equation}
At the first training micro-batch, every code is set to the normalized output of a randomly drawn patch, perturbed
slightly and renormalized, so that the codebook starts on the data. During training, a code whose average count $N_k$
falls below 0.01 is restarted in the same way at a random patch of the current micro-batch. Updates and restarts happen
only during training; tokenizing and decoding are a pure nearest-code lookup. On the test sets, the
tokens of a dataset use \CodesUsedMin{} to \CodesUsedMax{} of the 8,192 morphology codes and \LevelsUsedMin{} to
\LevelsUsedMax{} of the 1,024 amplitude levels, and their empirical entropy is \TokenEntropyMin{} to
\TokenEntropyMax{} bits per token (\cref{tab:codebook}), so an entropy coder would store them in fewer than 23 bits.

\begin{table}[!htbp]
  \centering
  \small
  \caption{Codebook usage of the encoder's tokens on the full test splits: the number of morphology codes and amplitude
  levels used, and the empirical entropy of the morphology, the amplitude and the whole token, in bits.
  $^{*}$Held out from training.}
  \label{tab:codebook}
  \begin{tabular}{@{}lrrrrr@{}}
\toprule
 & \multicolumn{2}{c}{codes used} & \multicolumn{3}{c}{entropy of the tokens (bits)} \\
\cmidrule(lr){2-3}\cmidrule(l){4-6}
dataset & morphology & amplitude & morphology & amplitude & token \\
\midrule
\multicolumn{6}{@{}l}{\emph{2D grids}} \\
RiemannCurved & 8{,}175 & 933 & 12.3 & 8.2 & 20.6 \\
IEU Gauss & 2{,}873 & 671 & 8.7 & 8.3 & 17.0 \\
Acoustic, layered & 4{,}865 & 772 & 9.0 & 7.6 & 16.6 \\
PDEBench CNS & 6{,}233 & 1{,}021 & 9.3 & 8.1 & 17.4 \\
Allen--Cahn$^{*}$ & 4{,}796 & 259 & 9.7 & 7.9 & 17.6 \\
\multicolumn{6}{@{}l}{\emph{3D grids}} \\
Cylindrical shear & 8{,}143 & 942 & 11.6 & 7.7 & 19.2 \\
Taylor--Green (GenCFD) & 8{,}086 & 688 & 12.1 & 8.2 & 20.3 \\
Cloud--shock & 8{,}167 & 1{,}022 & 6.5 & 5.5 & 12.1 \\
The Well, gravity cooling & 8{,}152 & 845 & 11.2 & 8.0 & 19.2 \\
The Well MHD$^{*}$ & 8{,}071 & 854 & 12.4 & 8.3 & 20.6 \\
\multicolumn{6}{@{}l}{\emph{2D meshes and point clouds}} \\
Acoustic, disk & 7{,}923 & 751 & 11.0 & 8.2 & 19.2 \\
NACA 2412 (GAOT) & 4{,}264 & 606 & 10.0 & 7.8 & 17.9 \\
Elasticity, linear & 5{,}977 & 1{,}016 & 9.4 & 7.6 & 17.0 \\
Elasticity, rubber & 5{,}908 & 1{,}022 & 9.9 & 8.5 & 18.4 \\
AirfRANS & 5{,}385 & 1{,}020 & 8.3 & 7.3 & 15.6 \\
Heat, L-domain$^{*}$ & 4{,}096 & 680 & 9.8 & 8.1 & 17.9 \\
\multicolumn{6}{@{}l}{\emph{3D surfaces}} \\
NASA CRM & 8{,}184 & 1{,}021 & 11.5 & 8.3 & 19.7 \\
DrivAerNet++ & 8{,}191 & 1{,}022 & 11.3 & 8.1 & 19.4 \\
SuperWing & 7{,}570 & 895 & 10.7 & 8.1 & 18.9 \\
Emmi-Wing surface & 8{,}002 & 1{,}003 & 9.3 & 8.2 & 17.4 \\
HiLiftAeroML surface & 8{,}191 & 1{,}017 & 11.6 & 8.1 & 19.7 \\
SHIFT crash & 8{,}191 & 1{,}020 & 10.2 & 7.5 & 17.7 \\
SHIFT pump$^{*}$ & 8{,}191 & 1{,}022 & 10.0 & 7.1 & 17.2 \\
DrivAerML surface$^{*}$ & 8{,}191 & 1{,}017 & 11.9 & 8.0 & 19.9 \\
\multicolumn{6}{@{}l}{\emph{3D volume point clouds}} \\
Emmi-Wing volume & 8{,}187 & 1{,}005 & 11.0 & 8.4 & 19.4 \\
HiLiftAeroML volume & 8{,}191 & 971 & 11.6 & 8.3 & 19.9 \\
SuperWing volume & 8{,}190 & 1{,}005 & 11.8 & 8.4 & 20.2 \\
DrivAerML volume$^{*}$ & 8{,}190 & 924 & 11.8 & 8.2 & 20.0 \\
\midrule
capacity & 8{,}192 & 1{,}024 & 13.0 & 10.0 & 23.0 \\
\bottomrule
\end{tabular}

\end{table}

\paragraph{What the two codes carry.}
\label{app:token-stats}
The statistics heads of the inter-patch decoder read the whole token $z_P$ (\cref{app:inter-decoder}), so the split of
the patch mean into the amplitude level and of the log standard deviation into the morphology code
(\cref{sec:encoder}) is learned, not imposed. We measure it on the encoder's tokens of 8 evenly spaced test items of
each of the \TsCount{} datasets, every field and patch. In every token we replace either the amplitude level or the
morphology code by that of a random patch of the same dataset and compare the mean squared change of the heads'
predictions $m^0_P$ and $s^0_P$ with their variance; a part that a prediction ignores gives zero, a part it depends on
entirely gives about two, as an independent new value would. Replacing the code changes $m^0_P$ by at most
\TsMeanCodeMax\% of its variance and replacing the level changes $s^0_P$ by at most \TsStdAmpMax\%, while the other
replacements change them by \TsMeanAmpMin{} and \TsStdCodeMin{} times their variance or more. Both predictions follow
the true statistics of the patch, with correlations of at least \TsCorrMeanMin{} ($m^0_P$ and $\mu_P$) and
\TsCorrStdMin{} ($s^0_P$ and $\log\sigma_P$). On the encoder's side, the amplitude level alone explains a median of
\TsRMeanAmpMed{} of the variance of $\mu_P$ over the datasets and the morphology code alone \TsRStdCodeMed{} of that of
$\log\sigma_P$, against \TsRMeanCodeMed{} and \TsRStdAmpMed{} for the reverse pairs (cross-fitted: one mean per level or
code from half of the items predicts the other half; patches with a single point are left out for $\log\sigma_P$).
These cross-fitted values are conservative, since a level or code seen in only one half is predicted by the overall
mean.

\subsection{Inter-patch decoder}
\label{app:inter-decoder}
Two heads read the patch mean and log standard deviation off the token alone, $(m^0_P,s^0_P)=\mathrm{MLP}(z_P)$. A token
mixer of four message-passing layers of width 512 over the same patch graph produces a context vector $\omega_P$ of width 128
from the node inputs $[z_P,m^0_P,s^0_P,\log h_P,\log n_P,\delta_{3D}]$, and two heads predict the patch mean $m_P$ and
log standard deviation $s_P$, clamped to $[-12,6]$, from $[z_P,\omega_P]$.

\subsection{Intra-patch decoder}
\label{app:intra-decoder}
The patch's shape function is a FiLM network~\citep{perez2018film} of width 512,
\begin{align}
  h_0 &= W_{\mathrm{in}}\,\phi(u) + W_{\mathrm{lat}}[z_P,\omega_P], &
  h_{i+1} &= h_i + \mathrm{GELU}\big(W_i h_i \odot (1+\gamma_i) + \beta_i\big), \nonumber\\
  g_P(u) &= w_{\mathrm{out}}^\top h_4, & i &= 0,\dots,3,
\end{align}
with modulations $(\gamma_i,\beta_i)$ computed from $[z_P,\omega_P]$ and a Fourier encoding $\phi$ of the local coordinate.
The patch value is $f_P(u)=m_P+e^{s_P}g_P(u)$, evaluated anywhere in the enlarged support $|u|_\infty\le1.5$, that is
up to $1.5\,h_P$ from the patch center. The \emph{owner} of a point is the leaf of the tree that contains it. With this
support, the owner's weight in \cref{eq:pou} is at least $b(2/3)^3\approx0.03$ (in 2D, $b(2/3)^2\approx0.1$), so the
denominator is bounded away from zero at every point inside a leaf; a query outside every leaf has no owner and is
decoded from the patches whose supports cover it, if any. The implementation also adds $10^{-6}$ to the owner's weight,
a guard needed only for supports without overlap. Where the owner changes, this makes the blend discontinuous, but by
less than $4\cdot10^{-5}$ times the difference between the values of the two patches, far below the reconstruction
error.

\subsection{Model size}
\label{app:size}
\Cref{tab:params} lists the parameters. The width of the inter-patch encoder and of the two decoders is the main
capacity knob; the intra-patch encoder is a small network, and widening it four times does not lower the error
(\cref{app:ablations}).

\begin{table}[!htbp]
  \centering
  \small
  \caption{Parameters of Ariadne. The patch-local decoder is used only in the first training phase and is not needed
  to tokenize or decode. The codebook is updated by moving averages, not by the optimizer, but is counted in the
  total.}
  \label{tab:params}
  \begin{tabular}{lr}
    \toprule
    component (width) & parameters \\
    \midrule
    intra-patch encoder (64) & \num{116937} \\
    inter-patch encoder (512) & \num{4369538} \\
    morphology codebook ($8{,}192\times8$) & \num{65536} \\
    inter-patch decoder (512) & \num{8035716} \\
    intra-patch decoder (512) & \num{1707521} \\
    patch-local decoder (training only) & \num{1117697} \\
    \midrule
    used to tokenize and decode & \num{14295248} \\
    \bottomrule
  \end{tabular}
\end{table}

\section{Training}
\label{app:training}

\subsection{Windows and micro-batches}
\label{app:windows}
Training operates on \emph{windows}, connected sets of patches cut from a sample. On 2D grids a window is a whole
$128^2$ sample. On 3D grids a window is a crop of $20^3$ patches with a rim of three patches that is encoded but not
scored. On meshes and point clouds, a window gathers whole leaves around a random seed until it holds about 48,000
points (64,000 for volumes), and only patches whose two-hop neighborhood lies inside the window are scored. In both
cases, a scored patch, its neighbors and the patches whose supports cover its points have exactly the tokens they have
in the full sample, since the inter-patch encoder that computes them reaches two hops. This does not hold for the
whole decoder: its token mixer has four message-passing layers, so the context vector of a scored patch, and those of
the patches overlapping its points, can still depend on tokens outside the window, and the window's edge can change
them. We accept this approximation in training; at test time every sample is encoded and decoded whole. On HiLiftAeroML volumes, whose far-field leaves are so large that their supports cover the whole region near the
body, a window also takes the two-hop neighborhood of every leaf that blocks at least 10\% of its scored leaves.

Every optimizer step processes one micro-batch per field data type and one micro-batch of geometry, six in total, so
that every data type is presented equally often. A field micro-batch draws windows until it holds at least 24,000
scored points (at most 160,000 encoded points), choosing a dataset of the type uniformly, except for the two elastic
plates, which share one slot, and a sample and a field uniformly within it. On point data, it also draws $n_{\max}$
once per micro-batch, 16, 32 or 64 with probabilities 0.25, 0.5 and 0.25, and, for datasets whose samples share one
geometry, a root-grid shift per window. The geometry micro-batch is described in \cref{app:geometry}.

\subsection{Training objective}
\label{app:loss}
All terms are computed on the transformed values $y$ of \cref{app:preprocess}. For a window $w$ with scored query
points $Q_w$ and scored patches $\mathcal{P}_w$, the window loss is
\begin{equation}
  \ell_w=\frac{1}{|Q_w|}\sum_{q\in Q_w}\big|\hat y(p_q)-y_q\big|
  +\lambda_{\mathrm{aux}}\,\frac{1}{|\mathcal{P}_w|}\sum_{P\in\mathcal{P}_w}
  \Big(\big|m^{0}_P-\mu_P\big|+\big|s^{0}_P-\log\sigma_P\big|\Big),
  \qquad \lambda_{\mathrm{aux}}=0.1 .
  \label{eq:winloss}
\end{equation}
The first term is the $L^1$ error of the blended reconstruction (\cref{eq:pou}). The second ties the statistics heads
of the inter-patch decoder, which read only the token, to the patch statistics of \cref{eq:patchnorm}; this forces the
token to encode the level and scale of its patch. The loss of a micro-batch $B_t$ of data type $t$ is
\begin{equation}
  \mathcal{L}_t=\frac{1}{\bar N_t}\sum_{w\in B_t}\ell_w+\mathcal{L}_{\mathrm{commit}}(B_t),
\end{equation}
where $\bar N_t$ is the running mean number of windows per micro-batch of type $t$. Dividing by this running mean,
rather than by the micro-batch's own number of windows, gives every drawn window the same expected weight, however many
other windows share its micro-batch. One optimization step minimizes the mean of the six micro-batch losses, with the
gradients accumulated over the micro-batches, so that each data type carries one sixth of the loss. Within a type,
every dataset is drawn equally often, except the two elastic plates, which share one slot and so are drawn half as
often each.

\subsection{Two-phase training}
\label{app:phases}
\paragraph{Phase A (steps 0--10k): patch-local tokenizer.} The intra-patch encoder, the quantization and a
\emph{patch-local} decoder are first trained without any communication between patches; the inter-patch encoder and
decoder are not used. The patch-local decoder has the architecture of the intra-patch decoder but sees only its own
token and the level and scale of the statistics heads, $f_P(u)=m^0_P+e^{s^0_P}g(u;z_P)$, evaluated at each patch's own
points. Phase A acts as a warm-up for the tokenizer, so that each patch is approximately correct before relationships
between patches are learned.

\paragraph{Phase B (steps 10k--300k): end to end with context.} At step 10k the inter- and intra-patch decoders are
initialized from the patch-local decoder so that every patch's field $f_P$ is unchanged: the weights on $z_P$ are
copied and the weights on the context vector are zero. Only the partition-of-unity blending of overlapping patches
(\cref{eq:pou}) is new. The patch-local decoder is then frozen, and the inter-patch
encoder starts from its zero-initialized output. Everything else trains end to end. This warm start avoids the jump in
the loss that randomly initialized decoders would cause.

\subsection{Optimization}
\label{app:optim}
We use AdamW ($\beta=(0.9,0.999)$, weight decay 0.01) with gradient clipping at a global norm of 1 and cosine
schedules (\cref{tab:lr}). In phase A the tokenizer's learning rate warms up linearly to $10^{-3}$ over 1,000 steps and
decays to $10^{-4}$ at step 10k. In phase B the tokenizer decays from $10^{-4}$ to zero, and the decoders and the
inter-patch encoder warm up over 1,000 steps and decay to zero at the final step. Here the tokenizer is the intra-patch
encoder with the quantization head and the statistics heads. The learning rates of the wide layers are divided by their
width relative to a narrow model of width 128, following the maximal-update
parametrization~\citep{yang2022tensorprogramsv}: under its assumptions, an Adam update at a fixed rate changes the
output of a layer about $k$ times as much when the layer is $k$ times wider, since the update of every input weight
has about the same size and they add up coherently.

\begin{table}[!htbp]
  \centering
  \small
  \caption{Peak learning rates (cosine schedules).}
  \label{tab:lr}
  \begin{tabular}{ll}
    \toprule
    parameter group & learning rate \\
    \midrule
    tokenizer, phase A & $10^{-3}\to10^{-4}$ \\
    tokenizer, phase B & $10^{-4}\to0$ \\
    inter- and intra-patch decoders & $1.25\times10^{-4}$ \\
    inter-patch encoder & $2.5\times10^{-5}$ \\
    steps & 10k (phase A) + 290k (phase B) \\
    \bottomrule
  \end{tabular}
\end{table}

Training runs in bf16 autocast, with the quantization, the encoder head, the inter-patch encoder, the statistics heads
and all reductions in single precision. One RTX 4090 trains the model, geometry included, at about 1.26 steps per
second, so the 300,000 steps take about 66 hours at its speed; the actual run was a chain of jobs on RTX 4090 and RTX
Pro 6000 GPUs. The
training data are copied to node-local disk at the start of each job. On rare surface micro-batches with very many
point--patch pairs, the intra-patch decoder evaluates in chunks with recomputation in the backward pass, which bounds
the memory without changing the result.

\section{Geometry}
\label{app:geometry}

\subsection{The coded field}
\label{app:geometry-field}
A shape is given by points $X=\{x_i\}$ sampled on its surface, with outward normals. The octree is built on these
points exactly as for a surface field (\cref{app:patch-details}), and the shape is coded as a field around its
surface. Let $\psi(y)$ be the signed distance from a point $y$ to the surface, positive outside. Each leaf $P$ carries a
lattice of $3\times3\times3$ \emph{carrier} points spanning its box, and the coded value at a carrier $y$ is
\begin{equation}
  \varsigma(y)=\frac{\psi(y)}{\ell(y)},
\end{equation}
where $\ell(y)$ is the length scale of the leaves at $y$, the leaf half-sizes blended with the partition-of-unity
weights of \cref{eq:pou}. Dividing by the leaf scale makes the coded field scale free: a plane through a leaf has the
same values whatever the size of the leaf. Unlike a physical field, whose normalization is fixed per dataset, the values
are normalized by their mean $\bar\varsigma$ and standard deviation $s_\varsigma$ over the item, two numbers that
the stored item keeps, and the carriers are the points of the patch for the intra-patch encoder. The geometry
therefore uses the same encoder, quantization and decoder as the fields, one 23-bit token per leaf. A shape is stored as
its octree, whose occupancy costs a few bits per leaf, and its tokens. The rate in \cref{tab:geometry} counts both,
divided by the number of surface points of the item.

\paragraph{Targets.} The signed distance is computed from the best description of the surface available:
\begin{itemize}
  \item \textbf{shape corpora}: the exact distance to the triangles of the source mesh, with the sign from the
        angle-weighted pseudo-normal of the closest feature, which is exact for closed, consistently oriented meshes;
  \item \textbf{SuperWing}: the distance to the quadrilaterals of its structured surface grid;
  \item \textbf{DrivAerNet++}: the signed distance to the tangent planes of the two nearest surface points on the side
        of the nearest point, with the oriented normals of the source mesh. Taking the planes from one side only keeps
        the sign correct near thin parts, where the nearest points of the two sides would otherwise cancel;
  \item \textbf{NASA CRM} (held out of the geometry stream): the same construction from its stored surface points and
        normals.
\end{itemize}

\subsection{Decoding the surface}
\label{app:geometry-decode}
The decoder evaluates $\varsigma$, and so $\psi$, at any point inside the leaves; the zero level of $\psi$ is the level
$-\bar\varsigma/s_\varsigma$ of the normalized field. The surface is extracted as this level set of the decoded field:
marching cubes on a lattice with a spacing of about one median point spacing $\bar s$, restricted to the band of leaves
that contain surface points, followed by Newton steps of each vertex onto the zero level,
$y\leftarrow y-\psi(y)\,\nabla \psi(y)/\max(\lVert\nabla \psi(y)\rVert^2,10^{-12})$, with the gradient from central
differences of the decoded field. The spacing $\bar s$ is the third number the stored item keeps.

\subsection{Training}
\label{app:geometry-training}
The geometry micro-batch draws shapes from ABC, Thingi10K, Google Scanned Objects, SuperWing and DrivAerNet++ with
weights 1.5, 1, 0.5, 1 and 1, and builds windows of leaves around random seeds as for the surfaces. Its leaves use
$n_{\max}\in\{16,32,64\}$, as for the fields. The queries of a window are the carriers of its scored leaves and
\emph{geometry sites}: lattice points near the surface and surface points jittered by up to one spacing, where the
Newton steps of the decoder evaluate the field. The loss of a window has four parts:
\begin{itemize}
  \item the $L^1$ error of the decoded field at the queries and the auxiliary loss of the statistics heads, as for the
        fields (\cref{eq:winloss});
  \item a geometric term at the sites: with $Y$ a site, $X=Y+hD$ one decoded Newton step from it, $p^*$ the nearest
        true surface point with normal $n^*$, and $X^*$ the Newton step of the exact field,
        \begin{equation}
          \mathcal{L}_{\mathrm{geo}}=\frac{1}{h}\Big(\big|n^{*\top}(X-p^*)\big|+0.25\,\big\lVert X-X^*\big\rVert\Big),
        \end{equation}
        where $h$ is the half-size of the site's leaf;
  \item a gradient term at 2,000 sites per window, the $L^1$ error of the decoded gradient by central differences with
        a step of $0.1\,\bar s$, with weight 0.3;
  \item for the shape corpora, a weight $1+\alpha\exp(-d_2/(\sigma\bar s))$ on the field loss, where $d_2$ is the
        distance from a query to the nearest surface sample whose normal faces away from the normal at the query's
        closest surface point, with $\alpha=1{,}000$ and $\sigma=0.3$. It is large inside and around thin plates, in
        narrow slots and at sharp tips, where a single distance field has a kink between two nearby sheets.
\end{itemize}
In phase A, the geometry is trained like a field, with the patch-local decoder on the carriers.

\paragraph{Augmentation.} The token is not invariant to rotations, and the shapes of the corpora come in arbitrary
orientations. Every visit of a corpus shape applies a random rotation, and the leaves are rebuilt on the rotated
points. Every visit of a wing or a car applies, with probability 0.5, a random symmetry of the cube, which mixes the
axis along which their thin parts are oriented. Further, with probability 0.5 the density of the points is reduced
inside up to six random balls, to between $2^{-9}$ and $2^{-2}$ of its value (except on SuperWing), the logarithm of
the leaf scale that enters the encoder is shifted by a random amount in $[-1,1]$, and, for the corpora, with probability 0.75 the leaves are built from a denser point set of the mesh: its vertices, the centroids of
gaps between them and a uniform fill. These augmentations teach the token the range of leaf sizes, densities and
orientations of the held-out NASA CRM, whose wing and tail skins face a different axis than those of the wings in
training, and whose sampling density varies by two orders of magnitude.

\subsection{Metrics}
\label{app:geometry-metrics}
The decoded surface is represented by the vertices of its extraction, and both metrics are in units of the median
spacing $\bar s$ of the item's surface points:
\begin{itemize}
  \item \textbf{acc}: the mean distance from every decoded vertex to the true surface, computed against the source mesh for the corpora and the structured grid for SuperWing, and against a
        triangulation of the surface points otherwise;
  \item \textbf{missed}: the share of the item's surface points with no decoded vertex within $\bar s$;
  \item \textbf{stray}: the share of decoded vertices farther than $3\bar s$ from the true surface, at most 0.02\% on
        the test shapes and SuperWing, 0.09\% on NASA CRM and up to 1.2\% on DrivAerNet++ ($n_{\max}=32$); they are
        included in acc.
\end{itemize}
The test shapes of the corpora have between 954 and 62,291 surface points (median 6,713). The extraction lattice is
about as fine as the points, so the decoded surface is resolved at a fraction of their spacing.
\Cref{tab:geometry} gives both metrics with the encoder's tokens at three leaf sizes.

\begin{table}[!htbp]
  \centering
  \small
  \caption{Geometry tokenized by Ariadne, with the encoder's tokens, on the test shapes of the three corpora (at three
  leaf sizes) and on the aerodynamic bodies ($n_{\max}=32$). Bits per point: tokens and octree, per surface point.
  Acc: mean distance of every vertex of the decoded surface to the true surface; missed: true points with no decoded point within one
  spacing; both in median point spacings. $^{*}$Held out of the geometry stream.}
  \label{tab:geometry}
  \begin{tabular}{@{}lrrrrr@{}}
\toprule
dataset & test items & $n_{\max}$ & bits / point & acc (spacings) & missed (\%) \\
\midrule
\multicolumn{6}{@{}l}{\emph{Shape corpora}} \\
ABC & 24 & 16 & 4.95 & 0.063 & 2.0 \\
 &  & 32 & 2.60 & 0.096 & 3.6 \\
 &  & 64 & 1.60 & 0.134 & 8.2 \\
Thingi10K & 24 & 16 & 4.78 & 0.055 & 1.2 \\
 &  & 32 & 2.57 & 0.094 & 2.2 \\
 &  & 64 & 1.47 & 0.136 & 4.1 \\
GSO & 24 & 16 & 4.96 & 0.067 & 0.6 \\
 &  & 32 & 2.27 & 0.111 & 1.6 \\
 &  & 64 & 1.49 & 0.152 & 3.3 \\
\multicolumn{6}{@{}l}{\emph{Aerodynamic bodies}} \\
SuperWing & 16 & 32 & 2.20 & 0.026 & 1.8 \\
DrivAerNet++ & 8 & 32 & 1.87 & 0.096 & 0.4 \\
NASA CRM$^{*}$ & 8 & 32 & 2.31 & 0.132 & 3.3 \\
\bottomrule
\end{tabular}

\end{table}

\subsection{Comparison with point-cloud codecs}
\label{app:geometry-rd}
\begin{figure}[!htbp]
  \centering
  \includegraphics[width=\textwidth]{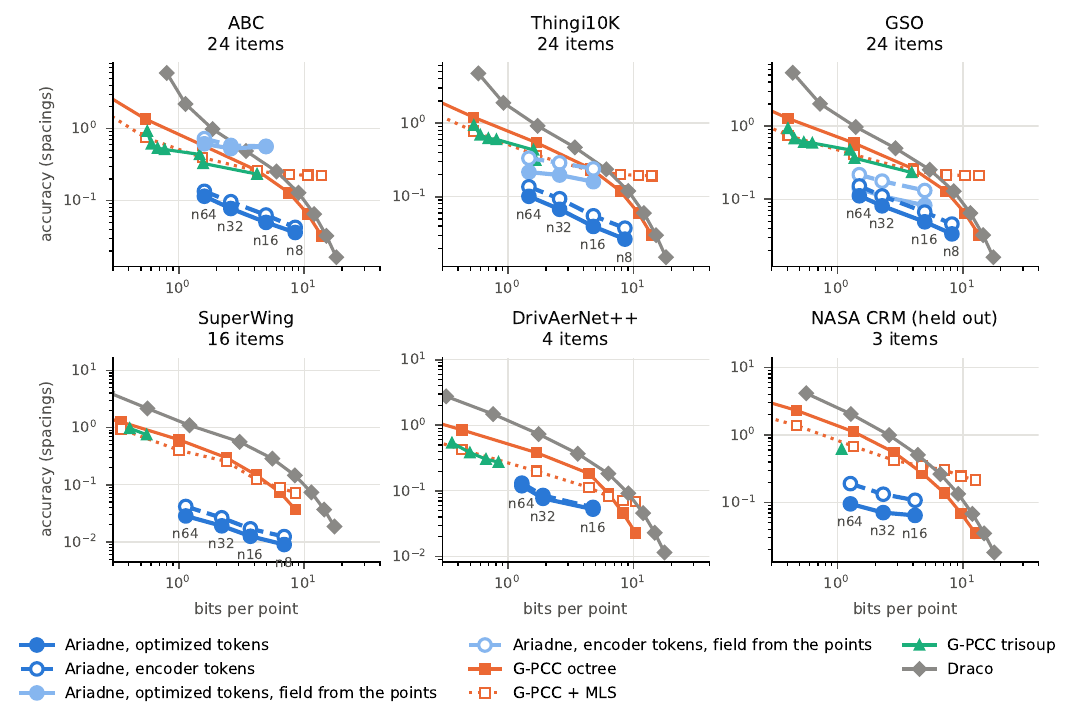}
  \caption[Geometry against point-cloud codecs]{Surface error (acc, in median point spacings; lower is better) against
  bits per surface point on the six geometry sets. Ariadne with the encoder's tokens (dashed) and with optimized tokens
  (\cref{sec:analysis}; solid) at leaves of 64 to 8 points; on the shape corpora also with the coded field built from
  the points and their normals alone (light blue). The codecs at their settings: G-PCC with octree coding, the same with
  its points projected onto local planes after decoding (MLS), G-PCC trisoup, and Draco.}
  \label{fig:geometry-rd}
\end{figure}

\paragraph{Codecs.} All codecs code the same points as Ariadne, after the same random rotation of the corpus shapes,
and are run at settings relative to the native depth $D_0=\mathrm{round}(\log_2(\text{extent}/\bar s))$ of each item, so
that the settings of every item bracket Ariadne's rates:
\begin{itemize}
  \item \textbf{G-PCC octree} (MPEG reference software TMC13, version 23, with direct coding of isolated points, planar
        mode and quad-tree/binary-tree partitions): the points voxelized at depths $D_0-5$ to $D_0+3$, coded
        losslessly and decoded at the voxel centers;
  \item \textbf{G-PCC with planar projection (MLS)}: the decoded voxel centers projected once onto the plane fitted to
        their 16 nearest decoded neighbors, a decoder-side step that costs no bits;
  \item \textbf{G-PCC trisoup}: nine combinations of depth and node size;
  \item \textbf{Draco} (compression level 10, kd-tree coding): quantization with $D_0-4$ to $D_0+4$ bits.
\end{itemize}

\paragraph{Matched rate.} For each item, every codec's metrics are read off its own rate--distortion curve at Ariadne's
bits per point: at each rate, the codec's setting with the lowest symmetric Chamfer distance at or below that rate,
interpolated in log--log between its settings and never extrapolated. One setting supplies all metrics, so that a
setting which leaves holes never defines the accuracy. The ratios in \cref{tab:geometry-rd} are geometric means over
the items, the strongest codec being the best of the four on each item. Ariadne's rate includes its octree, which is
not entropy coded. With the encoder's tokens instead of the optimized ones, the same ratios at leaves of 64, 32 and 16
points are \GeoRdEncABC{} on ABC, \GeoRdEncThingi{} on Thingi10K, \GeoRdEncGSO{} on GSO, \GeoRdEncSW{} on
SuperWing, \GeoRdEncDN{} on DrivAerNet++, and \GeoRdEncCRM{} on NASA CRM. With the field built from the points and
their normals (\cref{tab:geometry-rd-points}), they are \GeoRdPtsEncMin{} to \GeoRdPtsEncMax{} for the encoder's tokens.

\paragraph{What each method reads.} The codecs code positions only. Ariadne's encoder reads the coded field of
\cref{app:geometry-field}: the signed distance to the source mesh for the shape corpora, to the surface grid for
SuperWing, and the field built from the points and the normals stored with the data for DrivAerNet++ and NASA CRM.
\Cref{tab:geometry-rd-points} repeats the shape corpora with the field built from the points and their normals alone.
On DrivAerNet++ and NASA CRM, the truth is a triangulation of the stored points, whose holes and overlaps can count
Ariadne's samples between the points as stray, but not the codecs' points; this is conservative for Ariadne. NASA CRM
has 3 test items here (one aircraft, held out of the geometry stream) and DrivAerNet++ 4.

\paragraph{Summary.} From \GeoRdBitsMin{} to \GeoRdBitsMax{} bits per point, the strongest of the four classical codecs
has \GeoRdEncMin{} to \GeoRdEncMax{} times the surface error of Ariadne's tokens on all six sets, including the held-out
NASA CRM, and \GeoRdOptMin{} to \GeoRdOptMax{} times that of the optimized tokens, in geometric mean over the items
(\cref{fig:geometry-rd}). With the field built from the points and their normals alone, the optimized tokens remain
\GeoRdPtsOptMin{} to \GeoRdPtsOptMax{} times more accurate than the strongest codec on the shape corpora, while the encoder's tokens are about level with it on ABC (\cref{tab:geometry-rd-points}). Above about 3 bits
per point, the codecs, which decode near-copies of the points, come closer. The optimized tokens of the geometry follow
\cref{app:latent} with 200 annealing steps.

\paragraph{A learned codec.} SparsePCGC~\citep{wang2023sparsepcgc} codes the occupancy of a voxel octree with sparse
convolutions, scale by scale, with lossy settings that drop or upsample the finest scales. We re-implemented its models in
PyTorch so that the published checkpoints load unchanged, and checked them on the authors' 8iVFB test clouds: bits per
point within 0.0005 and D1 PSNR within 0.0001\,dB of the published values. Besides the published weights, trained on
ShapeNet, we fine-tune them on the training splits of the three shape corpora (8,772 randomly rotated items, 6,000 Adam
steps of the authors' objective). Each item is swept over seven voxelization depths, at each with the lossless coder and
six lossy settings decoded with three top-$k$ ratios each, and read off its curve at Ariadne's rate as the other codecs, with and
without the planar projection of G-PCC + MLS. The fine-tuned weights are \GeoPcgcGainMin{}--\GeoPcgcGainMax\% more accurate
than G-PCC on the shape corpora and \GeoPcgcGainDN\% on DrivAerNet++, but \GeoPcgcLossSW\% less accurate on SuperWing, whose thin, sparse skins are
far from its training data; \cref{tab:main} reports them. With them among the codecs, Ariadne's optimized tokens are
still \GeoRdLearnedOptMin{} to \GeoRdLearnedOptMax{} times more accurate than the strongest codec at every leaf size.

\paragraph{A neural field per shape.} To test per-sample fitting on geometry, we replace only the tokens: for every item
and leaf size, one SIREN~\citep{sitzmann2020siren} (five sine layers, $\omega_0=15$) fits the signed distance that Ariadne's
encoder reads (\cref{app:geometry-field}), in point spacings and clipped to four of them, with the weights stored in at most Ariadne's token bits (half
precision, the first layer in single precision). The leaf tree, its bits, the decoding of \cref{app:geometry-decode} and
the metric are Ariadne's. The network is fitted for 100,000 Adam steps to the weighted $L^1$ error at samples in the
leaves and in a band around the surface, with the learning rate and depth chosen per item by the training loss, never
by the true surface; a fit takes 140 to 290\,s on an RTX 4090. At leaves of 32 points, its mean surface error is lower than that of the strongest codec on
\GeoSirenBeatsCodec{} of the six sets, but \GeoSirenOverEncMin{} to \GeoSirenOverEncMax{} times that of Ariadne's encoder
tokens and \GeoSirenOverOptMin{} to \GeoSirenOverOptMax{} times that of the optimized tokens (\cref{tab:main}). Within
$3\bar s$ of the true surface, its vertices are closer to it than Ariadne's on SuperWing and NASA CRM, large smooth
surfaces on which most leaves are locally flat. A single network fitted to the whole shape, however, also creates
spurious pieces of surface away from it: \GeoSirenStrayMin{} to \GeoSirenStrayMax\% of its vertices lie farther than
$3\bar s$ from the true surface, against at most \GeoAriStrayMax\% for Ariadne's tokens, and on these two sets they
account for most of its error.

\begin{table}[!htbp]
  \centering
  \footnotesize
  \caption{Surface error (acc, in median point spacings) at matched bits per point. The codecs are read off their
  rate--distortion curves at Ariadne's rate; missed: true points without a decoded point within one spacing.
  $^{*}$Ariadne's rate lies beyond some items' settings of this codec; mean over the items it covers (--: under half
  of them). $^\dagger$Held out of the geometry stream.}
  \label{tab:geometry-rd}
  \resizebox{\textwidth}{!}{\begin{tabular}{llrrrrrrrrrr}
\toprule
 & & & \multicolumn{2}{c}{Ariadne accuracy} & \multicolumn{4}{c}{classical codec at the same rate} & best codec / & \multicolumn{2}{c}{missed surface} \\
\cmidrule(lr){4-5}\cmidrule(lr){6-9}\cmidrule(lr){11-12}
dataset & leaf & bits/pt & encoder & optimized & G-PCC oct. & + MLS & trisoup & Draco & Ariadne opt. & Ariadne opt. & best codec \\
\midrule
ABC & 64 & 1.60 & 0.134 & 0.115 & 0.542 & 0.367 & 0.352 & 1.252$^*$ & 3.9$\times$ & 3.2\% & 9.4\% \\
 & 32 & 2.60 & 0.096 & 0.078 & 0.369 & 0.298 & 0.337$^*$ & 0.724 & 4.7$\times$ & 2.2\% & 7.4\% \\
 & 16 & 4.95 & 0.063 & 0.050 & 0.210 & 0.244 & -- & 0.323 & 5.0$\times$ & 2.3\% & 1.6\% \\
 & 8 & 8.46 & 0.042 & 0.036 & 0.103 & 0.228 & -- & 0.141 & 4.5$\times$ & 1.6\% & 0.0\% \\
\midrule
Thingi10K & 64 & 1.47 & 0.136 & 0.101 & 0.539 & 0.385 & 0.431 & 1.324 & 4.0$\times$ & 2.6\% & 8.6\% \\
 & 32 & 2.57 & 0.094 & 0.068 & 0.369 & 0.298 & 0.366$^*$ & 0.628 & 4.7$\times$ & 1.4\% & 7.9\% \\
 & 16 & 4.78 & 0.055 & 0.039 & 0.216 & 0.223 & -- & 0.308 & 5.4$\times$ & 0.7\% & 2.1\% \\
 & 8 & 8.52 & 0.037 & 0.027 & 0.101 & 0.200 & -- & 0.134 & 4.7$\times$ & 0.5\% & 0.0\% \\
\midrule
GSO & 64 & 1.49 & 0.152 & 0.111 & 0.509 & 0.357 & 0.391 & 0.943 & 3.5$\times$ & 1.9\% & 6.0\% \\
 & 32 & 2.27 & 0.111 & 0.081 & 0.381 & 0.295 & 0.371 & 0.607 & 3.9$\times$ & 1.1\% & 5.4\% \\
 & 16 & 4.96 & 0.067 & 0.049 & 0.205 & 0.230 & -- & 0.278 & 4.1$\times$ & 0.5\% & 1.4\% \\
 & 8 & 8.16 & 0.046 & 0.034 & 0.103 & 0.215 & -- & 0.135 & 3.5$\times$ & 0.4\% & 0.0\% \\
\midrule
SuperWing & 64 & 1.14 & 0.042 & 0.028 & 0.547 & 0.371 & 0.749 & 1.157 & 13.1$\times$ & 2.0\% & 28.1\% \\
 & 32 & 2.20 & 0.026 & 0.019 & 0.315 & 0.262 & 0.690$^*$ & 0.710 & 13.8$\times$ & 1.8\% & 6.3\% \\
 & 16 & 3.72 & 0.017 & 0.013 & 0.169 & 0.140 & -- & 0.448 & 11.2$\times$ & 1.2\% & 0.0\% \\
 & 8 & 6.92 & 0.012 & 0.009 & 0.061 & 0.084 & -- & 0.200 & 6.9$\times$ & 0.7\% & 0.0\% \\
\midrule
DrivAerNet++ & 64 & 1.29 & 0.131 & 0.120 & 0.447 & 0.231 & 0.274 & 0.950 & 2.3$\times$ & 0.3\% & 5.1\% \\
 & 32 & 1.90 & 0.085 & 0.077 & 0.351 & 0.186 & 0.274 & 0.680 & 2.7$\times$ & 0.3\% & 4.7\% \\
 & 16 & 4.74 & 0.056 & 0.053 & 0.158 & 0.104 & -- & 0.260 & 2.1$\times$ & 0.3\% & 0.2\% \\
\midrule
NASA CRM$^\dagger$ & 64 & 1.27 & 0.190 & 0.095 & 1.163 & 0.707 & 0.637 & 2.064 & 6.7$\times$ & 5.5\% & 60.5\% \\
 & 32 & 2.32 & 0.133 & 0.071 & 0.666 & 0.479 & 0.637 & 1.112 & 6.8$\times$ & 2.9\% & 58.1\% \\
 & 16 & 4.15 & 0.108 & 0.064 & 0.326 & 0.364 & 0.637 & 0.541 & 5.1$\times$ & 0.8\% & 14.4\% \\
\bottomrule
\end{tabular}
}
\end{table}

\begin{table}[!htbp]
  \centering
  \footnotesize
  \caption{The shape corpora with Ariadne's coded field built from the points and their normals instead of the source
  mesh: surface error (acc, in median point spacings) at the same rates as in \cref{tab:geometry-rd}.}
  \label{tab:geometry-rd-points}
  \resizebox{\textwidth}{!}{\begin{tabular}{llrrrrrrr}
\toprule
 & & & \multicolumn{2}{c}{field from the mesh} & \multicolumn{2}{c}{field from the points} & strongest codec & best codec / \\
\cmidrule(lr){4-5}\cmidrule(lr){6-7}
dataset & leaf & bits/pt & encoder & optimized & encoder & optimized & at the same rate & Ariadne opt.\ (points) \\
\midrule
ABC & 64 & 1.60 & 0.134 & 0.115 & 0.723 & 0.614 & 0.311 & 1.7$\times$ \\
 & 32 & 2.60 & 0.096 & 0.078 & 0.582 & 0.527 & 0.246 & 1.7$\times$ \\
 & 16 & 4.95 & 0.063 & 0.050 & 0.565 & 0.563 & 0.168 & 1.3$\times$ \\
\midrule
Thingi10K & 64 & 1.47 & 0.136 & 0.101 & 0.334 & 0.216 & 0.352 & 2.1$\times$ \\
 & 32 & 2.57 & 0.094 & 0.068 & 0.289 & 0.197 & 0.261 & 1.9$\times$ \\
 & 16 & 4.78 & 0.055 & 0.039 & 0.239 & 0.160 & 0.169 & 1.6$\times$ \\
\midrule
GSO & 64 & 1.49 & 0.152 & 0.111 & 0.217 & 0.139 & 0.339 & 2.9$\times$ \\
 & 32 & 2.27 & 0.111 & 0.081 & 0.177 & 0.110 & 0.271 & 3.0$\times$ \\
 & 16 & 4.96 & 0.067 & 0.049 & 0.132 & 0.083 & 0.169 & 2.5$\times$ \\
\bottomrule
\end{tabular}
}
\end{table}

\subsection{Whole samples}
\label{app:e2e}
\Cref{sec:geometry} stores whole CFD surface samples as Ariadne's tokens. The items are those of the codec comparison:
16 SuperWing, 4 DrivAerNet++ and 3 NASA CRM test samples, \EeItems{} in all, coded with the final model and no
fine-tuning.

\paragraph{Stream.} In decoding order, one sample consists of:
\begin{itemize}
  \item \textbf{frame:} the corner and extent of the bounding box, the mean and standard deviation of the coded
        geometry field (\cref{app:geometry-field}) and the median point spacing that sets the extraction lattice
        (\cref{app:geometry-decode}), seven single-precision numbers;
  \item \textbf{geometry octree:} the leaves of the level-set geometry at $n_{\max}=64$, 32 or 16 (a bitmap of the base
        grid, eight occupancy bits per internal node and a split flag per node; not entropy coded);
  \item \textbf{geometry tokens:} one 23-bit level-set token per leaf (\cref{app:geometry-field});
  \item \textbf{field tree:} the patches of the stored points at $n_{\max}=32$, the patches of the standard evaluation.
        At geometry leaves of 32 points they are the geometry's own leaves and cost nothing; at 64 or 16 points the
        field tree is coded as a refinement or a coarsening of the geometry octree;
  \item \textbf{point counts:} the number of stored points in each field patch, 5 bits per patch, since the decoder's
        mixer reads the logarithm of the count (\cref{app:inter-decoder}) and cannot rebuild it from the decoded surface;
  \item \textbf{field tokens:} one 23-bit token per patch and field.
\end{itemize}
The rate is the stream's bits divided by the number of stored points, pooled over the items; the reference is 96 bits
of coordinates plus 32 bits per field and point. Entropy-coded rates use the empirical entropy of the codes and of the
levels per dataset (with the Miller--Madow correction), as a static code known to the decoder (\cref{tab:codebook}).
These rates are estimates, not bounds: an arithmetic coder adds at most a few bits per stream to the cost of its code,
but a code fitted to the training tokens costs more on the test tokens than their own empirical entropy. The trees and
the frame are never entropy coded.

\paragraph{Decoding and errors.} The geometry is decoded as in \cref{app:geometry-decode}, and one sample is kept per
voxel of one point spacing, about one sample per spacing of the stored points. Each sample takes the field patch that
contains it, or the nearest one, and the fields are evaluated there with the partition of unity. We report:
\begin{itemize}
  \item the field error at the stored points, the standard evaluation;
  \item the field error on the decoded surface, against the stored values interpolated linearly on the triangulation
        of the truth at each sample's closest point. The nearest stored value is a poor reference: it differs from the
        interpolation by \EeFloorMin{} to \EeFloorMax\% on its own;
  \item a control with the same samples moved to their closest points on the true surface, whose difference from the
        previous error is the effect of the geometry error;
  \item the error at the stored points weighted by the area of each point on the truth triangulation, the
        counterpart of the area-uniform decoded samples.
\end{itemize}
On NASA CRM, and on DrivAerNet++ at geometry leaves of 16 points, the field errors on the decoded surface use a fixed
random subset of one million decoded samples (CRM decodes 3.4 to 6.2 million per item).

\begin{figure}[!htbp]
  \centering
  \includegraphics[width=\textwidth]{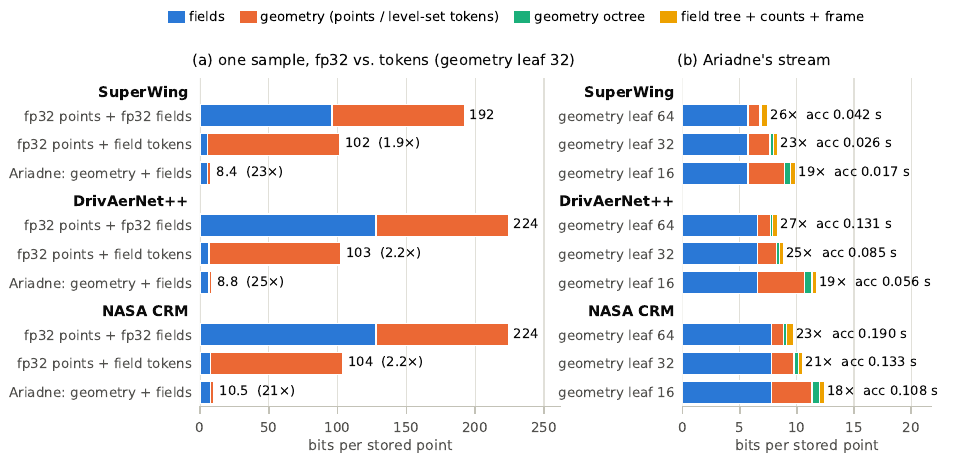}
  \caption{Bits per stored point of whole CFD surface samples, geometry and fields, pooled over the test items (16
  SuperWing, 4 DrivAerNet++ and 3 NASA CRM samples; the CRM geometry is held out). (a) Single-precision coordinates and
  fields; single-precision coordinates with Ariadne's field tokens; and the whole sample as Ariadne's tokens with
  geometry leaves of 32 points, with the ratio to the first. (b) Ariadne's stream with geometry leaves of 64, 32 and 16
  points: field tokens, level-set tokens, the geometry octree, and the side information (field tree, points per patch
  and frame), with the ratio and the accuracy of the decoded surface (acc, in median point spacings $s$).}
  \label{fig:e2e}
\end{figure}

\paragraph{Results.} The rates of \cref{tab:main} count the field tokens alone. On the CFD surfaces, whose geometry changes
from sample to sample, the decoder also needs the points, and with their coordinates in single precision a sample is
only \EePointsRatioMin{} to \EePointsRatioMax{} times smaller than with coordinates and fields in single precision. We
therefore store \EeItems{} test samples of SuperWing, DrivAerNet++ and the held-out NASA CRM geometry entirely as
Ariadne's tokens: the surface as level-set tokens, and the fields as tokens on the patches of the stored points, whose
tree at leaves of 32 points is the geometry's own octree (\cref{fig:e2e}). Besides the tokens, the
stream holds the octree, the number of points in each patch, which the decoder reads, and seven numbers per item: the
bounding box, the normalization of the geometry field and the point spacing. The decoder
reconstructs the surface, samples it about once per point spacing and evaluates the fields there. A sample then costs
\EeBitsMin{} to \EeBitsMax{} bits per point, \EeRatioMin{} to \EeRatioMax{} times less than in single precision
(\EeRatioEcMin{} to \EeRatioEcMax{} times with entropy-coded tokens), and \EeRatioAllMin{} to \EeRatioAllMax{} times
with geometry leaves of 16 to 64 points. The field tokens take \EeFieldShareMin--\EeFieldShareMax\% of the bits, the
geometry \EeGeoShareMin--\EeGeoShareMax\% and the side information \EeSideShareMin--\EeSideShareMax\%. The strongest of
G-PCC and Draco would need \EeCodecFactorMin{} to \EeCodecFactorMax{} times Ariadne's geometry bits for the same surface
accuracy, which would leave a sample at \EeCodecRatioMin{} to \EeCodecRatioMax{} times. On the decoded surface, the
fields deviate from the linearly interpolated truth by \EeErrDecodedMin{} to \EeErrDecodedMax\%, and at the same
samples moved onto the exact surface by \EeErrTrueMin{} to \EeErrTrueMax\%: the geometry error adds \EeGeoCostMin{}
to \EeGeoCostMax\% to the field error. The decoded samples cover the surface uniformly, while the stored points cluster
where the fields vary most; weighted by surface area, the error at the stored points is \EeErrAreaMin{} to
\EeErrAreaMax\%.

\paragraph{Variants.} The point counts are worth their bits: estimating them from the decoded surface instead raises
the error at the stored points \EeNoCountsSW{} times on SuperWing and \EeNoCountsCRM{} times on NASA CRM (by
\EeNoCountsDN\% on DrivAerNet++, whose mesh is nearly uniform). Building the field patches on the decoded surface instead
of sending the stored points' tree costs two to three times the bits with every decoded sample as a point, and is
less accurate at a matched number of points. Optimized tokens at the same bits (\cref{sec:analysis}) lower the field
error by \EeOptStoredMin{} to \EeOptStoredMax\% at the stored points and by \EeOptDecodedMin{} to \EeOptDecodedMax\% on
the decoded surface. \Cref{tab:e2e} gives every geometry leaf size.

\begin{table}[!htbp]
  \centering
  \footnotesize
  \setlength{\tabcolsep}{3pt}
  \caption{Whole CFD surface samples as Ariadne's tokens, at three geometry leaf sizes (fields at $n_{\max}=32$). Bits
  per stored point, pooled over the items: geometry (octree and level-set tokens) and fields (field tokens and side
  information: field tree, point counts, frame). Ratio against single-precision coordinates and fields, nominal
  and with entropy-coded tokens. Geometry acc in median point spacings $s$; field errors (relative $L^1$, \%) at the
  stored points and on the decoded surface. Pairs: encoder's tokens / optimized tokens at the same bits. The NASA CRM
  geometry is held out of training.}
  \label{tab:e2e}
  \resizebox{\textwidth}{!}{\begin{tabular}{llrrrrrccc}
\toprule
 & & \multicolumn{3}{c}{bits per point} & \multicolumn{2}{c}{ratio vs.\ fp32} & geometry & \multicolumn{2}{c}{field error (\%)} \\ \cmidrule(lr){3-5}\cmidrule(lr){6-7}\cmidrule(lr){9-10}
dataset & leaf & geometry & fields & total & nominal & entropy-coded & acc.\ ($s$) & stored points & decoded surface \\
\midrule
SuperWing & 64 & 1.14 & 6.33 & 7.47 & 25.7$\times$ & 31.6$\times$ & 0.042 / 0.028 & 3.49 / 1.41 & 2.74 / 2.01 \\
 & 32 & 2.20 & 6.15 & 8.35 & 23.0$\times$ & 29.0$\times$ & 0.026 / 0.019 & 3.49 / 1.41 & 2.67 / 1.96 \\
 & 16 & 3.72 & 6.19 & 9.91 & 19.4$\times$ & 25.0$\times$ & 0.017 / 0.013 & 3.49 / 1.41 & 2.52 / 1.81 \\
 & \multicolumn{4}{l}{\footnotesize fp32 points + field tokens: 101.7} & 1.9$\times$ & & & & \\
\midrule
DrivAerNet++ & 64 & 1.29 & 7.06 & 8.36 & 26.8$\times$ & 32.0$\times$ & 0.131 / 0.120 & 3.72 / 2.06 & 4.74 / 3.62 \\
 & 32 & 1.89 & 6.93 & 8.83 & 25.4$\times$ & 30.5$\times$ & 0.085 / 0.077 & 3.72 / 2.06 & 4.34 / 3.09 \\
 & 16 & 4.75 & 6.98 & 11.74 & 19.1$\times$ & 23.4$\times$ & 0.056 / 0.053 & 3.72 / 2.06 & 4.07 / 2.88 \\
 & \multicolumn{4}{l}{\footnotesize fp32 points + field tokens: 102.6} & 2.2$\times$ & & & & \\
\midrule
NASA CRM & 64 & 1.27 & 8.42 & 9.68 & 23.1$\times$ & 26.9$\times$ & 0.190 / 0.095 & 4.54 / 2.28 & 2.04 / 1.29 \\
 & 32 & 2.32 & 8.23 & 10.55 & 21.2$\times$ & 25.1$\times$ & 0.133 / 0.071 & 4.54 / 2.28 & 1.86 / 1.18 \\
 & 16 & 4.15 & 8.27 & 12.42 & 18.0$\times$ & 21.7$\times$ & 0.108 / 0.064 & 4.54 / 2.28 & 1.80 / 1.12 \\
 & \multicolumn{4}{l}{\footnotesize fp32 points + field tokens: 103.8} & 2.2$\times$ & & & & \\
\bottomrule
\end{tabular}
}
\end{table}

\section{Optimized tokens and latents of a frozen decoder}
\label{app:latent}
\label{app:latent-settings}

This appendix specifies the optimized tokens of \cref{sec:optimized-tokens} and the four latent settings of
\cref{sec:analysis}. Throughout, the decoder, the codebooks and the patches are those of the trained model, and every
item is evaluated exactly as in \cref{sec:experiments}: the whole item, every field and point, the same windows and
leaves, and the same metric. Only the latents that enter the decoder differ.

\subsection{Latent space and objective}
\label{app:latent-objective}
The decoder reads one latent $z_P=[\mathbf m_P,a_P]\in\R^{9}$ per patch: the morphology $\mathbf m_P\in\R^8$ and the
amplitude $a_P$. A token is a latent with $\mathbf m_P=R\,e_k$ for one of the 8,192 codes, $R$ being the radius of the
codes in the decoder's input, and $a_P$ equal to one of the 1,024 amplitude levels. The continuous latents stay in the
same domain as the tokens: $\lVert\mathbf m_P\rVert=R$ and $a_P$ between the lowest and the highest level, which is also
where the encoder's continuous latents lie. The encoder's continuous latent is its output before quantization: the
morphology projected onto the sphere and the amplitude before rounding.

As in the standard evaluation, every item is encoded and decoded whole, so a \emph{window} here is one field of one
item, with its own tokens; different windows share no latents. For a window $w$, with latents $Z_w$, decoded values
$\hat y_j(Z_w)$ at its points and true values $x_j$, both optimizations minimize the reported metric,
\begin{equation}
  J_w(Z_w)=\frac{\sum_{j\in w}\big|T_f^{-1}\big(\hat y_j(Z_w)\big)-x_j\big|}{\sum_{j\in w}|x_j|},
  \label{eq:latent-objective}
\end{equation}
where $T_f^{-1}$ is the exact inverse of the field's transform (\cref{app:preprocess}). $J_w$ is differentiable in
$Z_w$ through the frozen decoder except where a residual is exactly zero, where we use the subgradient zero of the
absolute value, so the continuous latents can be optimized by gradient descent.

\subsection{Optimized tokens}
\label{app:opt-tokens}
The tokens of a window are a combinatorial choice among $2^{23}$ values per patch. Rounding the continuous optimum of
\cref{app:cont-opt} to its nearest token is worse than the encoder's own tokens: the optimum lies between the codes, and
the decoder changes considerably between neighboring codes. We therefore optimize the tokens with soft-to-hard
annealing~\citep{agustsson2017softtohard}, as in the encoding-time optimization of latents for neural
compression~\citep{yang2020improving}, followed by a local search (\cref{alg:opt-tokens}).

\paragraph{Annealing.} Starting from the encoder's continuous latent, each patch keeps a free morphology vector
$\mathbf m_P$ and a free amplitude $a_P$. At every step, let $\mathcal K_P$ be the 16 codes nearest to $\mathbf m_P$ in
cosine similarity. The morphology enters the decoder as a softmax mixture of these codes, projected back onto the
sphere,
\begin{equation}
  \tilde{\mathbf m}_P=R\,\frac{\sum_{k\in\mathcal K_P}\pi_k e_k}{\lVert\sum_{k\in\mathcal K_P}\pi_k e_k\rVert},
  \qquad \pi_k=\frac{\exp(\kappa\,\cos(\mathbf m_P,e_k))}{\sum_{k'\in\mathcal K_P}\exp(\kappa\,\cos(\mathbf m_P,e_{k'}))},
  \label{eq:anneal-mixture}
\end{equation}
(the norm in the denominator is floored at $10^{-12}$), and the amplitude enters rounded to its nearest level, with a
straight-through gradient. The sharpness $\kappa$ rises geometrically from 50 to 5,000 over $S$ Adam steps on $J_w$
(step sizes $0.01R$ for the morphology and one level spacing for the amplitude), until the mixture is nearly a single
code; it never is exactly, but only hard tokens are ever kept. After every step, $\mathbf m_P$ is projected back onto the
sphere of radius $R$ and $a_P$ is clamped to the range of the levels. Every 10 steps and at the end, the \emph{hard}
tokens of the current iterate, the code nearest to $\mathbf m_P$ and the level nearest to $a_P$, are decoded, and for
every window the best hard tokens so far are kept. Per window, the better of these tokens and the encoder's tokens
starts the local search.

\paragraph{Local search.} Sweeps of coordinate descent then refine the tokens. The patches are colored by a greedy
coloring of the patch graph, so that neighboring patches have different colors and never change together. For one
color class at a time, every patch of the class tries the four codes nearest to its annealed morphology, each with its
amplitude level and the two adjacent levels. Every candidate is scored by the error at the points in the support of its
patch, where the patch's weight in \cref{eq:pou} is non-zero, and every patch takes its best candidate. The update of a
class is kept, per window, only if $J_w$ does not increase. The result consists of valid tokens of the same codebooks,
with the same 23 bits, and for every window its error is at most that of the encoder's tokens. Since the denominator
of $J_w$ is fixed, this holds for the absolute error of every window, and so for the relative $L^1$ error of a
dataset, which sums the absolute errors of its windows over fixed sums of the true values; it does not extend to the
other metrics, which the optimization does not target. With the faster decoder below, the
acceptance test and the reported error agree up to its floating-point differences.

\paragraph{Budget.} The number of annealing steps $S$ and of sweeps $N$ set the cost. The four latent settings of
\cref{sec:analysis} and the geometry use $S=200$ and $N=1$; \cref{tab:main} uses $S=50$ and $N=1$ on every dataset, with
the faster decoder of \cref{app:latent-cost}; the per-sample comparison of \cref{app:inr} reports the best of four
budgets. Since the hard tokens are checked along the way, a run with $S$ steps also gives the best tokens found within
any shorter time.

\begin{algorithm}[!tb]
  \caption{Optimized tokens of one window (one field of one item), with the decoder frozen.}
  \label{alg:opt-tokens}
  \begin{algorithmic}[1]
    \Require the encoder's continuous latents $(\mathbf m^0_P,a^0_P)$ and tokens $t^{\mathrm{enc}}$, the codes $e_k$,
      the amplitude levels, the objective $J$ of \cref{eq:latent-objective}, steps $S$, sweeps $N$
    \State $(\mathbf m_P,a_P)\gets(\mathbf m^0_P,a^0_P)$ for every patch $P$; \quad $t^\star\gets t^{\mathrm{enc}}$
    \For{$s=0,\dots,S$}
      \State $\kappa\gets 50\cdot100^{\min(s,S-1)/(S-1)}$
      \State $\tilde{\mathbf m}_P\gets$ mixture of the 16 codes nearest to $\mathbf m_P$ (\cref{eq:anneal-mixture});
        \quad $\tilde a_P\gets$ level nearest to $a_P$, straight-through
      \If{$s \bmod 10=0$ or $s=S$}
        \State $t\gets$ for every $P$, the code nearest to $\mathbf m_P$ and the level nearest to $a_P$; \quad
          \textbf{if} $J(t)<J(t^\star)$ \textbf{then} $t^\star\gets t$
      \EndIf
      \If{$s<S$}
        \State Adam step on $(\mathbf m,a)$ to lower $J(\tilde{\mathbf m},\tilde a)$; \quad
          $\mathbf m_P\gets R\,\mathbf m_P/\lVert\mathbf m_P\rVert$; \quad clamp $a_P$ to the range of the levels
      \EndIf
    \EndFor
    \For{each of $N$ sweeps and each color class $C$ of the patch graph}
      \State every $P\in C$: the best of the 4 codes nearest to its annealed $\mathbf m_P$, each with its level and the
        two adjacent ones, by the error on the support of $P$
      \State apply these changes to $t^\star$ only if $J$ does not increase
    \EndFor
    \State \Return $t^\star$
  \end{algorithmic}
\end{algorithm}

\subsection{Continuous optimization}
\label{app:cont-opt}
Starting from the encoder's continuous latents, we take 400 Adam steps on $J_w$, with step sizes of $0.03R$ for the
morphology and of two amplitude-level spacings for the amplitude, a linear warm-up over the first 10 steps (without it,
the first steps overshoot) and a cosine decay to 5\% of the step size. After every step, the morphology is projected
back onto the sphere of radius $R$ and the amplitude is clamped to the range of the levels. For every window, the
iterate with the lowest $J_w$ is kept. The error was still decreasing slowly after 400 steps, so the reported error of the
optimized continuous latents is an upper bound on what the decoder can reach.

\subsection{Geometry}
For geometry, the same procedure runs on the coded signed distance of \cref{app:geometry}, with the continuous
optimization and the annealing as above, and the local search with four codes and three levels. The objective is the
$L^1$ error of the decoded signed distance against the training target, weighted by $1/(1+|\psi|/\bar s)$ to emphasize the
surface, at 107 points per leaf: the 27 carriers, and 16 surface samples together with their offsets by
$\pm0.25\,\bar s$ and $\pm\bar s$ along the normal. The reported metric, the mean distance of the extracted surface's
vertices to the true surface, is evaluated afterwards, so for geometry the optimized tokens are not guaranteed to improve on the
encoder's.

\subsection{Items, implementation and cost}
\label{app:latent-cost}
We evaluate 32 test items per dataset for grids and meshes and 16 for surfaces and volume point clouds, evenly spaced
over the test split, and the 72 benchmark
shapes and 16 SuperWing, 8 DrivAerNet++ and 8 NASA CRM test items for geometry. \Cref{tab:latent-settings-cost} gives
the cost per item. The continuous optimization takes about 240 to 930 times as long as encoding and decoding once
(about 3,200 times on the HiLiftAeroML volume), and the discrete one 0.5 to 0.75 times as long as the continuous one.

\begin{table}[!htbp]
  \centering
  \footnotesize
  \caption{Cost of the two optimizations of \cref{app:latent-settings} per test item, in seconds on one GPU: the median over the evaluated items, for all fields of an item together, static ones included (the wave speed of the layered acoustic set). Continuous: 400 Adam steps. Discrete: 200 annealing steps and one sweep of coordinate descent. For comparison, encoding and decoding with the encoder's tokens. Geometry runs both optimizations in one call; its row gives their sum.}
  \label{tab:latent-settings-cost}
  \begin{tabular}{@{}llrrrr@{}}
    \toprule
    dataset & GPU & tokens / item & continuous & discrete & encode + decode \\
    \midrule
    \multicolumn{6}{@{}l}{\emph{2D grids}} \\
    RiemannCurved & A100 40GB & 4{,}096 & 15 & 10 & 0.05 \\
    IEU Gauss & A100 40GB & 2{,}048 & 10 & 7.0 & 0.03 \\
    Acoustic, layered & A100 40GB & 2{,}048 & 10 & 7.1 & 0.03 \\
    PDEBench CNS & A100 40GB & 4{,}096 & 15 & 11 & 0.05 \\
    Allen--Cahn$^{*}$ & A100 40GB & 1{,}024 & 9.7 & 6.4 & 0.02 \\
    \multicolumn{6}{@{}l}{\emph{3D grids}} \\
    Cylindrical shear & RTX 4090 & 98{,}304 & 314 & 211 & 0.84 \\
    Taylor--Green (GenCFD) & RTX 4090 & 98{,}304 & 316 & 212 & 0.85 \\
    Cloud--shock & RTX 4090 & 163{,}840 & 550 & 365 & 1.4 \\
    The Well, gravity cooling & RTX 4090 & 196{,}608 & 712 & 464 & 1.7 \\
    The Well MHD$^{*}$ & RTX 4090 & 229{,}376 & 787 & 520 & 2.0 \\
    \multicolumn{6}{@{}l}{\emph{2D meshes and point clouds}} \\
    Acoustic, disk & A100 40GB & 848 & 9.9 & 6.5 & 0.02 \\
    NACA 2412 (GAOT) & A100 40GB & 565 & 9.6 & 6.4 & 0.02 \\
    Elasticity, linear & A100 40GB & 5{,}725 & 19 & 14 & 0.08 \\
    Elasticity, rubber & A100 40GB & 5{,}725 & 19 & 14 & 0.08 \\
    AirfRANS & RTX 4090 & 48{,}178 & 426 & 268 & 0.58 \\
    Heat, L-domain$^{*}$ & A100 40GB & 768 & 9.7 & 6.3 & 0.03 \\
    \multicolumn{6}{@{}l}{\emph{3D surfaces}} \\
    NASA CRM & RTX Pro 6000 & 154{,}326 & 1{,}022 & 624 & 1.1 \\
    DrivAerNet++ & A100 40GB & 120{,}562 & 1{,}248 & 748 & 1.6 \\
    SuperWing & RTX 4090 & 8{,}158 & 53 & 35 & 0.10 \\
    Emmi-Wing surface & A100 40GB & 94{,}570 & 860 & 509 & 1.1 \\
    HiLiftAeroML surface & RTX Pro 6000 & 89{,}276 & 609 & 366 & 0.66 \\
    SHIFT crash & RTX Pro 6000 & 225{,}858 & 1{,}098 & 690 & 1.5 \\
    SHIFT pump$^{*}$ & RTX Pro 6000 & 103{,}350 & 666 & 405 & 0.75 \\
    DrivAerML surface$^{*}$ & RTX Pro 6000 & 102{,}048 & 612 & 373 & 0.71 \\
    \multicolumn{6}{@{}l}{\emph{3D volume point clouds}} \\
    Emmi-Wing volume & RTX Pro 6000 & 145{,}938 & 811 & 496 & 0.98 \\
    HiLiftAeroML volume$^{\dagger}$ & RTX Pro 6000 & 170{,}040 & 4{,}183 & 2{,}237 & 1.3 \\
    SuperWing volume & RTX Pro 6000 & 137{,}130 & 763 & 476 & 0.92 \\
    DrivAerML volume$^{*}$ & RTX Pro 6000 & 126{,}390 & 723 & 438 & 0.79 \\
    \multicolumn{6}{@{}l}{\emph{Geometry} (continuous and discrete together)} \\
    ABC & RTX 4090 & 378 & \multicolumn{2}{c}{23} & -- \\
    Thingi10K & RTX 4090 & 568 & \multicolumn{2}{c}{35} & -- \\
    GSO & RTX 4090 & 640 & \multicolumn{2}{c}{44} & -- \\
    SuperWing & RTX 4090 & 2{,}726 & \multicolumn{2}{c}{253} & -- \\
    DrivAerNet++ & RTX 4090 & 30{,}884 & \multicolumn{2}{c}{3{,}923} & -- \\
    NASA CRM$^{*}$ & RTX 4090 & 38{,}582 & \multicolumn{2}{c}{5{,}922} & -- \\
    \bottomrule
    \multicolumn{6}{@{}l}{\footnotesize $^{*}$held out. $^{\dagger}$more than three times the cost per token of its data type; the cause is not investigated.} \\
  \end{tabular}
\end{table}

\paragraph{Faster decoding.} Both optimizations spend their time decoding with gradients. The decoder can be re-run
faster without changing what it computes: every term that depends only on the geometry of the item is computed once
per window (the field's input layer at the coordinates of the partition of unity, the blending weights, and the edge
terms of the inter-patch decoder), the token mixer and the point field are compiled (\texttt{torch.compile}), and the
pairs of points and patches are evaluated in patch order, in checkpointed chunks; the local search then scores the
candidates of a color class only at the points whose supports touch the class. The values agree with the plain decoder
up to the order of floating-point summation and bf16 rounding (window errors within 0.03\%), and an annealing step is
3.0 to 3.4 times faster on the CFD point sets. With $S=50$ and one sweep, an item of these sets takes 1.2 to 2.4 minutes
on one RTX 4090, and 5 seconds on SuperWing.

\subsection{Results per dataset and one patch}
\label{app:latent-results}
\begin{figure}[p]
  \centering
  \includegraphics[width=\textwidth,height=0.69\textheight,keepaspectratio]{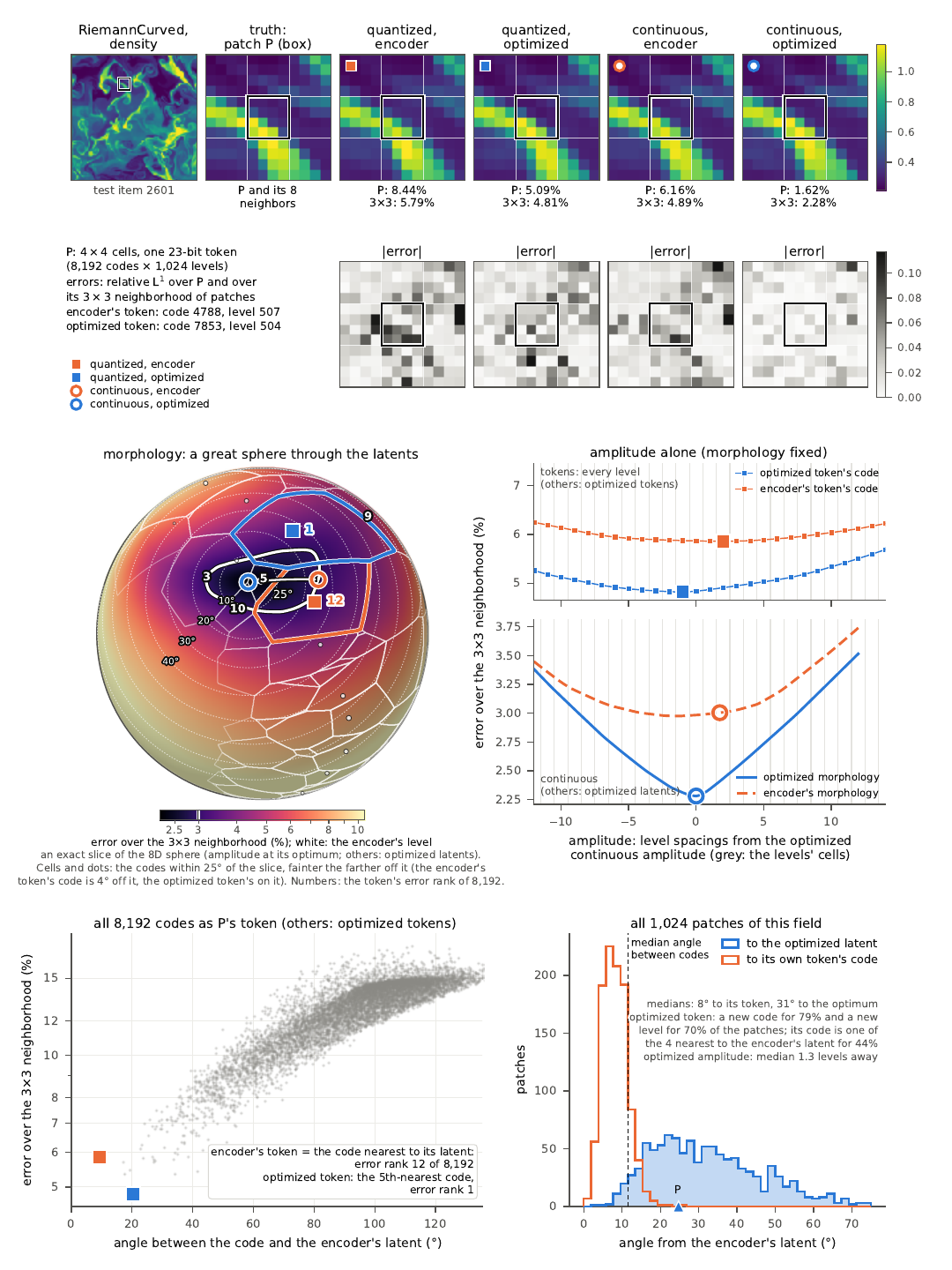}
  \caption[One patch in the four latent settings]{One patch P ($4\times4$ cells) of a RiemannCurved test item (density)
  in the four latent settings. Top: P and its eight neighbors, the truth and the four reconstructions with their
  relative $L^1$ errors over P and over the $3\times3$ neighborhood, and their absolute errors. Middle left: P's
  morphology on the great 2-sphere through the encoder's continuous latent (orange circle), the optimized continuous
  latent (blue circle) and the optimized token's code (blue square), an exact slice of the 8-dimensional sphere seen from
  outside. The shading is the error over the neighborhood as a function of P's morphology alone, with its amplitude at
  the optimum and the other patches at their optimized continuous latents; the white line is the error of the encoder's
  latent. Outlines: the Voronoi cells of the codes within $25^\circ$ of the slice, fainter the farther off it; numbers:
  the error rank of a token among all 8,192 when the other patches keep their optimized tokens. Middle right: the error
  as a function of P's amplitude alone, at fixed morphology, for tokens (top) and continuous latents (bottom). Bottom
  left: every code as P's token, against its angle to the encoder's latent. Bottom right: over all 1,024 patches of the
  field, the angle from the encoder's latent to the optimized latent and to its own token's code; dashed: the median
  angle between neighboring codes.}
  \label{fig:latent-patch}
\end{figure}

\Cref{tab:latent-types} gives the values of \cref{fig:ablations-latents}b and \cref{tab:latent-datasets} the four settings for every dataset. \Cref{fig:latent-patch} follows one patch of a
RiemannCurved density field (test item 2601) through the four settings, as discussed in \cref{sec:analysis}. For this
patch, the encoder's continuous latent lies $25^\circ$ from the optimized one on the sphere of morphologies and 1.8
amplitude levels away; the error varies so much between neighboring codes that neither the code nearest to the encoder's
latent nor the code nearest to the continuous optimum is the best token. Over all 1,024 patches of this field, the encoder's continuous
latent lies a median of $8^\circ$ from its own token's code but $31^\circ$ from the optimized latent, 2.6 times the median
angle between neighboring codes, and the optimized tokens use a different code for 79\% of the patches and a different amplitude level for 70\%,
so that 94\% of the tokens (961 of 1,024) change. For the patch
shown, the encoder's token ranks 12th of the 8,192 codes, and the best token is the fifth-nearest code.

\begin{table}[!htbp]
  \centering
  \small
  \caption{Values of \cref{fig:ablations-latents}b: error of Ariadne's frozen decoder in three latent settings,
  relative to its error with the encoder's tokens, as a geometric mean over the datasets of each type. Fields: relative
  $L^1$ error; geometry: acc.}
  \label{tab:latent-types}
  \begin{tabular}{@{}lrccc@{}}
\toprule
 & datasets & quantized, & continuous, & continuous, \\
data type & & optimized & encoder & optimized \\
\midrule
2D grids & 5 & 0.71 & 0.77 & 0.22 \\
3D grids & 5 & 0.78 & 0.77 & 0.20 \\
2D meshes and point clouds & 6 & 0.53 & 0.88 & 0.25 \\
3D surfaces & 8 & 0.56 & 0.93 & 0.31 \\
3D volume point clouds & 4 & 0.57 & 0.94 & 0.33 \\
\midrule
all fields & 28 & 0.61 & 0.86 & 0.26 \\
geometry (acc) & 6 & 0.73 & 0.89 & 0.54 \\
\bottomrule
\end{tabular}

\end{table}

\begin{table}[!htbp]
  \centering
  \small
  \setlength{\tabcolsep}{4.5pt}
  \caption{The four latent settings per dataset: relative $L^1$ error (\%) for the fields and the distance of the
  decoded surface to the true surface (acc, in point spacings) for geometry, on the evaluated test items (items). The
  decoder is the same in all four settings; the last two columns give the change from the encoder's latents to the
  optimized ones. $^{*}$Held out from training (for geometry: from the geometry stream).}
  \label{tab:latent-datasets}
  \begin{tabular}{@{}lrrrrrrr@{}}
\toprule
 & & \multicolumn{2}{c}{quantized} & \multicolumn{2}{c}{continuous} & \multicolumn{2}{c}{optimized vs encoder} \\
\cmidrule(lr){3-4}\cmidrule(lr){5-6}\cmidrule(l){7-8}
dataset & items & encoder & optimized & encoder & optimized & quantized & continuous \\
\midrule
\multicolumn{8}{@{}l}{\emph{2D grids} (relative $L^1$ error, \%)} \\
RiemannCurved & 32 & 4.07 & 3.32 & 3.35 & 1.72 & $-18$\% & $-49$\% \\
IEU Gauss & 32 & 0.435 & 0.317 & 0.280 & 0.072 & $-27$\% & $-74$\% \\
Acoustic, layered & 32 & 0.487 & 0.359 & 0.420 & 0.104 & $-26$\% & $-75$\% \\
PDEBench CNS & 32 & 0.404 & 0.248 & 0.339 & 0.096 & $-39$\% & $-72$\% \\
Allen--Cahn$^{*}$ & 32 & 0.538 & 0.350 & 0.390 & 0.086 & $-35$\% & $-78$\% \\
\multicolumn{8}{@{}l}{\emph{3D grids} (relative $L^1$ error, \%)} \\
Cylindrical shear & 32 & 5.61 & 4.59 & 4.26 & 1.30 & $-18$\% & $-70$\% \\
Taylor--Green (GenCFD) & 32 & 5.47 & 4.49 & 4.08 & 1.31 & $-18$\% & $-68$\% \\
Cloud--shock & 32 & 2.10 & 1.45 & 1.71 & 0.298 & $-31$\% & $-83$\% \\
The Well, gravity cooling & 32 & 2.01 & 1.55 & 1.60 & 0.386 & $-23$\% & $-76$\% \\
The Well MHD$^{*}$ & 32 & 4.74 & 3.81 & 3.51 & 1.01 & $-19$\% & $-71$\% \\
\multicolumn{8}{@{}l}{\emph{2D meshes and point clouds} (relative $L^1$ error, \%)} \\
Acoustic, disk & 32 & 3.54 & 2.74 & 3.13 & 1.67 & $-23$\% & $-47$\% \\
NACA 2412 (GAOT) & 32 & 0.263 & 0.134 & 0.233 & 0.070 & $-49$\% & $-70$\% \\
Elasticity, linear & 32 & 1.22 & 0.717 & 1.05 & 0.336 & $-41$\% & $-68$\% \\
Elasticity, rubber & 32 & 3.24 & 1.34 & 3.03 & 0.829 & $-59$\% & $-73$\% \\
AirfRANS & 32 & 1.07 & 0.441 & 1.03 & 0.163 & $-59$\% & $-84$\% \\
Heat, L-domain$^{*}$ & 32 & 0.941 & 0.548 & 0.696 & 0.180 & $-42$\% & $-74$\% \\
\multicolumn{8}{@{}l}{\emph{3D surfaces} (relative $L^1$ error, \%)} \\
NASA CRM & 16 & 4.60 & 2.31 & 4.21 & 1.44 & $-50$\% & $-66$\% \\
DrivAerNet++ & 16 & 3.72 & 2.08 & 3.37 & 1.11 & $-44$\% & $-67$\% \\
SuperWing & 32 & 3.58 & 1.45 & 3.13 & 0.671 & $-59$\% & $-79$\% \\
Emmi-Wing surface & 16 & 1.15 & 0.791 & 1.07 & 0.532 & $-31$\% & $-50$\% \\
HiLiftAeroML surface & 16 & 7.06 & 4.38 & 6.66 & 2.80 & $-38$\% & $-58$\% \\
SHIFT crash & 16 & 13.4 & 9.41 & 13.0 & 5.36 & $-30$\% & $-59$\% \\
SHIFT pump$^{*}$ & 16 & 10.5 & 5.20 & 9.62 & 2.49 & $-51$\% & $-74$\% \\
DrivAerML surface$^{*}$ & 16 & 12.9 & 7.05 & 12.2 & 3.60 & $-45$\% & $-71$\% \\
\multicolumn{8}{@{}l}{\emph{3D volume point clouds} (relative $L^1$ error, \%)} \\
Emmi-Wing volume & 16 & 1.94 & 1.06 & 1.80 & 0.610 & $-45$\% & $-66$\% \\
HiLiftAeroML volume & 16 & 3.85 & 1.89 & 3.68 & 1.04 & $-51$\% & $-72$\% \\
SuperWing volume & 16 & 6.66 & 4.44 & 6.29 & 3.13 & $-33$\% & $-50$\% \\
DrivAerML volume$^{*}$ & 16 & 9.91 & 5.67 & 9.41 & 2.97 & $-43$\% & $-68$\% \\
\multicolumn{8}{@{}l}{\emph{Geometry} (acc: distance to the true surface, point spacings)} \\
ABC & 24 & 0.0965 & 0.0776 & 0.0844 & 0.0579 & $-20$\% & $-31$\% \\
Thingi10K & 24 & 0.0939 & 0.0675 & 0.0828 & 0.0476 & $-28$\% & $-43$\% \\
GSO & 24 & 0.1109 & 0.0813 & 0.1013 & 0.0591 & $-27$\% & $-42$\% \\
SuperWing & 16 & 0.0265 & 0.0191 & 0.0225 & 0.0139 & $-28$\% & $-38$\% \\
DrivAerNet++ & 8 & 0.0956 & 0.0873 & 0.0918 & 0.0831 & $-9$\% & $-9$\% \\
NASA CRM$^{*}$ & 8 & 0.1322 & 0.0708 & 0.1152 & 0.0451 & $-46$\% & $-61$\% \\
\bottomrule
\end{tabular}

\end{table}

\section{Storing the latents: tokens against continuous formats}
\label{app:rate-distortion}

This appendix details the comparison of \cref{sec:analysis}. Every format stores the same latents, the encoder's
outputs before rounding (\cref{app:latent}), with eight morphology channels on the unit sphere and one amplitude channel
within the range of the 1,024 levels. The frozen decoder of the trained model decodes every format; nothing is
retrained.

\paragraph{Formats.}
\begin{itemize}
  \item \textbf{Tokens:} the code of the morphology, one of 8,192, and the level of the amplitude, one of 1,024: 23 bits.
        Entropy-coded at the empirical entropy of the codes plus that of the levels, they take 17.1 to 20.5 bits on these
        datasets.
  \item \textbf{Floating point:} the nine channels in fp32 (288 bits), bf16 or fp16 (144 bits), or one of the two 8-bit
        formats, e4m3 and e5m2 (72 bits).
  \item \textbf{Scalar quantization (SQ):} each channel on its own, to $2^b$ cells of equal width with $b=2$ to 8
        ($9b$ bits per latent), or only the eight morphology channels, with the amplitude at its 1,024 token levels
        ($8b+10$ bits). Values outside a channel's range are clipped. The ranges are fitted to the smallest mean squared
        quantization error on the encoder's latents of validation items of the six datasets, one range per channel and
        bit depth for all datasets, like the codebook.
\end{itemize}
After a lossy format, the morphology is projected back onto the sphere before decoding; this costs no bits and matters
only for morphologies with three bits per channel or fewer.

\paragraph{Evaluation.} We use two 2D grids (RiemannCurved, PDEBench CNS), two 2D meshes (NACA 2412 and the acoustic
disk), a surface (DrivAerNet++) and a volume point cloud (Emmi-Wing), with the test items of \cref{tab:latent-datasets}:
32 for grids and meshes and 16 for the surface and the volume. The point datasets are evaluated with leaves of 8 to 128
points, built as in \cref{app:nmax}; the grids keep their $4\times4$ blocks, so only the format varies there. The rate
counts the latents only: the leaves and the coordinates of the points are the same for every format. To compare at the
same rate, the error of each format is interpolated log-log along its curve of leaf sizes, at the rate of the tokens at
each leaf size where the curves overlap. At leaves of 32 points, the tokens and the fp32 latents reproduce the errors of
\cref{tab:latent-datasets} to within $4\times10^{-4}$ relative.

\paragraph{Storage.} At the default leaves, the tokens take 1.44 to 2.46 bits per point and field, 13 to 22 times less
than the values in single precision, and 1.27 to 2.11 bits entropy-coded (\cref{tab:rd-storage}). The same latents take
18.0 to 30.8 bits in fp32, about as much as the data themselves, 9.0 to 15.4 bits in half precision and 4.5 to 7.7 bits
in fp8.

\paragraph{Error at the same leaf size.} Half precision is as accurate as single precision, fp16 to within 0.4\% and bf16
to within 4.1\%, since the decoder itself runs in bf16 autocast (\cref{tab:rd-error}, \cref{app:training}). The fp8
formats lose on the amplitude: with only the morphology in fp8, the error is within 0.2 to 5.6\% (e4m3) and 0.9 to 13\%
(e5m2) of fp32, while fp8 in the amplitude alone accounts for the whole loss. Near the largest amplitudes, the step of
e4m3 is 0.0625, 32 times the spacing of the 1,024 levels; on PDEBench CNS, its error is 4.8 times that of the tokens.
SQ of every channel needs 8 bits per channel, 3.1 times the bits of a token, to reach a similar error, 0.88 to 1.29 times
that of the tokens, but 3.7 times on PDEBench CNS. With the amplitude at its token levels, 4 bits per morphology channel
suffice, at 1.8 times the bits, for 0.87 to 1.26 times the tokens' error. Most of the remaining gap between the tokens and
fp32 is due to the morphology codebook: decoding the continuous morphology with the token's amplitude level closes 76 to
97\% of the gap on five datasets and 46\% on PDEBench CNS. The optimized tokens, at 23 bits, are more accurate than the
encoder's fp32 latents on all six datasets, by 1\% on RiemannCurved and by 12 to 43\% on the others.

\begin{figure}[p]
  \centering
  \includegraphics[width=\textwidth,height=0.86\textheight,keepaspectratio]{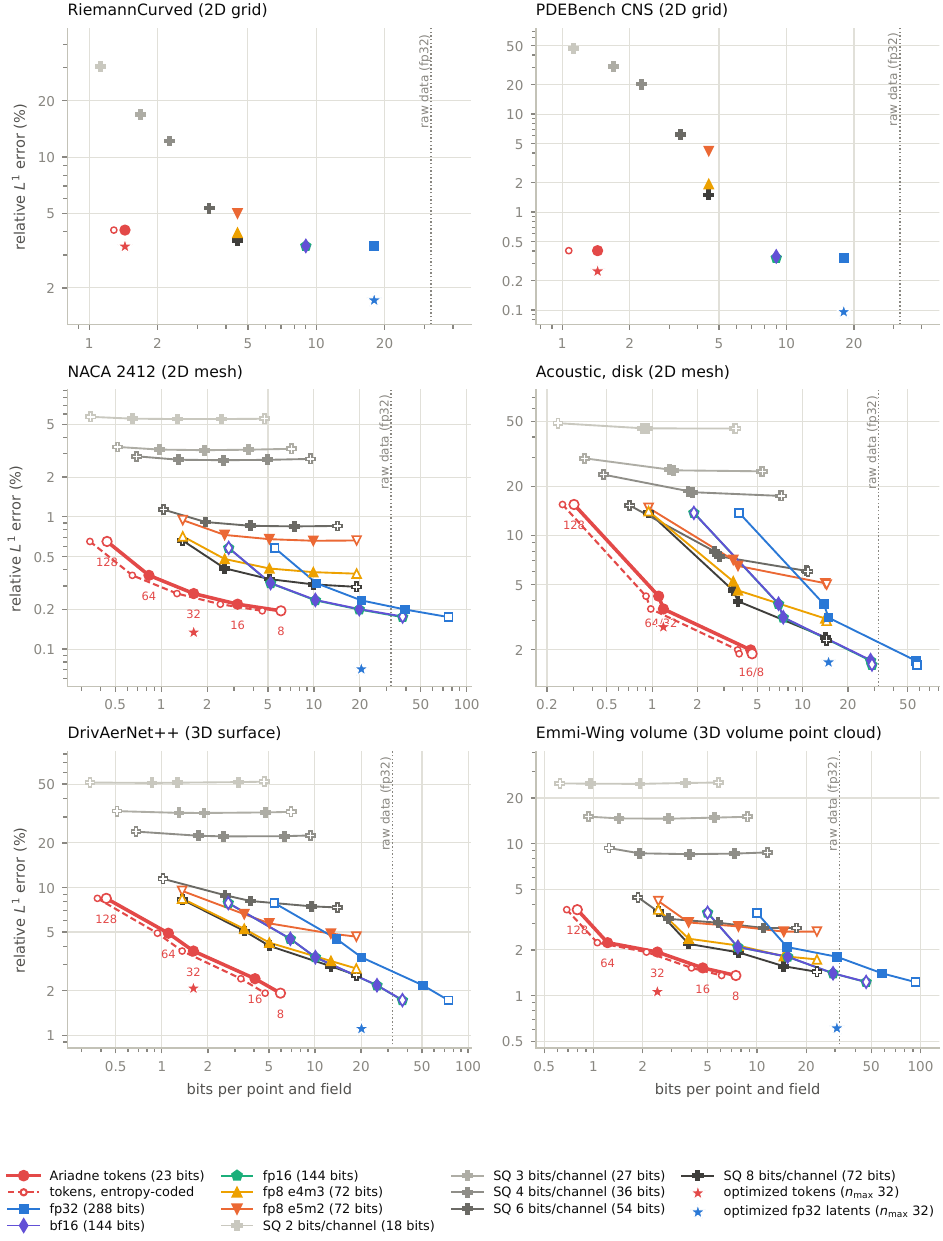}
  \caption{Error against rate for every format on the six datasets: the same encoder latents, decoded by the same frozen
  decoder. Along each curve the leaf size varies, from 128 points per patch (left) to 8 (right), labelled on the token
  curve; open markers: leaf sizes outside training. On the grids, the blocks are fixed. Stars: tokens and fp32 latents
  optimized through the decoder (\cref{sec:analysis}). Dotted: the data in single precision. The rate counts the latents
  only.}
  \label{fig:rd-all}
\end{figure}

\begin{figure}[p]
  \centering
  \includegraphics[width=\textwidth,height=0.9\textheight,keepaspectratio]{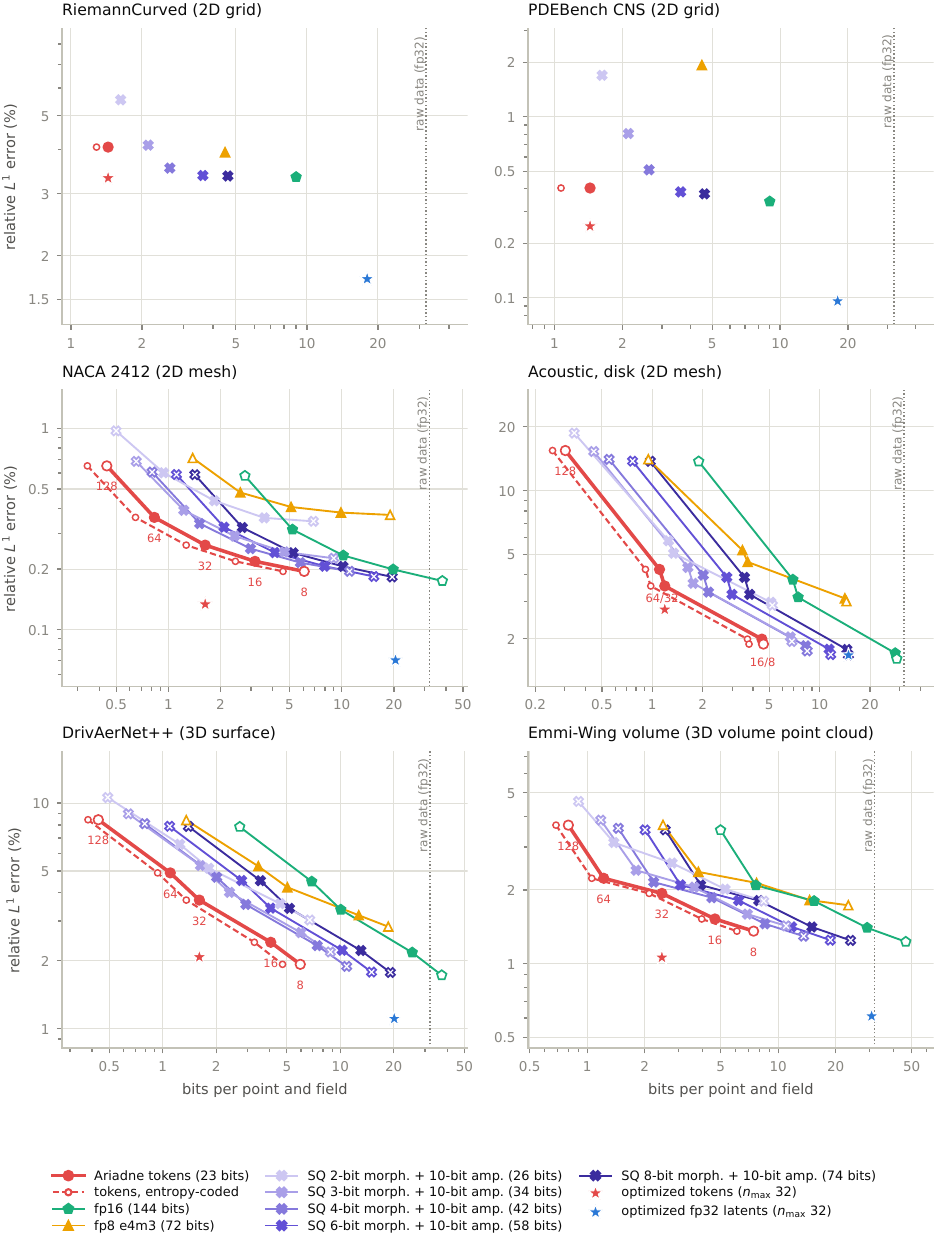}
  \caption{As \cref{fig:rd-all}, with SQ of the eight morphology channels only, with 2 to 8 bits per channel and the
  amplitude at its 1,024 token levels, the closest format to the tokens, and fp16 and fp8 e4m3 for reference.}
  \label{fig:rd-sqa}
\end{figure}

\paragraph{Error at the same rate.} \Cref{fig:rd-all,fig:rd-sqa} show every format against the rate, and
\cref{tab:rd-isorate} gives its error relative to the tokens at the same rate. No format reaches the tokens' error at the
same rate at any leaf size we compared. On the point datasets, every token setting lies on the Pareto front of rate and
error; besides them, the front contains only SQ of the morphology, at rates between those of two token settings, the
coarsest SQ at the lowest rates, and fp16 and fp32 at leaves of 8 points, at 29 to 93 bits per point and field. On the
grids, a continuous format can only add bits: fp16 costs 6.3 times the rate for 18\% (RiemannCurved) and 16\% (PDEBench
CNS) lower error, and fp8 e4m3 costs 3.1 times the rate for 3\% lower error on RiemannCurved and 4.8 times the error on PDEBench CNS.

\begin{table}[!htbp]
  \centering
  \footnotesize
  \caption{Storage of Ariadne's latents at the default leaf size ($n_{\max}=32$; grids: $4\times4$ blocks): bits per
  token and bits per point and field, and the compression against the values in single precision (range over the
  datasets). The leaves and the coordinates of the points are not counted.}
  \label{tab:rd-storage}
  \setlength{\tabcolsep}{3.5pt}
  \begin{tabular}{@{}lrrrrrr@{}}
\toprule
 & & \multicolumn{4}{c}{bits per point and field} & compression \\
\cmidrule(lr){3-6}
representation & bits/token & RiemannCurved & NACA 2412 & DrivAerNet++ & Emmi-Wing vol. & vs.\ fp32 \\
\midrule
Ariadne tokens & 23 & 1.44 & 1.63 & 1.61 & 2.46 & 13--22$\times$ \\
\quad entropy-coded & 17.9--20.5 & 1.28 & 1.27 & 1.36 & 2.11 & 15--25$\times$ \\
\addlinespace
\multicolumn{7}{@{}l}{\emph{continuous latent, floating point}} \\
fp32 & 288 & 18.0 & 20.4 & 20.1 & 30.8 & 1.0--1.8$\times$ \\
bf16 / fp16 & 144 & 9.00 & 10.2 & 10.1 & 15.4 & 2.1--3.6$\times$ \\
fp8 (e4m3 / e5m2) & 72 & 4.50 & 5.11 & 5.03 & 7.70 & 4.2--7.1$\times$ \\
\addlinespace
\multicolumn{7}{@{}l}{\emph{uniform scalar quantization (SQ), every channel}} \\
2 bits per channel & 18 & 1.12 & 1.28 & 1.26 & 1.93 & 17--28$\times$ \\
3 bits per channel & 27 & 1.69 & 1.92 & 1.89 & 2.89 & 11--19$\times$ \\
4 bits per channel & 36 & 2.25 & 2.55 & 2.52 & 3.85 & 8.3--14$\times$ \\
6 bits per channel & 54 & 3.38 & 3.83 & 3.78 & 5.78 & 5.5--9.5$\times$ \\
8 bits per channel & 72 & 4.50 & 5.11 & 5.03 & 7.70 & 4.2--7.1$\times$ \\
\addlinespace
\multicolumn{7}{@{}l}{\emph{SQ of the morphology, amplitude at its 1{,}024 levels}} \\
2-bit morphology & 26 & 1.62 & 1.84 & 1.82 & 2.78 & 12--20$\times$ \\
3-bit morphology & 34 & 2.12 & 2.41 & 2.38 & 3.64 & 8.8--15$\times$ \\
4-bit morphology & 42 & 2.62 & 2.98 & 2.94 & 4.49 & 7.1--12$\times$ \\
6-bit morphology & 58 & 3.62 & 4.11 & 4.05 & 6.21 & 5.2--8.8$\times$ \\
8-bit morphology & 74 & 4.62 & 5.25 & 5.17 & 7.92 & 4.0--6.9$\times$ \\
\addlinespace
raw data (fp32) & -- & 32.0 & 32.0 & 32.0 & 32.0 & 1$\times$ \\
\bottomrule
\end{tabular}

\end{table}

\begin{table}[!htbp]
  \centering
  \footnotesize
  \caption{Relative $L^1$ error (\%) of the same encoder latents in each format at the default leaf size, decoded by the
  same frozen decoder. Optimized: the tokens and fp32 latents of \cref{sec:analysis}.}
  \label{tab:rd-error}
  \setlength{\tabcolsep}{3.5pt}
  \begin{tabular}{@{}lrrrrr@{}}
\toprule
 & & \multicolumn{4}{c}{relative $L^1$ error (\%)} \\
\cmidrule(l){3-6}
representation & bits/token & RiemannCurved & NACA 2412 & DrivAerNet++ & Emmi-Wing vol. \\
\midrule
Ariadne tokens & 23 & 4.07 & 0.263 & 3.72 & 1.94 \\
\quad optimized & 23 & 3.32 & 0.134 & 2.08 & 1.06 \\
\addlinespace
\multicolumn{6}{@{}l}{\emph{continuous latent, floating point}} \\
fp32 & 288 & 3.35 & 0.234 & 3.37 & 1.80 \\
bf16 & 144 & 3.35 & 0.235 & 3.37 & 1.80 \\
fp16 & 144 & 3.35 & 0.234 & 3.37 & 1.80 \\
fp8 e4m3 & 72 & 3.94 & 0.407 & 4.23 & 2.14 \\
fp8 e5m2 & 72 & 5.00 & 0.678 & 5.72 & 2.85 \\
\quad fp32, optimized & 288 & 1.72 & 0.0705 & 1.11 & 0.610 \\
\addlinespace
\multicolumn{6}{@{}l}{\emph{uniform scalar quantization (SQ), every channel}} \\
2 bits per channel & 18 & 30.5 & 5.49 & 51.1 & 24.8 \\
3 bits per channel & 27 & 16.9 & 3.19 & 31.9 & 14.6 \\
4 bits per channel & 36 & 12.2 & 2.68 & 22.1 & 8.54 \\
6 bits per channel & 54 & 5.34 & 0.856 & 8.11 & 3.02 \\
8 bits per channel & 72 & 3.60 & 0.338 & 4.03 & 1.93 \\
\addlinespace
\multicolumn{6}{@{}l}{\emph{SQ of the morphology, amplitude at its 1{,}024 levels}} \\
2-bit morphology & 26 & 5.55 & 0.437 & 5.15 & 2.58 \\
3-bit morphology & 34 & 4.12 & 0.292 & 4.02 & 2.05 \\
4-bit morphology & 42 & 3.55 & 0.253 & 3.55 & 1.86 \\
6-bit morphology & 58 & 3.38 & 0.242 & 3.42 & 1.81 \\
8-bit morphology & 74 & 3.37 & 0.241 & 3.41 & 1.81 \\
\bottomrule
\end{tabular}

\end{table}

\begin{table}[!htbp]
  \centering
  \footnotesize
  \caption{Error of each format divided by the tokens' error at the same rate, interpolated log-log along the format's
  curve of leaf sizes; range over the token leaf sizes (8 to 64 points) where the rates overlap, and geometric mean
  over all of them. --: the format's curve does not reach the tokens' rates.}
  \label{tab:rd-isorate}
  \setlength{\tabcolsep}{3.5pt}
  \begin{tabular}{@{}lrrrrrr@{}}
\toprule
 & & \multicolumn{4}{c}{error / token error at the same rate} & \\
\cmidrule(lr){3-6}
representation & bits/token & NACA 2412 & Acoustic, disk & DrivAerNet++ & Emmi-Wing vol. & geo.\ mean \\
\midrule
fp32 & 288 & 2.7 & 5.8--6.0 & 3.9 & -- & 4.4 \\
bf16 & 144 & 1.5--2.3 & 2.9--3.0 & 2.5--2.6 & 1.6 & 2.3 \\
fp16 & 144 & 1.5--2.3 & 2.9--3.0 & 2.5--2.6 & 1.6 & 2.3 \\
fp8 e4m3 & 72 & 2.1--2.4 & 2.2--3.3 & 2.0--2.1 & 1.5--1.6 & 2.2 \\
fp8 e5m2 & 72 & 3.3--3.5 & 3.2--3.7 & 2.4--2.9 & 2.0--2.1 & 2.9 \\
SQ, 2 bits per channel & 18 & 8.7--25 & 3.1--13 & 6.1--21 & 6.8--17 & 12 \\
SQ, 3 bits per channel & 27 & 9.0--17 & 6.1--13 & 6.5--17 & 6.6--11 & 10 \\
SQ, 4 bits per channel & 36 & 7.8--14 & 4.8--9.4 & 4.7--12 & 4.4--6.3 & 7.6 \\
SQ, 6 bits per channel & 54 & 3.7--4.4 & 2.9--3.7 & 2.3--4.0 & 1.9--2.2 & 3.0 \\
SQ, 8 bits per channel & 72 & 1.7--2.2 & 1.8--3.2 & 1.9--2.0 & 1.4 & 2.0 \\
SQ, 2-bit morphology & 26 & 1.7--1.8 & 1.5--1.7 & 1.4--1.7 & 1.4--1.6 & 1.6 \\
SQ, 3-bit morphology & 34 & 1.2--1.5 & 1.2--1.7 & 1.3--1.4 & 1.2--1.7 & 1.3 \\
SQ, 4-bit morphology & 42 & 1.1--1.6 & 1.2--1.9 & 1.3--1.4 & 1.1--1.2 & 1.3 \\
SQ, 6-bit morphology & 58 & 1.1--1.6 & 1.4--2.5 & 1.4--1.7 & 1.2--1.4 & 1.5 \\
SQ, 8-bit morphology & 74 & 1.2--2.0 & 1.5--3.2 & 1.7--1.9 & 1.3--1.4 & 1.7 \\
\bottomrule
\end{tabular}

\end{table}

\section{Baselines}
\label{app:baselines}

All baselines are compared at Ariadne's number of tokens per item and field and at 23 bits per token (23.08 for
Phaedra). They see the same values as Ariadne, after its per-field transforms, and their errors are computed after the
inverse transforms, in physical units, on the same items and points.

\subsection{Convolutional tokenizers (Phaedra)}
\label{app:cnn}
The convolutional Phaedra tokenizers~\citep{lingsch2026phaedra} are trained on public data only, and on grids on
exactly Ariadne's grid training items:
\begin{itemize}
  \item the 2D tokenizer (97.8M parameters, $4\times4$ pixels per token), pre-trained for 275,000 steps on the six
        datasets of Poseidon's pre-training~\citep{herde2024poseidon} and fine-tuned for 40,000 steps on Ariadne's 2D
        training grids. Its pre-training includes the training splits of RiemannCurved and IEU Gauss, but not their
        validation and test items;
  \item two 3D tokenizers (5.5M and 5.7M parameters, $2^3$ and $4^3$ voxels per token), trained from scratch for
        100,000 steps on Ariadne's 3D training grids.
\end{itemize}
Each run uses the model's own reconstruction loss and AdamW (learning rate $10^{-4}$ with 500 warm-up steps and a
cosine decay to $10^{-6}$, weight decay 0.01, gradient clipping at 1, and an exponential moving average of the weights
with decay 0.999), draws one dataset per step with equal probability, and keeps the checkpoint with the lowest
validation error, evaluated every 2,000 steps. All three spend 23.08 bits per token, with 8,640 morphology codes and
1,024 amplitude levels.

\paragraph{Routes at Ariadne's token count.} \Cref{tab:main} shows Phaedra on the grids only, where it applies
directly; the routes off the grid below give the errors of \cref{tab:cnn-types}. Grids are tokenized directly, the 2D
grids by the 2D tokenizer and the 3D grids by the $2^3$ tokenizer. A 2D mesh is interpolated onto one grid over its bounding box with $16L$ pixels, where $L$ is Ariadne's
token count for the item, at the box's aspect ratio (linear interpolation on a Delaunay triangulation of the nodes,
nearest value outside their convex hull). The grid is cut into near-equal tiles of at most $128^2$ pixels, the size the
2D tokenizer was trained at, and the reconstruction is interpolated bilinearly back to the nodes. Surfaces and volumes are
filled into a voxel grid over the bounding box by inverse-distance weighting of the 8 nearest points, with $8L$ voxels
for the $2^3$ model or $64L$ for the $4^3$ model, and the reconstruction is interpolated trilinearly back. The model
with the lower validation error is used for each data type. Every route through an interpolation also reports its
\emph{interpolation-only floor}: the same round trip without the tokenizer. \Cref{tab:cnn-types} summarizes the
comparison by data type.

\begin{table}[!htbp]
  \centering
  \footnotesize
  \caption{Phaedra by data type, at Ariadne's number of tokens and 23.08 bits per token. Phaedra / Ariadne: the
  ratio of the relative $L^1$ errors, geometric mean over the datasets of the type (range). Interpolation alone worse:
  the datasets on which the interpolation onto Phaedra's grid and back, without tokens, has a higher error than
  Ariadne's reconstruction.}
  \label{tab:cnn-types}
  \begin{tabular}{@{}llrcc@{}}
\toprule
data type & Phaedra route & datasets & Phaedra / Ariadne & interpolation alone worse \\
\midrule
2D grids & 2D Phaedra & 5 & 1.00 (0.75--1.46) & -- \\
3D grids & 3D Phaedra, $2^3$ & 5 & 1.23 (1.08--1.63) & -- \\
2D meshes and point clouds & 2D Phaedra on tiles & 6 & 4.43 (1.48--27.59) & 4 of 6 \\
3D surfaces & 3D Phaedra, $4^3$ & 8 & 6.05 (1.96--13.64) & 8 of 8 \\
3D volume point clouds & 3D Phaedra, $4^3$ & 4 & 11.18 (3.48--29.65) & 4 of 4 \\
\bottomrule
\end{tabular}

\end{table}

\subsection{Supernode Perceiver (SP)}
\label{app:sp}
SP is a learned set of tokens inspired by the Universal Physics Transformer~\citep{alkin2024upt}: supernode pooling,
then a transformer over the supernodes, in its encoder, and a cross-attention to nearby tokens with a relative-position
term, as in AROMA~\citep{serrano2024aroma}, in its decoder. It is not UPT itself: UPT pools the supernodes into a small
number of continuous latents, while SP keeps one quantized token per supernode and decodes locally. Everything outside
the model is shared with Ariadne: the training windows and micro-batches, so that its attention context is a window;
the per-field transforms; the loss normalization; and the evaluation code. \Cref{tab:sp} lists its configuration. A
second SP model is trained without quantization, with the same nine channels as Ariadne's continuous latent.
\Cref{tab:sp-types} compares both models with Ariadne by data type. Of the \SPCount{} datasets other than the
convective boundary layer, SP is less accurate on \SPWins{} with its tokens and on \SPContWins{} when trained without
quantization; on the boundary layer, it is less accurate as well (\cref{tab:main}). It is more accurate only on
three large aerodynamic datasets, NASA CRM and the SuperWing surface and volume, by 4 to 8\%, and its gap is smallest on
surfaces and volume point clouds in general. The gap is largest on the grids, 2.2 and 2.7 times on the 2D and 3D grids, and on the held-out
datasets, \SPRatioHeldout{} against \SPRatioTrain{} times on the training datasets. Decoded from their continuous latents,
SP's error is \SPBypassRatio{} times Ariadne's, and an SP model trained without quantization still has \SPContRatio{} times
the error of Ariadne's continuous latents: the difference lies in how a field becomes latents and back, not in the
quantization.

\begin{table}[!htbp]
  \centering
  \footnotesize
  \caption{SP against Ariadne by data type: the ratio of the relative $L^1$ errors on the full test splits, geometric
  mean over the datasets of the type (range); above 1, Ariadne is more accurate. Tokens: both models quantized, at 23
  bits per token. Continuous latents: both models decoded from their latents before quantization. SP trained continuous:
  the SP model trained without quantization, against Ariadne's continuous latents.}
  \label{tab:sp-types}
  \begin{tabular}{@{}lrccc@{}}
\toprule
 & & \multicolumn{3}{c}{SP / Ariadne, geometric mean (range)} \\
\cmidrule(l){3-5}
data type & datasets & tokens & continuous latents & SP trained continuous \\
\midrule
2D grids & 5 & 2.18 (1.80--2.63) & 2.54 (2.11--3.25) & 1.71 (1.50--2.02) \\
3D grids & 5 & 2.68 (2.29--3.22) & 3.42 (2.83--3.90) & 2.98 (2.58--3.31) \\
2D meshes and point clouds & 6 & 1.73 (1.20--3.06) & 1.85 (1.23--3.92) & 1.69 (1.22--3.45) \\
3D surfaces & 8 & 1.19 (0.92--1.61) & 1.25 (0.99--1.72) & 1.17 (0.88--1.55) \\
3D volume point clouds & 4 & 1.16 (0.92--1.44) & 1.21 (0.97--1.50) & 1.17 (0.93--1.46) \\
\midrule
all & 28 & 1.65 (0.92--3.22) & 1.84 (0.97--3.92) & 1.60 (0.88--3.45) \\
Ariadne more accurate & & 25 of 28 & 26 of 28 & 25 of 28 \\
\bottomrule
\end{tabular}

\end{table}

\begin{table}[!htbp]
  \centering
  \small
  \caption{Configuration of the Supernode Perceiver (SP).}
  \label{tab:sp}
  \begin{tabular}{@{}lp{0.74\linewidth}@{}}
    \toprule
    supernodes & one per Ariadne patch (the same segmentation); training: a random point of the patch, evaluation: the
    point nearest the patch centroid \\
    supernode pooling & each point to its 4 nearest supernodes of the window; message MLP (width 128) on the value, the
    2D/3D flag and Fourier features of the offset divided by the patch half-size; mean at the supernode \\
    encoder & 8 pre-norm transformer blocks, width 256, 8 heads, MLP ratio 4, full self-attention within the window, QK
    normalization~\citep{dehghani2023vit22b,wortsman2023proxies}; inputs: pooled message, Fourier features of the
    supernode position, log patch size, log point count, 2D/3D flag \\
    quantization & Ariadne's: a linear head to 9 channels, 8,192 learned unit vectors in 8 dimensions and 1,024
    amplitude levels; 23 bits per token \\
    decoder & 8 transformer blocks as in the encoder on the dequantized tokens; per query point an MLP of the Fourier
    features of its position, then 2 cross-attention blocks over its 16 nearest tokens, with keys and values shifted by
    a linear map of Fourier features of the offset to each token divided by that token's patch half-size \\
    loss & $L^1$ in transformed units $+\,0.1\times$ statistics loss $+\,0.25\times$ commitment loss \\
    optimizer & AdamW, learning rate $3\times10^{-4}$, 5k warm-up steps, cosine decay to zero at 300k steps, weight
    decay 0.01, clipping at 1 \\
    parameters & 14.6M \\
    \bottomrule
  \end{tabular}
\end{table}

In a pilot of 20,000 steps, a variant with UPT's own decoder, in which every query attends to all tokens of its window
through an embedding of its absolute position, had 35\% more validation error than the local decoder, most on adaptive
meshes and volume point clouds, whose patches can be far smaller than the finest position the embedding resolves.
Without QK normalization, the first full run diverged after about 46,000 steps, when the attention logits of the first
encoder block grew. Items larger than one window are evaluated in core-and-halo windows: the item's patches are split
by recursive median bisection into cores of at most half a window, each core is encoded together with the nearest
patches up to a full window, and only the core's tokens are kept; every point is decoded exactly once from exactly the
item's tokens. On the validation splits of the 13 training datasets with items larger than a window, 16 items each,
these windows were more accurate than encoding the whole item in one attention context, by 7\% for the quantized model
(5.28 against 5.66\% in geometric mean) and by 5\% for the continuous one (4.77 against 5.00\%), and both models are
evaluated with them.

\subsection{GAOT autoencoder (GAOT-AE)}
\label{app:gaot}
GAOT~\citep{wen2025gaot} encodes the values at arbitrary points onto a set of latent tokens with an attention-based
graph neural operator, processes the tokens with a transformer, and decodes them at the query points with a second
graph neural operator. We use its encoder and decoder, without the processor, as a tokenizer trained on each dataset
separately:
\begin{itemize}
  \item \textbf{Latent tokens.} The tokens sit on the occupied nodes of a lattice $h\,\mathbb Z^d$ in coordinates
        normalized to the dataset's bounding box. Empty nodes are never read by GAOT's encoder or decoder, so only the
        occupied nodes count. The spacing $h$ is set per dataset so that the mean number of occupied nodes equals
        Ariadne's number of tokens per item on the test split, and the radius of the graph operators is $1.04\,h$. On
        the surfaces, only 2--8\% of the lattice nodes are occupied.
  \item \textbf{Quantization.} A linear map reduces each latent token to nine channels, which are quantized with
        Ariadne's codebooks (8,192 learned morphologies and 1,024 amplitude levels) and mapped back by a second linear
        map. The tokens therefore carry 23 bits, as Ariadne's. A second arm keeps the nine channels continuous.
  \item \textbf{Training.} GAOT's nonlinear kernel, with lifting and hidden widths of 256, trained for 40,000 steps with
        an $L^1$ loss in Ariadne's transformed units on the dataset's training split, decoding all points of every
        item; we keep the checkpoint with the lowest validation error. With GAOT's default linear kernel, the encoder
        and decoder are affine in the field values, and the autoencoder was less accurate. The point coordinates are
        given to both decoders for free.
\end{itemize}
As a further reference that is not matched in bits, we also train GAOT in its own setup, with continuous latent tokens
on its own latent grid ($64^2$ in 2D, $64\times64\times32$ in 3D) and its transformer processor. \Cref{tab:gaot}
compares the three arms with Ariadne. Unlike Ariadne, each of these models is trained on a single dataset, and only on
the point datasets with a training split. At the same number of tokens and bits, GAOT-AE's error is \GaotRatio{} times
Ariadne's in geometric mean, higher on all \GaotCount{} datasets, and still \GaotBRatio{} times with continuous latents
of the same size, so the gap is not due to the quantization: GAOT aggregates the points onto a uniform lattice, so its
latent tokens do not follow the density of the points. In its own setup, with many more continuous latents, GAOT's
error is \GaotNRatio{} times Ariadne's in geometric mean. It is slightly more accurate than Ariadne on the acoustic
disk and within 25\% of it on the two elastic plates, but its error is 4.2 times
Ariadne's on NACA 2412 and 22 times on AirfRANS, whose meshes are strongly refined towards the airfoil, and 1.8 to 8
times on the nine surfaces and volumes.

\begin{table}[!htbp]
  \centering
  \small
  \caption{Relative $L^1$ error (\%) of Ariadne (with its tokens and with its continuous latents) and of the three GAOT
  arms on the full test splits. AE, tokens: GAOT's encoder and decoder with Ariadne's quantization, at Ariadne's
  number of tokens and bits. AE, continuous: the same with nine continuous channels per token. Own latent grid: GAOT
  with its processor and continuous latents on its own latent grid, not matched in size.}
  \label{tab:gaot}
  \begin{tabular}{@{}lrrrrr@{}}
\toprule
 & \multicolumn{2}{c}{Ariadne} & \multicolumn{3}{c}{GAOT} \\
\cmidrule(lr){2-3}\cmidrule(l){4-6}
dataset & tokens & continuous & AE, tokens & AE, continuous & own latent grid \\
\midrule
\multicolumn{6}{@{}l}{\emph{2D meshes and point clouds}} \\
Acoustic, disk & 3.40 & 3.01 & 28.2 & 24.3 & 3.27 \\
NACA 2412 (GAOT) & 0.235 & 0.210 & 1.06 & 0.743 & 0.994 \\
Elasticity, linear & 1.24 & 1.07 & 8.86 & 3.42 & 1.55 \\
Elasticity, rubber & 3.82 & 3.66 & 11.3 & 5.90 & 4.04 \\
AirfRANS & 0.976 & 0.982 & 18.3 & 16.6 & 21.1 \\
\multicolumn{6}{@{}l}{\emph{3D surfaces}} \\
NASA CRM & 4.64 & 4.25 & 29.6 & 28.2 & 23.1 \\
DrivAerNet++ & 3.69 & 3.34 & 9.15 & 7.79 & 12.8 \\
SuperWing & 3.64 & 3.19 & 9.67 & 7.81 & 6.50 \\
Emmi-Wing surface & 1.28 & 1.19 & 4.22 & 2.51 & 2.88 \\
HiLiftAeroML surface & 6.59 & 6.18 & 24.7 & 23.5 & 18.9 \\
SHIFT crash & 13.5 & 13.1 & 21.4 & 19.5 & 23.8 \\
\multicolumn{6}{@{}l}{\emph{3D volume point clouds}} \\
Emmi-Wing volume & 1.94 & 1.80 & 7.13 & 5.45 & 15.5 \\
HiLiftAeroML volume & 3.70 & 3.52 & 10.1 & 9.12 & 20.9 \\
SuperWing volume & 6.71 & 6.33 & 18.8 & 17.9 & 15.5 \\
\bottomrule
\end{tabular}

\end{table}

\subsection{Per-sample neural fields}
\label{app:inr}
\Cref{sec:inr} compares Ariadne with implicit neural representations fitted to each sample. The protocol is as follows.
\begin{itemize}
  \item \textbf{Datasets and items.} The held-out dataset of each data type (Allen--Cahn, The Well MHD, heat on the
        L-domain, SHIFT pump, DrivAerML volume) and seven training datasets (RiemannCurved, PDEBench CNS, cylindrical
        shear, NACA 2412, the acoustic disk, DrivAerNet++, Emmi-Wing volume); and \InrSharpCount{} datasets chosen for
        shocks and other sharp features: \InrNewHeldCount{} compressible-flow datasets of
        PDEgym~\citep{herde2024poseidon} that Ariadne never saw (the Riemann problems CE-RP and CE-RPUI, the
        Richtmyer--Meshkov and Kelvin--Helmholtz instabilities CE-RM and CE-KH, the Rayleigh--Taylor instability GCE-RT,
        and CE-Gauss as a smooth control), three 3D training grids (cloud--shock, Taylor--Green, gravity cooling) and
        three training surfaces (NASA CRM, SuperWing, SHIFT crash). Every model is scored on the same test items: the 32
        items of \cref{app:latent} on the 2D datasets (31 on PDEBench CNS, where one item of very low amplitude, on which
        Ariadne's reconstruction fails, is left out for every model; this changes no ranking), and 8 of them on the 3D grids, surfaces and volume point clouds (every fourth of the 32
        grid items, every second of the 16 others).
  \item \textbf{Error and rate.} Relative $L^1$ error as in \cref{tab:main}: in physical units per field, pooled over the
        items, and the mean over the fields. The rate is the stored bits per item divided by the number of points
        and fields, at Ariadne's default rate ($n_{\max}=32$; $4\times4$ and $2^3$ cells per token on grids). The point
        coordinates are not counted for any model, since every decoder needs them as queries; SIREN's bounding box and
        coordinate warp are counted. No model's shared network is counted per item.
  \item \textbf{SIREN.} A sine network with SIREN initialization~\citep{sitzmann2020siren} maps the coordinates,
        mapped per axis from the item's bounding box to $[-1,1]$, to all fields at once, normalized with Ariadne's
        per-dataset constants. Depth and frequency $\omega_0$ per data type: 3 and 20 on 2D grids, 3 and 30 on 3D grids,
        2 and 15 on 2D meshes, 5 and 30 on surfaces and volumes; on the \InrSharpCount{} added datasets $\omega_0$ was
        chosen per dataset on calibration or validation items (20 on the 2D grids, 15 on cloud--shock, 30 otherwise).
        The width is set per item as the largest whose stored
        weights do not exceed Ariadne's bits for that item. The fit uses Adam with a 2\% warm-up and a cosine decay to
        zero, a learning rate of $3\cdot10^{-3}$ ($10^{-3}$ on surfaces, $3\cdot10^{-4}$ on volumes) scaled down for
        widths above the default rate's, and the item's own relative $L^1$ error as the loss; every step uses all points
        in 2D and 65,536 random points in 3D. Each budget of 250 to 32,000 steps (16,000 in 3D) is a separate fit.
  \item \textbf{SIREN storage.} Half precision as in COIN~\citep{dupont2021coin}; half precision with the first layer,
        which is multiplied by $\omega_0$, in single precision; and, on 2D datasets, 8-bit matrices with
        quantization-aware fitting. On NACA 2412, surfaces and volumes, a variant replaces the bounding box by a per-axis
        piecewise-linear warp through 64 quantiles of the coordinates (16 on NACA 2412), stored with the weights,
        which spreads non-uniform points evenly. With
        plain COIN storage and coordinates, SIREN is more accurate than Ariadne's pre-trained tokens on
        \InrCoinBeatsPre{} of the \InrCount{} datasets. The hyperparameters were chosen on calibration items of the
        held-out datasets and reused for the training datasets of the same type.
  \item \textbf{Ariadne fine-tuned.} 10,000 steps of training phase B (\cref{app:phases}), starting from
        the final checkpoint, on the dataset's training split, or on three quarters of the calibration split for
        held-out datasets (8 to 64 simulations, none shared with the test items), keeping the checkpoint with the lowest validation error. Its optimized tokens follow
        \cref{app:latent} at four budgets, of which we report the best: one sweep of the local search from the encoder's
        tokens, three sweeps (2D only), 50 annealing steps, and 200 annealing steps followed by one sweep.
  \item \textbf{Timing.} One RTX 4090, mean over the items; for the optimized tokens without each job's first item,
        which carries the warm-up. Every time is the time to produce
        the encoded state of a new sample: for Ariadne's tokens the construction of the leaf tree and the encoder,
        without the pairs of points and patches that only the decoder reads; for the optimized tokens also these pairs,
        since the optimization decodes; for SIREN the fit of a single item. On one $256^3$ snapshot of The Well MHD (16.8 million points, seven fields), at the bits of Ariadne's $2^3$ tokens, NeurComp takes 2.9 hours per snapshot and reaches 0.67\% error, SIREN 41 minutes and 1.73\%, and Ariadne's encoder 2.4 minutes and 0.88\% (RTX Pro 6000).
\end{itemize}

\begin{figure}[!htbp]
  \centering
  \includegraphics[width=\textwidth]{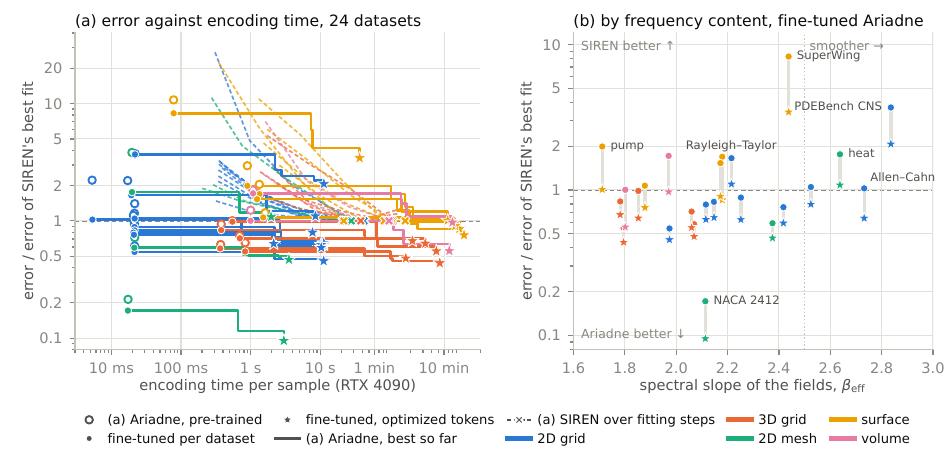}
  \caption{Ariadne against a per-sample neural field (SIREN, as in COIN) at the same bits per point and field, on
  \InrCount{} datasets, every model on the same test items. Errors (relative $L^1$) are divided by the error of SIREN's
  best fit (dashed line at 1). (a) Error against encoding time per sample on one RTX 4090: Ariadne pre-trained (open
  circles) and fine-tuned on the dataset (filled circles), the fine-tuned model's tokens optimized with growing budgets
  (best so far, ending at the stars), and SIREN after 250 to 32,000 fitting steps (dashed, crosses at its best).
  (b) The fine-tuned model (circles) and its optimized tokens (stars) against the spectral slope $\beta_{\mathrm{eff}}$
  of each dataset's fields; right of the dotted line ($\beta_{\mathrm{eff}}=\InrBetaCut$) the fields are smooth at the
  scale of a few points. Errors and times in \cref{tab:inr}.}
  \label{fig:inr}
\end{figure}

\paragraph{Results.} Counting errors within
\InrTiePct\% of each other as level, SIREN's best fit is more accurate than Ariadne's pre-trained tokens on
\InrPreSiren{} of the \InrCount{} datasets and than the fine-tuned model on \InrFtSiren{}, the fine-tuned model is more
accurate on \InrFtAri{}, and \InrFtTie{} are level. On grids and 2D meshes the outcome follows the frequency content of the fields, which we measure by an
effective slope $\beta_{\mathrm{eff}}$ of their energy spectrum, estimated from the second-order structure function so
that it is defined on any point set (below): a discontinuity gives $\beta_{\mathrm{eff}}=2$, and fields that
are smooth at the scale of a few points approach 3. Of the \InrRoughCount{} grids and meshes with
$\beta_{\mathrm{eff}}<\InrBetaCut$, the fine-tuned Ariadne is more accurate on \InrRoughAri{}: the shocks and
instabilities of RiemannCurved, CE-RP, CE-RPUI, CE-RM and CE-KH, the turbulence of the shear, Taylor--Green and MHD
grids, the cloud--shock interaction, the waves on the acoustic disk, and NACA 2412, whose mesh is strongly refined towards the airfoil and where SIREN has \InrFtWinMax{}
times Ariadne's error. The two are level on gravity cooling, and SIREN is more accurate only on the
Rayleigh--Taylor instability. Of the \InrSmoothCount{} smoother datasets, SIREN is more accurate on heat on the
L-domain, PDEBench CNS and CE-Gauss, and level on Allen--Cahn. A SIREN describes the whole sample with one function
and adapts all of its weights to it, without patch boundaries; but one frequency scale serves the whole sample, while
Ariadne's leaves and decoder adapt to local structure. On the surfaces and volumes $\beta_{\mathrm{eff}}$ does not
predict the outcome: it is at most \InrBetaPointMax{} there, yet SIREN is more accurate on \InrPointSiren{} of the
\InrPointCount{} and level on the DrivAerML volume, by up to \InrFtLossMax{} times on SuperWing. These samplings are
strongly non-uniform, refined towards thin boundary layers, and on \InrPointWarp{} of them SIREN's best variant warps
its coordinates per axis to spread the points evenly.

\paragraph{With per-sample effort of its own, Ariadne is more accurate on most datasets.} The fit takes
\InrSirenTimeMin{} to \InrSirenTimeMax{}\,s per sample, \InrSpeedupMin{} to \InrSpeedupMax{} times Ariadne's encoding
time (\InrAriTimeMin{} to \InrAriTimeMax{}, including the construction of the leaves of a new sample). Where SIREN is more accurate than the pre-trained tokens, it needs \InrMatchPreMin{} to
\InrMatchPreMax\,s of fitting to reach their error, \InrMatchPreRatioMin{} to \InrMatchPreRatioMax{} times Ariadne's
encoding time, and its shortest fits, of 250 steps, have \InrShortRatioMin{} to \InrShortRatioMax{} times the error of
the pre-trained tokens (\cref{fig:inr}a). The fine-tuned model's optimized tokens have a lower error than SIREN's best
fit on \InrFtOptWins{} of the \InrCount{} datasets (stars in \cref{fig:inr}b), and reach SIREN's best error before
SIREN's fit ends on \InrFtOptFaster{}. The optimization takes \InrOptTimeTwoMin{} to \InrOptTimeTwoMax{} per sample on
the 2D datasets, less than SIREN's fit, but \InrOptTimeThreeMin{} to \InrOptTimeThreeMax{} on the 3D grids, surfaces
and volumes, up to \InrOptSlowMax{} times SIREN's fit. SIREN remains more accurate on heat, PDEBench CNS,
Rayleigh--Taylor and SuperWing, where the optimized tokens have \InrOptRatioHeat{}, \InrOptRatioCNS{},
\InrOptRatioGCERT{} and \InrOptRatioSuperWing{} times its error, and the two are level on the pump. The samples of
PDEBench CNS differ in amplitude by two orders of magnitude; normalizing each sample by its own mean and standard
deviation halves the fine-tuned model's error there, but changes no ranking (see below).

\Cref{tab:inr} gives the errors and encoding times. On the twelve datasets listed first above, we also compared SIREN
with the pre-trained tokens at other rates, with leaves of 8 to 128 points (\cref{tab:nmax}) and with $8^2$ and $4^3$ cells per token on grids. The ranking is the
same at every rate on the datasets where SIREN is more accurate at the default rate, and on RiemannCurved, NACA 2412 and
the acoustic disk. On the two 3D grids, Ariadne is more accurate with its $2^3$ cells per token; with $4^3$ cells, which lie outside
Ariadne's training, SIREN is more accurate on the shear flow and the two are about level on MHD. Entropy coding of
Ariadne's tokens (\cref{tab:codebook}) changes no ranking.

\paragraph{Per-sample normalization.} SIREN is fitted to each sample, while Ariadne normalizes each field with constants
of the dataset. Normalizing each field of each sample by its own mean and standard deviation instead, stored in single
precision with the tokens (64 bits per field, counted in the rate), and fine-tuning with it as above, is at least as
accurate as the per-dataset normalization on \InrSampleNoWorse{} of the \InrSampleCount{} datasets listed first, on the
full evaluation items. It helps most on PDEBench CNS (\InrFtFullCNS\% to \InrFtSampleFullCNS\%), whose samples' standard deviations range
over two orders of magnitude, and on heat (\InrFtFullHeat\% to \InrFtSampleFullHeat\%). SIREN remains more accurate
on the same datasets, except on Allen--Cahn, where the two were within 3\% and Ariadne is now slightly ahead.

\paragraph{Spectral slope.} For a field with energy spectrum $E(k)\propto k^{-\beta}$ and $1<\beta<3$, the
second-order structure function $S_2(r)=\langle|u(x+r)-u(x)|^2\rangle$ grows as $r^{\beta-1}$. We therefore define
$\beta_{\mathrm{eff}}=1+\zeta_2$, where $\zeta_2$ is the slope of $\log S_2$ against $\log r$ over 2 to 8 sample
spacings, so that it is defined on any point set; on meshes and point clouds the spacing is each point's mean distance
to its four nearest neighbours. We take the mean over the fields and the median over four test items per dataset. A jump gives
$\beta_{\mathrm{eff}}=2$ and Kolmogorov turbulence $5/3$, and fields that are smooth over these scales saturate at 3.

\paragraph{All datasets.} The right half of \cref{tab:main} extends this comparison to all \TabNumDatasets{} datasets,
with 32 test items per dataset (16 on surfaces and volumes, 31 on PDEBench CNS as above, all 251 on the rubber plate,
and the ten test snapshots of the convective
boundary layer, whose protocol is given in \cref{app:datasets}), the same SIREN protocol, and one fixed recipe for the optimized tokens: 50 annealing
steps and one sweep, with the faster decoder of \cref{app:latent-cost}. Its encoding times are means over the items and
count, for Ariadne and SP alike, the work of the encoder: the leaf tree, the windows and the encoder's graph, not the
pairs of points and patches of the partition of unity, which only the decoder reads. The optimized tokens' times include
these pairs, since the optimization decodes, but not the one-off compilation per job. SP on the Emmi-Wing surface needs more than 24\,GB and was timed on an
RTX Pro 6000. On the grids, NeurComp~\citep{lu2021neurcomp}, which is defined on voxel grids only, fits one residual
SIREN per field with the authors' code and stores its weights as k-means indices within Ariadne's bits: on the 3D grids
with its default eight layers, 6-bit clusters and 250 passes over the volume (about 4{,}000 steps); on the 2D grids,
whose 23.5\,kbit per field eight layers cannot fit at 6 or 9 bits, with two or three layers and 6- or 7-bit clusters
chosen on validation samples (the authors' network at $d_{\mathrm{in}}=2$); its time is the fit.
\Cref{tab:main-times} gives the encoding times per dataset.

\begin{table}[!htbp]
  \centering
  \footnotesize
  \setlength{\tabcolsep}{3.5pt}
  \caption{Mean encoding time per sample of every method of \cref{tab:main}, on one RTX 4090 (SP on the Emmi-Wing
  surface: RTX Pro 6000), as described above, and SIREN's time over that of the fine-tuned Ariadne. Phaedra and
  NeurComp on the grids only, as in \cref{tab:main}. The convective boundary layer is not listed: its runs recorded no
  encoding times. $^{*}$Held out from Ariadne's training.}
  \label{tab:main-times}
  \begin{tabular}{@{}lrrrrrrrr@{}}
\toprule
 & \multicolumn{3}{c}{one model} & \multicolumn{4}{c}{fitted per dataset or sample} & SIREN / \\
\cmidrule(lr){2-4}\cmidrule(lr){5-8}
dataset & Ariadne & Phaedra & SP & fine-tuned & optimized & SIREN & NeurComp & fine-tuned \\
\midrule
\multicolumn{9}{@{}l}{\emph{2D grids}} \\
RiemannCurved & 22\,ms & 18\,ms & 15\,ms & 22\,ms & 2.1\,s & 33\,s & 100\,s & 1{,}523 \\
IEU Gauss & 11\,ms & 9.0\,ms & 10\,ms & 11\,ms & 1.2\,s & 35\,s & 34\,s & 3{,}170 \\
Acoustic, layered & 11\,ms & 7.4\,ms & 9.9\,ms & 11\,ms & 1.2\,s & 31\,s & 17\,s & 2{,}870 \\
PDEBench CNS & 22\,ms & 17\,ms & 15\,ms & 22\,ms & 2.1\,s & 31\,s & 68\,s & 1{,}419 \\
Allen--Cahn$^{*}$ & 5.3\,ms & 7.5\,ms & 7.7\,ms & 5.3\,ms & 809\,ms & 43\,s & 17\,s & 8{,}008 \\
\multicolumn{9}{@{}l}{\emph{3D grids}} \\
Cylindrical shear & 372\,ms & 39\,ms & 1.9\,s & 377\,ms & 36\,s & 88\,s & 45\,s & 232 \\
Taylor--Green (GenCFD) & 371\,ms & 38\,ms & 1.9\,s & 365\,ms & 36\,s & 88\,s & 45\,s & 241 \\
Cloud--shock & 516\,ms & 55\,ms & 2.7\,s & 547\,ms & 52\,s & 1.8\,min & 65\,s & 201 \\
The Well, gravity cooling & 697\,ms & 77\,ms & 3.8\,s & 699\,ms & 73\,s & 33\,s & 90\,s & 47 \\
The Well MHD$^{*}$ & 837\,ms & 88\,ms & 4.4\,s & 831\,ms & 84\,s & 38\,s & 1.8\,min & 46 \\
\multicolumn{9}{@{}l}{\emph{2D meshes and point clouds}} \\
Acoustic, disk & 22\,ms & -- & 21\,ms & 21\,ms & 933\,ms & 27\,s & -- & 1{,}256 \\
NACA 2412 (GAOT) & 17\,ms & -- & 16\,ms & 17\,ms & 933\,ms & 23\,s & -- & 1{,}333 \\
Elasticity, linear & 50\,ms & -- & 36\,ms & 50\,ms & 2.9\,s & 26\,s & -- & 524 \\
Elasticity, rubber & 49\,ms & -- & 33\,ms & 48\,ms & 2.7\,s & 26\,s & -- & 543 \\
AirfRANS & 461\,ms & -- & 726\,ms & 463\,ms & 32\,s & 46\,s & -- & 99 \\
Heat, L-domain$^{*}$ & 20\,ms & -- & 19\,ms & 20\,ms & 828\,ms & 28\,s & -- & 1{,}402 \\
\multicolumn{9}{@{}l}{\emph{3D surfaces}} \\
NASA CRM & 1.3\,s & -- & 3.2\,s & 1.3\,s & 1.9\,min & 1.8\,min & -- & 83 \\
DrivAerNet++ & 1.2\,s & -- & 2.7\,s & 1.2\,s & 91\,s & 97\,s & -- & 79 \\
SuperWing & 78\,ms & -- & 71\,ms & 78\,ms & 5.2\,s & 22\,s & -- & 278 \\
Emmi-Wing surface & 910\,ms & -- & 1.2\,s & 940\,ms & 62\,s & 19\,s & -- & 20 \\
HiLiftAeroML surface & 874\,ms & -- & 1.7\,s & 882\,ms & 66\,s & 73\,s & -- & 83 \\
SHIFT crash & 1.7\,s & -- & 2.9\,s & 1.5\,s & 2.4\,min & 2.8\,min & -- & 110 \\
SHIFT pump$^{*}$ & 859\,ms & -- & 1.9\,s & 898\,ms & 74\,s & 83\,s & -- & 93 \\
DrivAerML surface$^{*}$ & 805\,ms & -- & 1.8\,s & 794\,ms & 68\,s & 80\,s & -- & 101 \\
\multicolumn{9}{@{}l}{\emph{3D volume point clouds}} \\
Emmi-Wing volume & 1.1\,s & -- & 3.3\,s & 1.1\,s & 94\,s & 1.7\,min & -- & 96 \\
HiLiftAeroML volume & 1.3\,s & -- & 4.1\,s & 1.3\,s & 7.1\,min & 2.0\,min & -- & 90 \\
SuperWing volume & 1.0\,s & -- & 3.3\,s & 1.0\,s & 92\,s & 1.7\,min & -- & 102 \\
DrivAerML volume$^{*}$ & 975\,ms & -- & 2.9\,s & 998\,ms & 79\,s & 97\,s & -- & 97 \\
\bottomrule
\end{tabular}

\end{table}

\begin{table}[!htbp]
  \centering
  \footnotesize
  \setlength{\tabcolsep}{2.3pt}
  \caption{Ariadne against SIREN at the same bits, on the same test items: relative $L^1$ error (\%) as in \cref{tab:main},
  with the encoding time per sample on one RTX 4090 in brackets. $\beta_{\mathrm{eff}}$: spectral slope of the fields.
  Bits/pt: Ariadne's bits per point and field.
  Fine-tuned, opt.: the fine-tuned model's optimized tokens at their best budget. SIREN: its best storage variant and
  fitting budget. Ratio: optimized tokens over SIREN. Bold: the lowest error. $^{*}$Held out from Ariadne's training.}
  \label{tab:inr}
  \begin{tabular}{@{}l r r r c c c c r@{}}
\toprule
 & & & & \multicolumn{3}{c}{Ariadne} & & \\ \cmidrule(lr){5-7}
Dataset & $\beta_{\mathrm{eff}}$ & items & bits/pt & pre-trained & fine-tuned & fine-tuned, opt. & SIREN & ratio \\
\midrule
RiemannCurved & 1.97 & 32 & 1.44 & 4.07 (22\,ms) & 3.62 (22\,ms) & \textbf{3.03} (11\,s) & 6.66 (33\,s) & 0.45 \\
PDEBench CNS & 2.84 & 31 & 1.44 & 0.401 (22\,ms) & 0.395 (22\,ms) & 0.221 (11\,s) & \textbf{0.107} (31\,s) & 2.07 \\
Allen--Cahn$^{*}$ & 2.73 & 32 & 1.44 & 0.538 (5.3\,ms) & 0.248 (5.3\,ms) & \textbf{0.155} (2.1\,s) & 0.242 (43\,s) & 0.64 \\
CE-RP$^{*}$ & 2.25 & 32 & 1.44 & 0.703 (21\,ms) & 0.537 (21\,ms) & \textbf{0.379} (11\,s) & 0.605 (21\,s) & 0.63 \\
CE-RPUI$^{*}$ & 2.15 & 32 & 1.44 & 1.35 (21\,ms) & 1.19 (22\,ms) & \textbf{0.928} (11\,s) & 1.44 (21\,s) & 0.65 \\
CE-RM$^{*}$ & 2.12 & 32 & 1.44 & 1.99 (21\,ms) & 1.42 (21\,ms) & \textbf{1.12} (10\,s) & 1.79 (42\,s) & 0.63 \\
CE-KH$^{*}$ & 2.42 & 32 & 1.44 & 0.784 (21\,ms) & 0.596 (21\,ms) & \textbf{0.463} (10\,s) & 0.784 (33\,s) & 0.59 \\
GCE-RT$^{*}$ & 2.22 & 32 & 1.44 & 2.78 (17\,ms) & 2.08 (19\,ms) & 1.38 (8.5\,s) & \textbf{1.26} (44\,s) & 1.10 \\
CE-Gauss$^{*}$ & 2.52 & 32 & 1.44 & 0.483 (22\,ms) & 0.361 (22\,ms) & \textbf{0.275} (7.7\,s) & 0.345 (42\,s) & 0.80 \\
\addlinespace[2pt]
Cylindrical shear & 1.78 & 8 & 2.88 & 6.03 (0.38\,s) & 5.35 (0.38\,s) & \textbf{4.33} (3.5\,min) & 6.42 (88\,s) & 0.68 \\
Taylor--Green (GenCFD) & 2.07 & 8 & 2.88 & 6.11 (0.37\,s) & 5.65 (0.37\,s) & \textbf{4.65} (2.8\,min) & 9.72 (88\,s) & 0.48 \\
Cloud--shock & 1.85 & 8 & 2.88 & 1.76 (0.55\,s) & 1.73 (0.55\,s) & \textbf{1.13} (5.4\,min) & 1.76 (110\,s) & 0.64 \\
The Well, gravity cooling & 2.06 & 8 & 2.88 & 2.21 (0.70\,s) & 2.10 (0.70\,s) & \textbf{1.63} (7.7\,min) & 2.96 (33\,s) & 0.55 \\
The Well MHD$^{*}$ & 1.80 & 8 & 2.88 & 4.33 (0.84\,s) & 3.65 (0.83\,s) & \textbf{2.91} (8.7\,min) & 6.66 (38\,s) & 0.44 \\
\addlinespace[2pt]
Acoustic, disk & 2.38 & 32 & 1.19 & 3.54 (22\,ms) & 2.91 (21\,ms) & \textbf{2.30} (3.6\,s) & 4.92 (27\,s) & 0.47 \\
NACA 2412 & 2.11 & 32 & 1.63 & 0.263 (17\,ms) & 0.211 (17\,ms) & \textbf{0.117} (3.0\,s) & 1.23 (23\,s) & 0.10 \\
Heat, L-domain$^{*}$ & 2.64 & 32 & 1.26 & 0.941 (20\,ms) & 0.432 (20\,ms) & 0.266 (2.0\,s) & \textbf{0.246} (28\,s) & 1.08 \\
\addlinespace[2pt]
NASA CRM & 2.18 & 8 & 1.95 & 4.65 (1.3\,s) & 3.84 (1.3\,s) & \textbf{1.94} (17\,min) & 2.27 (111\,s) & 0.85 \\
DrivAerNet++ & 2.17 & 8 & 1.60 & 3.80 (1.2\,s) & 3.39 (1.2\,s) & \textbf{2.00} (14\,min) & 2.22 (97\,s) & 0.90 \\
SuperWing & 2.44 & 8 & 1.92 & 3.51 (78\,ms) & 2.70 (78\,ms) & 1.12 (37\,s) & \textbf{0.327} (22\,s) & 3.43 \\
SHIFT crash & 1.88 & 8 & 2.29 & 13.7 (1.6\,s) & 12.5 (1.5\,s) & \textbf{8.82} (19\,min) & 11.7 (2.8\,min) & 0.76 \\
SHIFT pump$^{*}$ & 1.71 & 8 & 2.07 & 10.2 (0.90\,s) & 6.84 (0.90\,s) & 3.46 (11\,min) & \textbf{3.44} (83\,s) & 1.01 \\
\addlinespace[2pt]
Emmi-Wing volume & 1.97 & 8 & 2.42 & 1.95 (1.1\,s) & 1.83 (1.1\,s) & \textbf{1.03} (13\,min) & 1.06 (104\,s) & 0.97 \\
DrivAerML volume$^{*}$ & 1.80 & 8 & 2.77 & 9.93 (1.0\,s) & 8.07 (1.0\,s) & \textbf{4.47} (12\,min) & 8.05 (97\,s) & 0.56 \\
\bottomrule
\end{tabular}

\end{table}

\section{Full results}
\label{app:results}

\subsection{Results per dataset}
\label{app:results-datasets}
\Cref{tab:full} gives Ariadne's error on the full test split of every dataset with its tokens and with the encoder's
continuous latents, and the error of the fields-only control model, which was trained with the same data, settings
and number of steps but without the geometry stream. The four latent settings of \cref{sec:analysis} are given per
dataset in \cref{tab:latent-datasets}.

\begin{table}[!htbp]
  \centering
  \small
  \caption{Relative $L^1$ error (\%) on the full test splits. Continuous: the encoder's latents decoded without
  quantization. Fields-only model: the control without the geometry stream. $^{*}$Held out from training.}
  \label{tab:full}
  \begin{tabular}{@{}lrrrr@{}}
\toprule
 & & \multicolumn{3}{c}{relative $L^1$ error (\%), full test split} \\
\cmidrule(l){3-5}
dataset & bits / point & Ariadne & continuous embedding & fields-only model \\
\midrule
\multicolumn{5}{@{}l}{\emph{2D grids}} \\
RiemannCurved & 1.44 & 4.06 & 3.33 & 4.00 \\
IEU Gauss & 1.44 & 0.446 & 0.288 & 0.441 \\
Acoustic, layered & 1.44 & 0.486 & 0.413 & 0.487 \\
PDEBench CNS & 1.44 & 0.399 & 0.319 & 0.388 \\
Allen--Cahn$^{*}$ & 1.44 & 0.560 & 0.397 & 0.532 \\
\multicolumn{5}{@{}l}{\emph{3D grids}} \\
Cylindrical shear & 2.88 & 5.32 & 4.04 & 5.11 \\
Taylor--Green (GenCFD) & 2.88 & 5.49 & 4.10 & 5.50 \\
Cloud--shock & 2.88 & 2.13 & 1.74 & 1.98 \\
The Well, gravity cooling & 2.88 & 2.00 & 1.59 & 1.97 \\
The Well MHD$^{*}$ & 2.88 & 4.76 & 3.53 & 4.75 \\
\multicolumn{5}{@{}l}{\emph{2D meshes and point clouds}} \\
Acoustic, disk & 1.19 & 3.40 & 3.01 & 3.29 \\
NACA 2412 (GAOT) & 1.63 & 0.235 & 0.210 & 0.229 \\
Elasticity, linear & 1.75 & 1.24 & 1.07 & 1.18 \\
Elasticity, rubber & 1.75 & 3.82 & 3.66 & 3.55 \\
AirfRANS & 1.54 & 0.976 & 0.982 & 0.943 \\
Heat, L-domain$^{*}$ & 1.26 & 0.851 & 0.627 & 0.835 \\
\multicolumn{5}{@{}l}{\emph{3D surfaces}} \\
NASA CRM & 1.95 & 4.64 & 4.25 & 4.35 \\
DrivAerNet++ & 1.62 & 3.69 & 3.34 & 3.70 \\
SuperWing & 1.91 & 3.64 & 3.19 & 3.40 \\
Emmi-Wing surface & 1.42 & 1.28 & 1.19 & 1.25 \\
HiLiftAeroML surface & 1.96 & 6.59 & 6.18 & 6.43 \\
SHIFT crash & 2.29 & 13.5 & 13.1 & 13.7 \\
SHIFT pump$^{*}$ & 2.09 & 11.0 & 10.1 & 11.5 \\
DrivAerML surface$^{*}$ & 2.23 & 12.9 & 12.2 & 13.0 \\
\multicolumn{5}{@{}l}{\emph{3D volume point clouds}} \\
Emmi-Wing volume & 2.51 & 1.94 & 1.80 & 1.89 \\
HiLiftAeroML volume & 2.52 & 3.70 & 3.52 & 3.63 \\
SuperWing volume & 2.39 & 6.71 & 6.33 & 6.52 \\
DrivAerML volume$^{*}$ & 2.77 & 9.90 & 9.40 & 10.1 \\
\bottomrule
\end{tabular}

\end{table}

\subsection{Ablations}
\label{app:ablations}
Every variant of \cref{fig:ablations-latents}a is trained on the 22 field training datasets alone, without the geometry
stream, for the first 100,000 steps of the 300,000-step schedule of \cref{app:optim} (phase A up to step 10,000), with
the same seed and data as its control: the fields-only model of \cref{tab:full} at step 100,000. Each variant changes
one thing:
\begin{itemize}
  \item \textbf{continuous latents}: no quantization; the morphology is the encoder's eight channels projected onto the
        unit sphere and the amplitude is not rounded, and the model is evaluated from these latents;
  \item \textbf{FSQ morphology}: a finite scalar quantizer~\citep{mentzer2024fsq} with levels $(8,8,8,4,4)$, 8,192
        codes, in place of the learned codebook; the amplitude levels are unchanged, so a token still has 23 bits;
  \item \textbf{no inter-patch encoder} and \textbf{no inter-patch decoder}: the message-passing layers of the
        inter-patch encoder, or of the decoder's token mixer, pass no messages between patches, with the same
        parameters; the decoder keeps the partition-of-unity blending;
  \item \textbf{local decoder only}: phase A continued to step 100,000, that is, the patch-local tokenizer of
        \cref{app:phases} without inter-patch encoder, inter-patch decoder or blending;
  \item \textbf{quarter width}: the inter-patch encoder and both decoders at width 128 instead of 512 (1.1M instead of
        14.3M parameters), with the learning rates of width 128 (\cref{app:optim});
  \item \textbf{wide intra-patch encoder}: the intra-patch encoder at width 256 instead of 64 (17.4M parameters), with
        the control's learning rates;
  \item \textbf{one patch size}: leaves of at most 32 points only in training, instead of 16, 32 and 64.
\end{itemize}
The variants without inter-patch messages and the local decoder only share phase A with the control and start from its
step-10,000 checkpoint. Every model is evaluated on the full test splits of the 28 datasets other than the convective
boundary layer, at $n_{\max}=32$.

\begin{table}[!htbp]
  \centering
  \small
  \setlength{\tabcolsep}{3pt}
  \caption{Ablations (values of \cref{fig:ablations-latents}a): error of each variant relative to a control trained in
  the same way, both at 100,000 steps (relative $L^1$ error, geometric mean over the datasets of each type, over the
  six held-out datasets and over all 28), and the number of datasets on which the variant is worse. Each model is
  trained once; paired bootstrap intervals over the test items are narrower than $\pm1\%$ but do not include the
  variation between training runs.}
  \label{tab:ablations}
  \begin{tabular}{@{}lrrrrrrrr@{}}
\toprule
 & \multicolumn{5}{c}{error relative to Ariadne at the same step} & & & \\
\cmidrule(lr){2-6}
ablation & 2D grids & 3D grids & 2D meshes & 3D surfaces & 3D volumes & held out & all 28 & worse \\
\midrule
continuous latents & 0.51 & 0.43 & 0.84 & 0.93 & 0.96 & 0.73 & \textbf{0.72} & 2/28 \\
FSQ morphology & 1.14 & 1.13 & 1.05 & 1.04 & 1.07 & 1.10 & \textbf{1.08} & 25/28 \\
no inter-patch encoder & 1.15 & 1.05 & 1.03 & 1.02 & 1.03 & 1.07 & \textbf{1.05} & 23/28 \\
no inter-patch decoder & 1.75 & 1.44 & 1.56 & 1.38 & 1.27 & 1.45 & \textbf{1.47} & 28/28 \\
local decoder only & 2.12 & 1.52 & 1.71 & 1.33 & 1.23 & 1.52 & \textbf{1.54} & 28/28 \\
quarter width & 3.37 & 1.91 & 2.38 & 1.64 & 1.45 & 2.01 & \textbf{2.04} & 28/28 \\
wide intra-patch encoder & 1.45 & 1.13 & 1.32 & 1.15 & 1.11 & 1.17 & \textbf{1.22} & 27/28 \\
one patch size & 1.10 & 1.00 & 1.06 & 1.05 & 1.05 & 1.05 & \textbf{1.05} & 25/28 \\
\bottomrule
\end{tabular}

\end{table}

\begin{table}[!htbp]
  \centering
  \footnotesize
  \setlength{\tabcolsep}{3.5pt}
  \caption{Ablations per dataset: relative $L^1$ error (\%) on the full test splits of the control (Ariadne's
  fields-only run at 100,000 steps) and of each variant at the same step; cont.\ decode: the control decoded from its
  continuous latents. $^{*}$Held out from training.}
  \label{tab:ablations-datasets}
  \resizebox{\textwidth}{!}{\begin{tabular}{@{}lrrrrrrrrrr@{}}
\toprule
dataset & Ariadne & continuous & FSQ & no enc.\ msg. & no dec.\ msg. & local only & quarter & wide enc. & one size & cont.\ decode \\
\midrule
\multicolumn{11}{@{}l}{\emph{2D grids}} \\
RiemannCurved & 4.34 & 3.32 & 4.95 & 4.57 & 5.38 & 6.05 & 6.75 & 4.75 & 4.41 & 3.60 \\
IEU Gauss & 0.538 & 0.271 & 0.664 & 0.691 & 0.958 & 1.20 & 2.24 & 0.889 & 0.627 & 0.386 \\
Acoustic, layered & 0.715 & 0.357 & 0.775 & 0.899 & 1.67 & 2.13 & 3.20 & 1.25 & 0.869 & 0.607 \\
PDEBench CNS & 0.625 & 0.267 & 0.679 & 0.671 & 1.16 & 1.32 & 2.36 & 0.913 & 0.656 & 0.489 \\
Allen--Cahn$^{*}$ & 0.676 & 0.287 & 0.785 & 0.735 & 1.17 & 1.48 & 2.68 & 0.944 & 0.712 & 0.524 \\
\multicolumn{11}{@{}l}{\emph{3D grids}} \\
Cylindrical shear & 5.81 & 2.89 & 6.86 & 6.20 & 8.41 & 9.09 & 10.56 & 6.60 & 5.89 & 4.42 \\
Taylor--Green (GenCFD) & 5.96 & 2.88 & 7.26 & 6.41 & 8.57 & 9.39 & 11.05 & 6.65 & 6.19 & 4.47 \\
Cloud--shock & 3.07 & 0.909 & 2.93 & 3.04 & 4.28 & 4.24 & 5.59 & 3.43 & 2.71 & 2.27 \\
The Well, gravity cooling & 2.29 & 0.976 & 2.57 & 2.40 & 3.26 & 3.37 & 4.81 & 2.60 & 2.34 & 1.79 \\
The Well MHD$^{*}$ & 5.19 & 2.65 & 6.25 & 5.55 & 7.78 & 8.42 & 10.09 & 5.98 & 5.43 & 3.82 \\
\multicolumn{11}{@{}l}{\emph{2D meshes}} \\
Acoustic, disk & 3.99 & 3.73 & 4.42 & 4.25 & 6.22 & 8.28 & 8.27 & 4.92 & 3.99 & 3.57 \\
NACA 2412 (GAOT) & 0.312 & 0.295 & 0.344 & 0.316 & 0.521 & 0.566 & 0.789 & 0.374 & 0.328 & 0.283 \\
Elasticity, linear & 1.66 & 1.44 & 1.71 & 1.65 & 2.66 & 2.77 & 4.31 & 2.39 & 1.72 & 1.47 \\
Elasticity, rubber & 4.29 & 4.00 & 4.31 & 4.37 & 5.26 & 5.39 & 6.60 & 5.03 & 4.36 & 4.09 \\
AirfRANS & 1.70 & 0.915 & 1.60 & 1.59 & 2.41 & 2.20 & 4.25 & 2.59 & 2.09 & 1.66 \\
Heat, L-domain$^{*}$ & 0.997 & 0.905 & 1.10 & 1.14 & 1.97 & 2.46 & 3.49 & 1.38 & 1.06 & 0.775 \\
\multicolumn{11}{@{}l}{\emph{3D surfaces}} \\
NASA CRM & 6.17 & 6.25 & 6.55 & 6.38 & 10.56 & 10.30 & 12.36 & 8.14 & 6.40 & 5.63 \\
DrivAerNet++ & 4.25 & 3.87 & 4.50 & 4.37 & 5.46 & 5.52 & 6.75 & 4.85 & 4.34 & 3.87 \\
SuperWing & 5.17 & 4.99 & 5.46 & 5.14 & 9.68 & 9.25 & 12.64 & 6.83 & 6.49 & 4.65 \\
Emmi-Wing surface & 1.53 & 1.36 & 1.58 & 1.52 & 2.14 & 2.00 & 2.85 & 1.86 & 1.49 & 1.44 \\
HiLiftAeroML surface & 7.47 & 7.22 & 7.84 & 7.68 & 10.00 & 9.75 & 11.51 & 8.42 & 7.48 & 7.00 \\
SHIFT crash & 15.41 & 13.56 & 15.09 & 16.11 & 16.82 & 16.57 & 18.43 & 14.98 & 15.65 & 14.62 \\
SHIFT pump$^{*}$ & 13.12 & 12.05 & 13.70 & 13.70 & 17.93 & 16.90 & 19.94 & 14.72 & 13.83 & 12.03 \\
DrivAerML surface$^{*}$ & 13.90 & 12.55 & 14.58 & 14.34 & 15.95 & 14.59 & 17.44 & 14.23 & 14.29 & 13.16 \\
\multicolumn{11}{@{}l}{\emph{3D volumes}} \\
Emmi-Wing volume & 2.37 & 2.26 & 2.64 & 2.46 & 3.40 & 3.50 & 4.14 & 2.88 & 2.42 & 2.19 \\
HiLiftAeroML volume & 4.14 & 4.14 & 4.43 & 4.27 & 5.33 & 4.82 & 6.06 & 4.69 & 4.19 & 3.95 \\
SuperWing volume & 7.56 & 7.36 & 7.87 & 7.72 & 9.37 & 9.42 & 10.29 & 8.20 & 8.53 & 7.16 \\
DrivAerML volume$^{*}$ & 10.67 & 9.88 & 11.31 & 10.91 & 12.24 & 11.25 & 13.59 & 10.75 & 11.08 & 10.17 \\
\bottomrule
\end{tabular}
}
\end{table}

\subsection{Error against the leaf size}
\label{app:nmax}
\begin{figure}[!htbp]
  \centering
  \includegraphics[width=\textwidth]{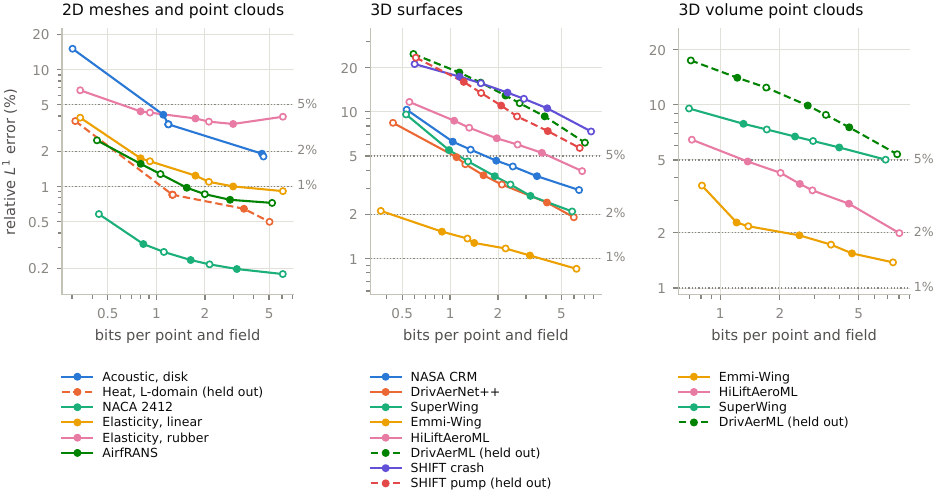}
  \caption{Error against bits per point and field on the 18 point datasets. Markers from left to right: $n_{\max}=128$,
  64, 48, 32, 24, 16 and 8 points per patch. Filled markers: leaf sizes used in training (16, 32, 64); open markers:
  other leaf sizes. Dashed: held-out datasets. Error: relative $L^1$ per field, pooled over the test items, averaged over
  the fields of the dataset.}
  \label{fig:nmax}
\end{figure}

\Cref{tab:nmax-datasets} gives the error of every point dataset with leaves of 8 to 128 points, and \cref{fig:nmax}
plots it against the rate. Leaves of the sizes stored with the data (16, 32 and 64 points, and 8 on the volumes) are
used as stored; all other leaves are built by the same procedure, which reproduces the stored leaves bit for bit. On
uniform 2D meshes, a level of the quadtree multiplies the number of leaves by about four, so neighboring leaf sizes
often give the same leaves: the heat L-domain has about 770 tokens with leaves of 24 to 64 points. Over the tested
leaf sizes, an error below 1\% is reached by 5 of the 18 datasets, below 2\% by 9 and below 5\% by 13; the crash and
pump surfaces, the road-car surface and volume and the SuperWing volume stay above 5\% even with leaves of 8 points.
The hyperelastic plate is the only dataset whose error is lowest with leaves of 16 rather than 8 points. Leaves of 16 instead of 32 points cost
1.6 to 3.8 times the tokens and lower the error by 20--26\% in geometric mean over each data type (\cref{tab:nmax});
leaves of 8 points, never seen in training, continue the power law of the trained leaf sizes, while leaves of 128 points
cost more than it predicts. On several large 3D datasets, an error of 1\% would need more tokens than points.

\begin{table}[!htbp]
  \centering
  \small
  \caption{Error and rate against the leaf size $n_{\max}$ on the 18 point datasets, held-out ones included, with the
  same model (full test splits): bits per point and field and relative $L^1$ error, geometric means over the datasets
  of each type. Bold: the leaf sizes used in training. Per dataset in \cref{tab:nmax-datasets}.}
  \label{tab:nmax}
  \begin{tabular}{@{}lrrrrrrrr@{}}
\toprule
 & & \multicolumn{7}{c}{$n_{\max}$ (points per patch)} \\
\cmidrule(l){3-9}
data type (datasets) & & 8 & \textbf{16} & 24 & \textbf{32} & 48 & \textbf{64} & 128 \\
\midrule
2D meshes and point clouds (6) & bits per point & 5.5 & 3.3 & 1.7 & 1.5 & 1.1 & 0.92 & 0.36 \\
 & rel.\ $L^1$ (\%) & 0.865 & 0.928 & 1.13 & 1.21 & 1.39 & 1.54 & 3.56 \\
\addlinespace
3D surfaces (8) & bits per point & 6.5 & 3.7 & 2.5 & 1.9 & 1.4 & 1.1 & 0.52 \\
 & rel.\ $L^1$ (\%) & 3.16 & 4.18 & 5.00 & 5.63 & 6.67 & 7.62 & 11.2 \\
\addlinespace
3D volume point clouds (4) & bits per point & 7.5 & 4.4 & 3.2 & 2.5 & 1.7 & 1.3 & 0.73 \\
 & rel.\ $L^1$ (\%) & 2.93 & 3.74 & 4.26 & 4.67 & 5.38 & 5.93 & 7.90 \\
\midrule
all point data (18) & bits per point & 6.4 & 3.7 & 2.3 & 1.9 & 1.3 & 1.1 & 0.49 \\
 & rel.\ $L^1$ (\%) & 2.02 & 2.47 & 2.94 & 3.23 & 3.77 & 4.23 & 7.08 \\
\bottomrule
\end{tabular}

\end{table}

\begin{table}[!htbp]
  \centering
  \small
  \caption{Relative $L^1$ error (\%, mean over the fields) of the same model with leaves of at most $n_{\max}$ points,
  on the full test splits. Bold: the leaf sizes used in training. $^{*}$Held out from training.}
  \label{tab:nmax-datasets}
  \begin{tabular}{@{}lrrrrrrr@{}}
\toprule
 & \multicolumn{7}{c}{$n_{\max}$ (points per patch)} \\
\cmidrule(l){2-8}
dataset & 8 & \textbf{16} & 24 & \textbf{32} & 48 & \textbf{64} & 128 \\
\midrule
\multicolumn{8}{@{}l}{\emph{2D meshes and point clouds}} \\
Acoustic, disk & 1.80 & 1.91 & 3.40 & 3.40 & 3.40 & 4.11 & 15.1 \\
Heat, L-domain$^{*}$ & 0.499 & 0.645 & 0.850 & 0.851 & 0.851 & 0.851 & 3.63 \\
NACA 2412 (GAOT) & 0.178 & 0.197 & 0.216 & 0.235 & 0.276 & 0.322 & 0.581 \\
Elasticity, linear & 0.913 & 1.00 & 1.10 & 1.24 & 1.64 & 1.74 & 3.88 \\
Elasticity, rubber & 3.95 & 3.43 & 3.59 & 3.82 & 4.28 & 4.39 & 6.65 \\
AirfRANS & 0.724 & 0.770 & 0.860 & 0.976 & 1.28 & 1.56 & 2.48 \\
\multicolumn{8}{@{}l}{\emph{3D surfaces}} \\
NASA CRM & 2.93 & 3.64 & 4.24 & 4.64 & 5.52 & 6.25 & 10.3 \\
DrivAerNet++ & 1.91 & 2.41 & 3.19 & 3.69 & 4.39 & 4.90 & 8.40 \\
SuperWing & 2.09 & 2.67 & 3.19 & 3.64 & 4.59 & 5.48 & 9.59 \\
Emmi-Wing surface & 0.851 & 1.05 & 1.17 & 1.28 & 1.37 & 1.52 & 2.11 \\
HiLiftAeroML surface & 3.94 & 5.25 & 5.97 & 6.59 & 7.78 & 8.69 & 11.7 \\
DrivAerML surface$^{*}$ & 6.16 & 9.30 & 11.4 & 12.9 & 15.8 & 18.5 & 24.7 \\
SHIFT crash & 7.34 & 10.6 & 12.3 & 13.5 & 15.6 & 17.3 & 21.1 \\
SHIFT pump$^{*}$ & 5.67 & 7.38 & 9.29 & 11.0 & 13.4 & 16.0 & 23.4 \\
\multicolumn{8}{@{}l}{\emph{3D volume point clouds}} \\
Emmi-Wing volume & 1.38 & 1.55 & 1.73 & 1.94 & 2.17 & 2.28 & 3.62 \\
HiLiftAeroML volume & 1.99 & 2.89 & 3.41 & 3.70 & 4.25 & 4.90 & 6.45 \\
SuperWing volume & 5.02 & 5.85 & 6.34 & 6.71 & 7.33 & 7.87 & 9.55 \\
DrivAerML volume$^{*}$ & 5.37 & 7.53 & 8.81 & 9.90 & 12.4 & 14.0 & 17.5 \\
\bottomrule
\end{tabular}

\end{table}

\section{Reconstructions in the four latent settings}
\label{app:renders}
\Cref{fig:ls-grid2d,fig:ls-grid3d,fig:ls-mesh2d,fig:ls-surface3d,fig:ls-volume3d,fig:ls-geometry} show one test
item per dataset, decoded by the same frozen decoder from the four latents of \cref{sec:analysis}: the evaluated item
nearest the middle of the test split (for the three shape corpora, the middle one of the 24 benchmark shapes). For
fields, the top row of each panel shows the truth and the four reconstructions of the dataset's first field on the
truth's color scale, and the bottom row the four absolute errors on one shared scale, logarithmic where marked. The
titles give the relative $L^1$ error of the field shown, and the text on the left the item's error averaged over all
its fields. For geometry, the decoded surface samples are colored by their distance to the true surface, in point
spacings; the titles give the mean of that distance (acc) and the share of true points with no decoded sample within
one spacing (missed).

\begin{figure}[p]
  \centering
  \begin{subfigure}{\textwidth}
    \centering
    \includegraphics[width=0.88\textwidth,height=0.27\textheight,keepaspectratio]{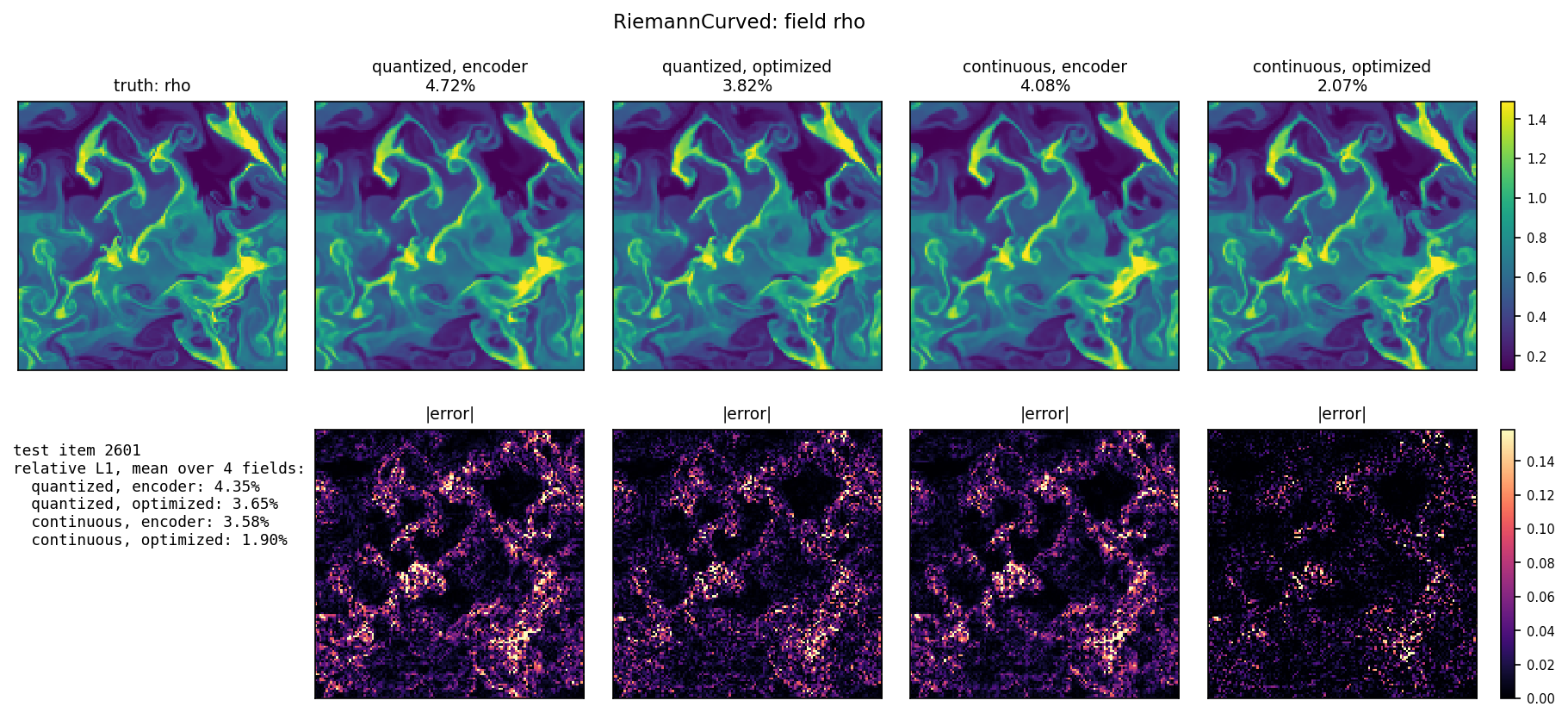}
    \caption{RiemannCurved, test item 2601, field \texttt{rho}}
    \label{fig:ls-grid2d-riemann2d}
  \end{subfigure}
  \par\medskip
  \begin{subfigure}{\textwidth}
    \centering
    \includegraphics[width=0.88\textwidth,height=0.27\textheight,keepaspectratio]{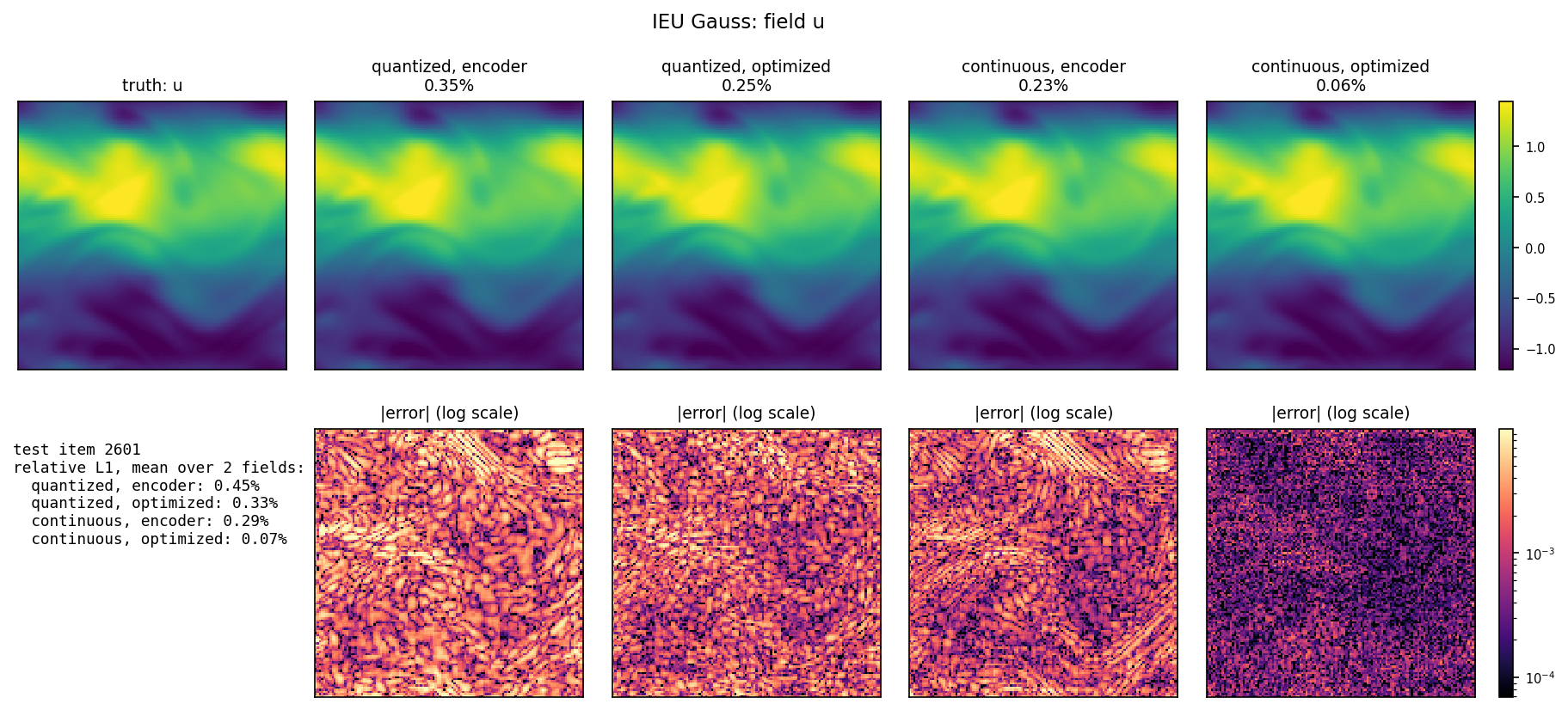}
    \caption{IEU Gauss, test item 2601, field \texttt{u}}
    \label{fig:ls-grid2d-ieu2d_gauss}
  \end{subfigure}
  \par\medskip
  \begin{subfigure}{\textwidth}
    \centering
    \includegraphics[width=0.88\textwidth,height=0.27\textheight,keepaspectratio]{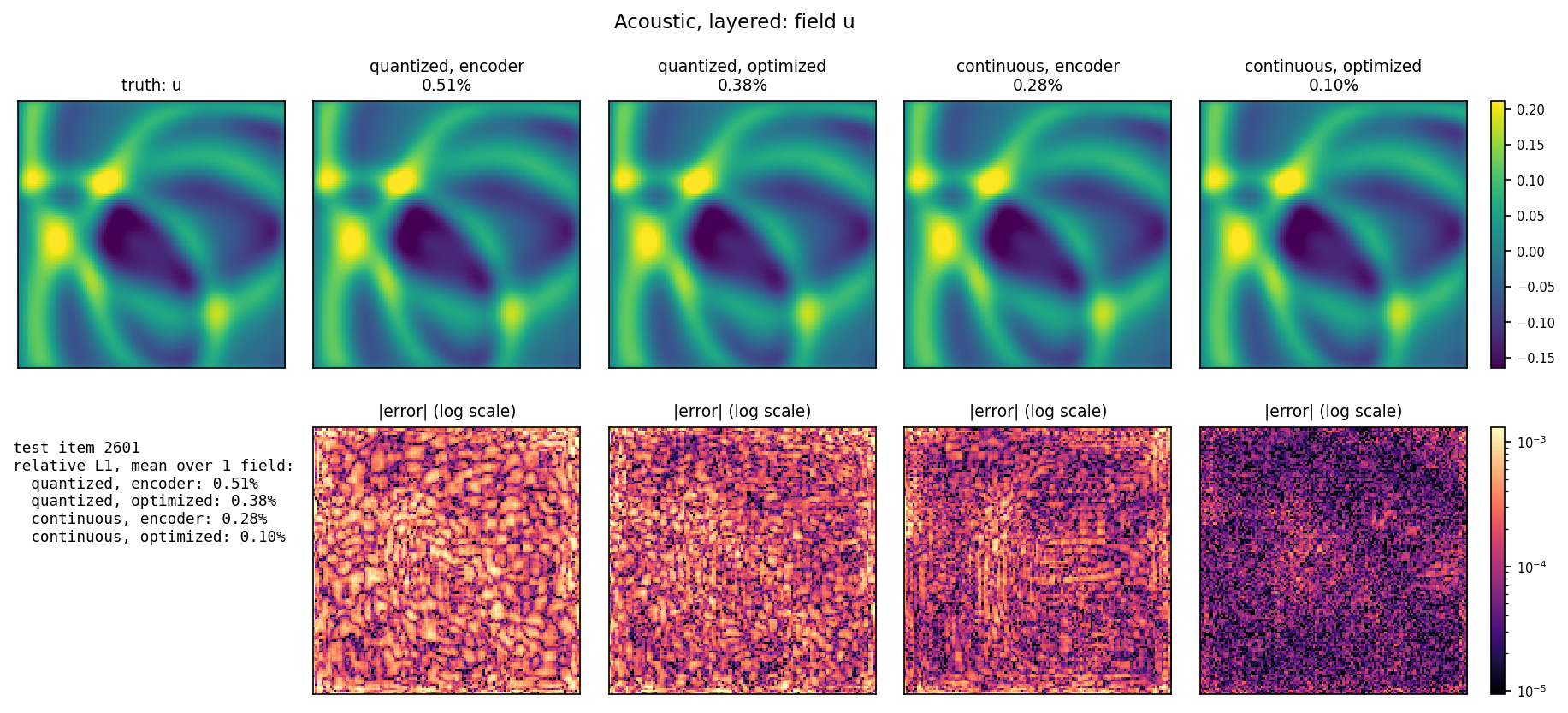}
    \caption{Acoustic, layered, test item 2601, field \texttt{u}}
    \label{fig:ls-grid2d-awa2d_layer}
  \end{subfigure}
  \caption{2D grids: one test item per dataset, reconstructed by Ariadne from the four latents of \cref{app:latent-settings}, showing the field. Continued on the next page.}
  \label{fig:ls-grid2d}
\end{figure}

\begin{figure}[p]
  \ContinuedFloat
  \centering
  \begin{subfigure}{\textwidth}
    \centering
    \includegraphics[width=0.88\textwidth,height=0.27\textheight,keepaspectratio]{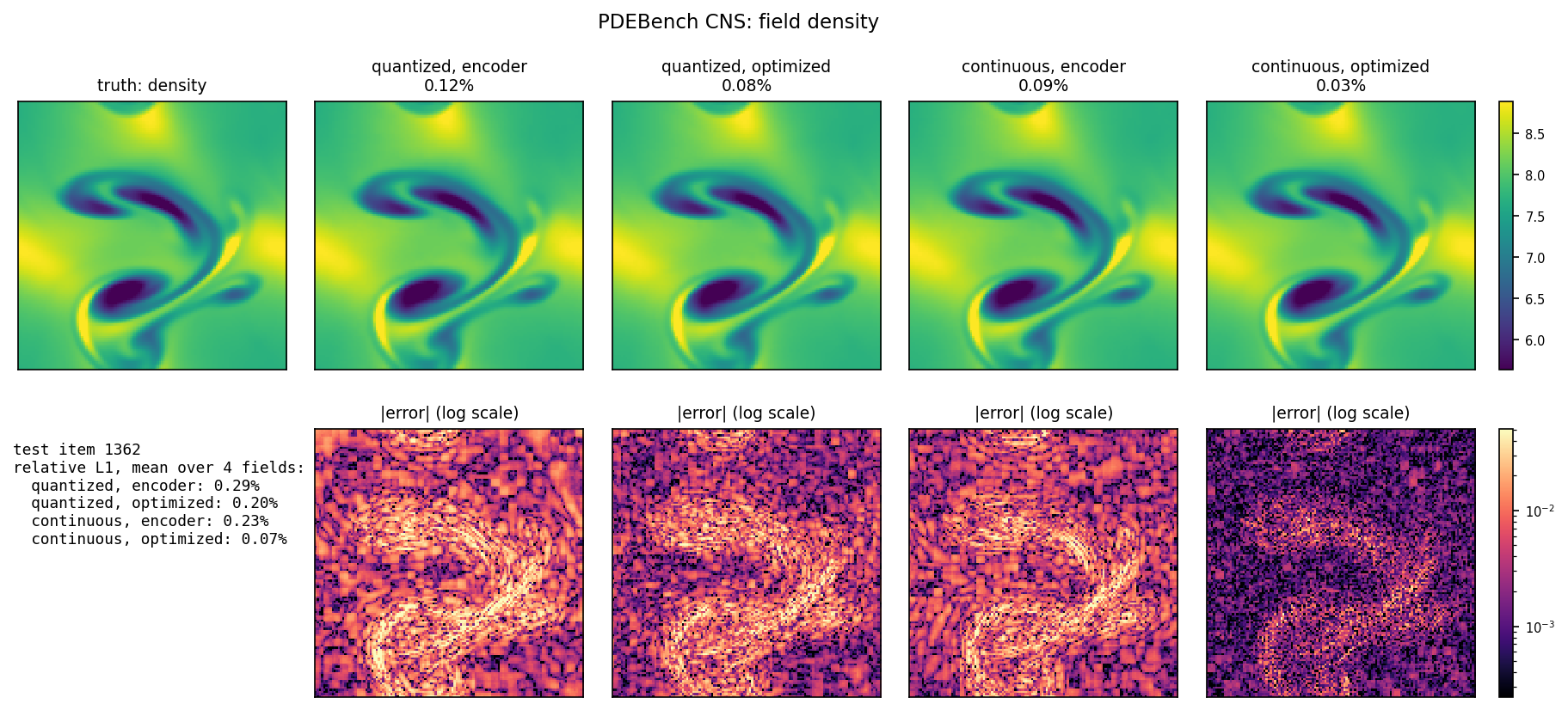}
    \caption{PDEBench CNS, test item 1362, field \texttt{density}}
    \label{fig:ls-grid2d-pdebench_cns2d}
  \end{subfigure}
  \par\medskip
  \begin{subfigure}{\textwidth}
    \centering
    \includegraphics[width=0.88\textwidth,height=0.27\textheight,keepaspectratio]{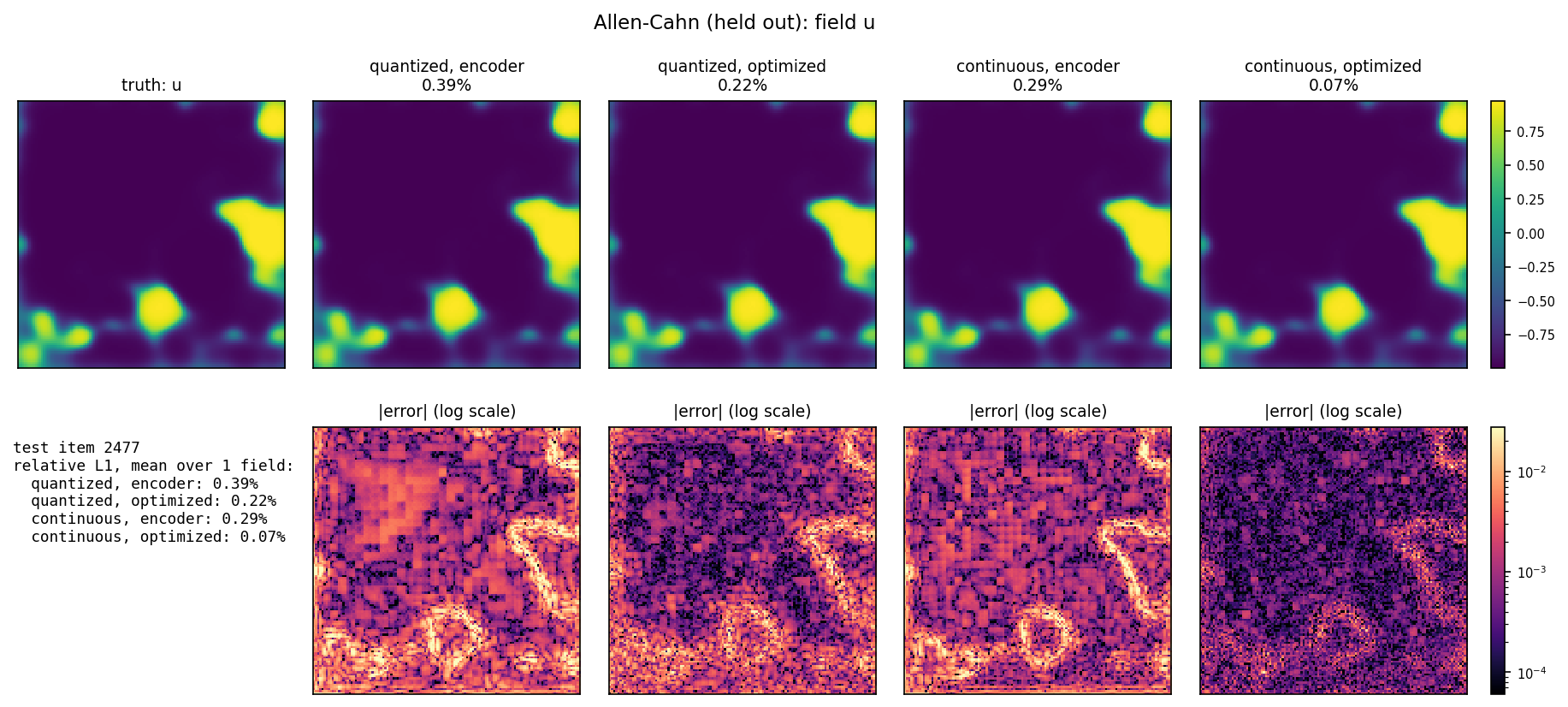}
    \caption{Allen--Cahn (held out), test item 2477, field \texttt{u}}
    \label{fig:ls-grid2d-alc2d_sin}
  \end{subfigure}
  \caption[]{2D grids (continued).}
\end{figure}

\begin{figure}[p]
  \centering
  \begin{subfigure}{\textwidth}
    \centering
    \includegraphics[width=0.88\textwidth,height=0.27\textheight,keepaspectratio]{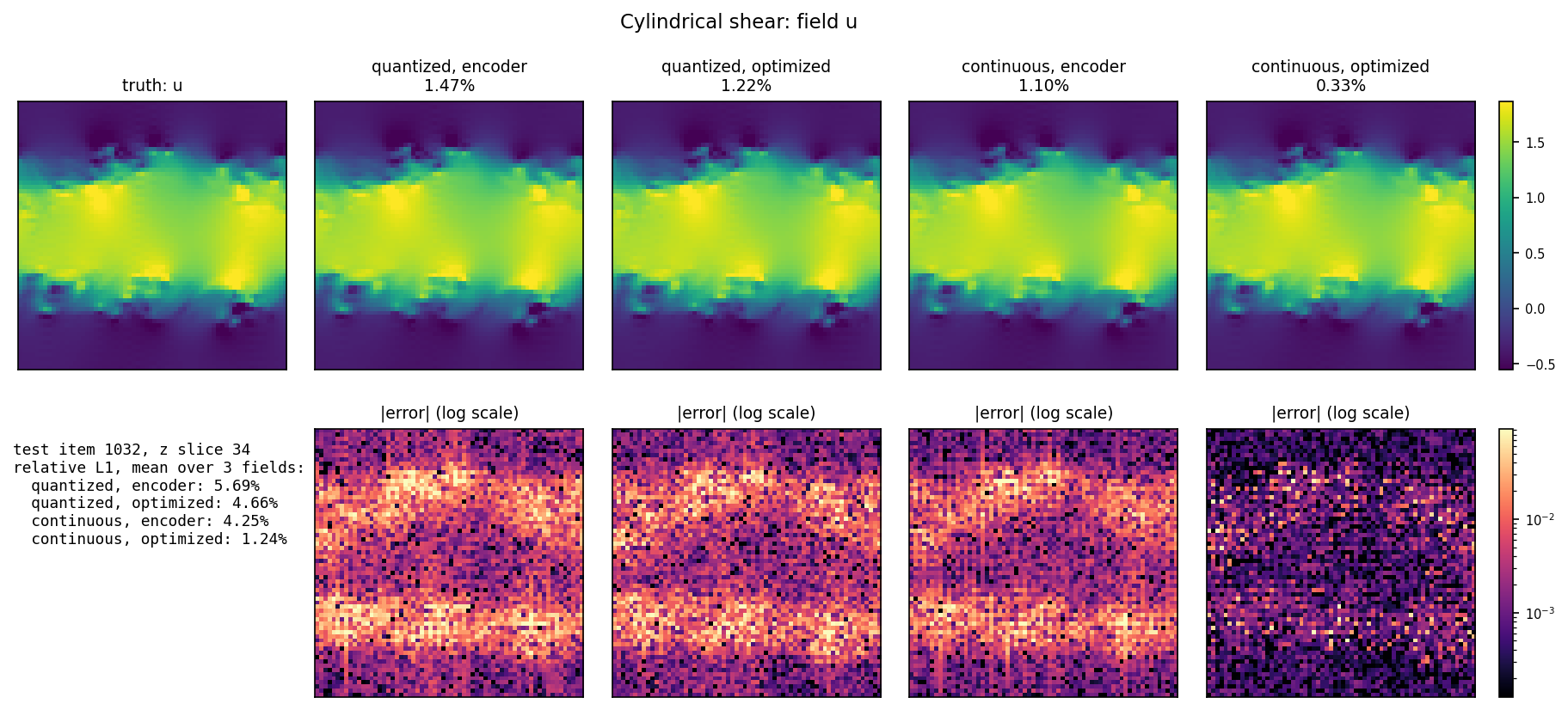}
    \caption{Cylindrical shear, test item 1032, field \texttt{u}}
    \label{fig:ls-grid3d-shear3d}
  \end{subfigure}
  \par\medskip
  \begin{subfigure}{\textwidth}
    \centering
    \includegraphics[width=0.88\textwidth,height=0.27\textheight,keepaspectratio]{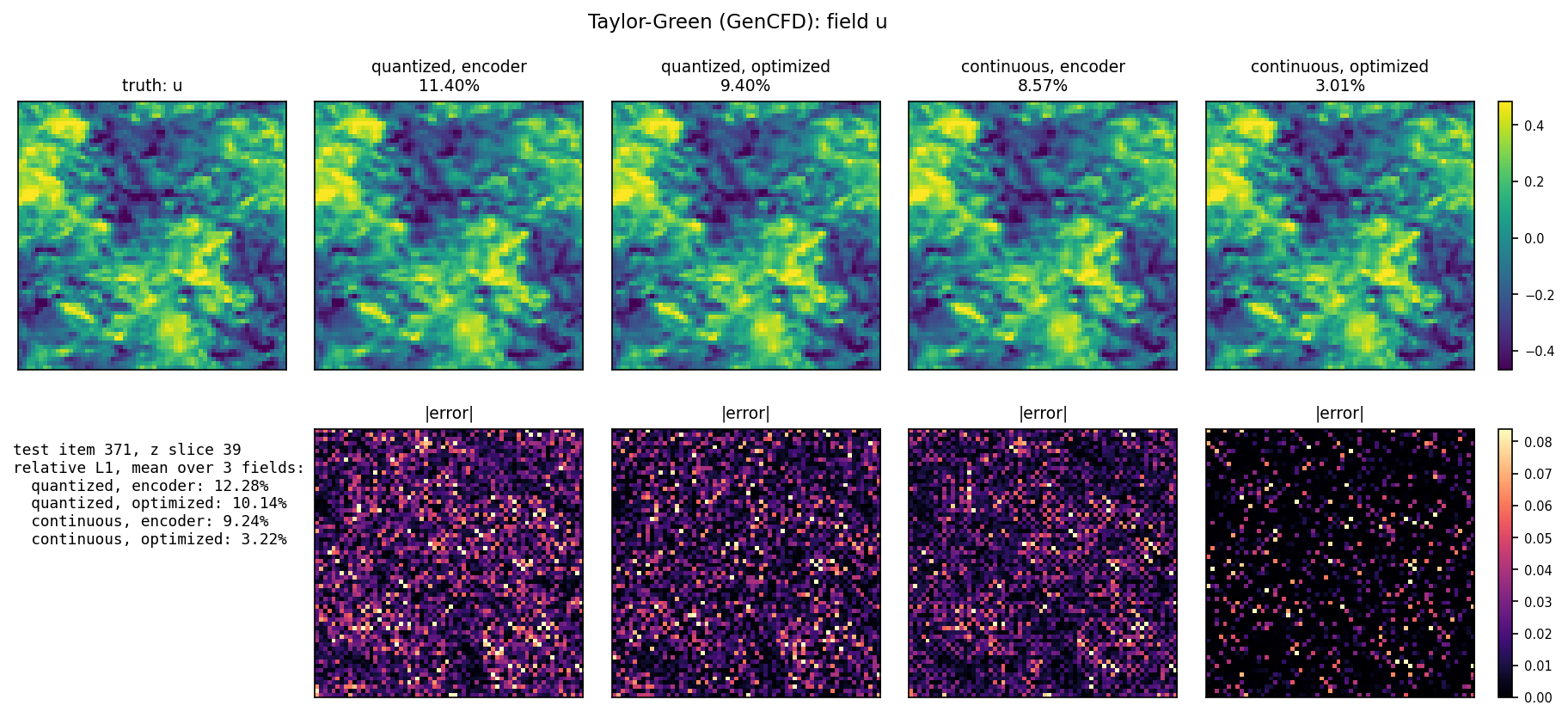}
    \caption{Taylor--Green (GenCFD), test item 371, field \texttt{u}}
    \label{fig:ls-grid3d-gencfd_tg3d}
  \end{subfigure}
  \par\medskip
  \begin{subfigure}{\textwidth}
    \centering
    \includegraphics[width=0.88\textwidth,height=0.27\textheight,keepaspectratio]{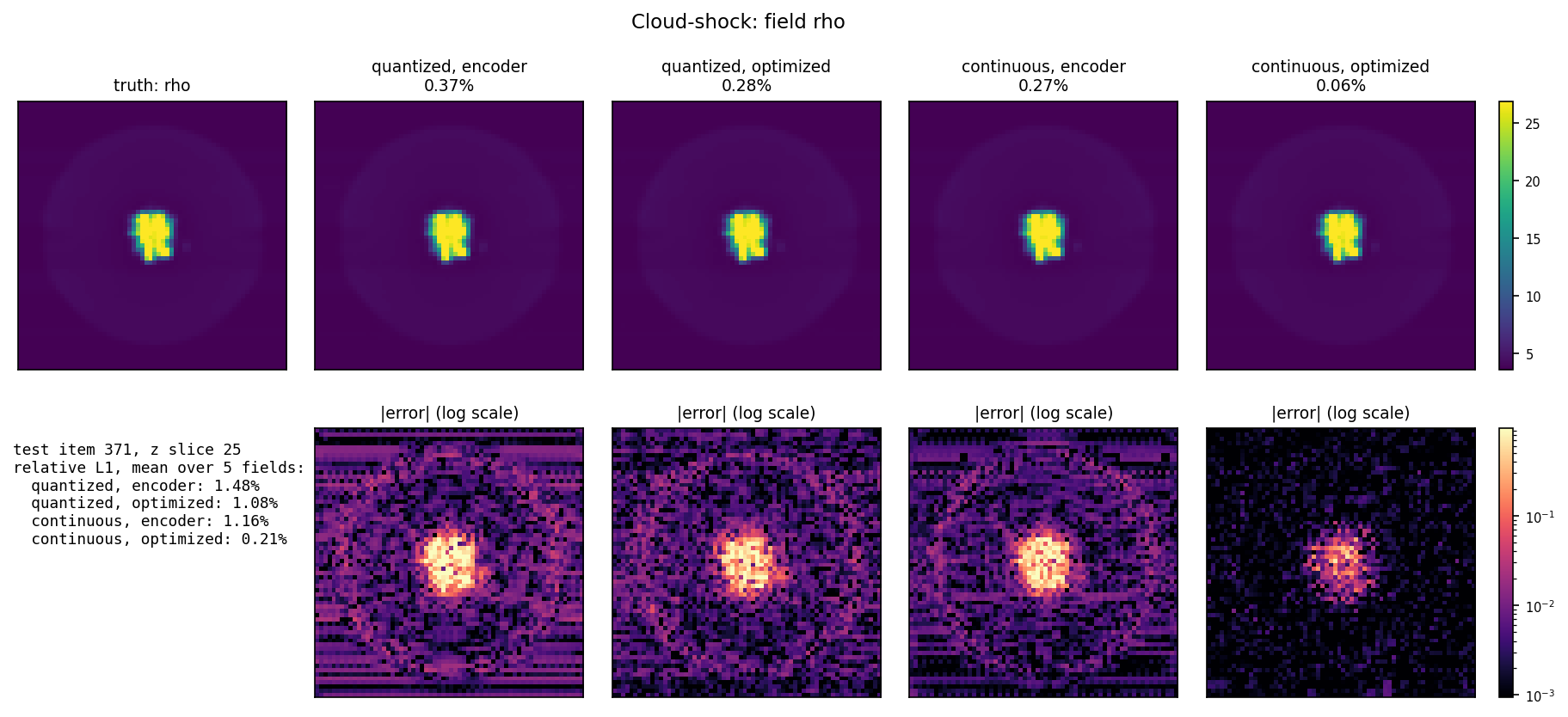}
    \caption{Cloud--shock, test item 371, field \texttt{rho}}
    \label{fig:ls-grid3d-gencfd_cloudshock3d}
  \end{subfigure}
  \caption{3D grids: one test item per dataset, reconstructed by Ariadne from the four latents of \cref{app:latent-settings}, showing the $z$-slice where the truth varies most. Continued on the next page.}
  \label{fig:ls-grid3d}
\end{figure}

\begin{figure}[p]
  \ContinuedFloat
  \centering
  \begin{subfigure}{\textwidth}
    \centering
    \includegraphics[width=0.88\textwidth,height=0.27\textheight,keepaspectratio]{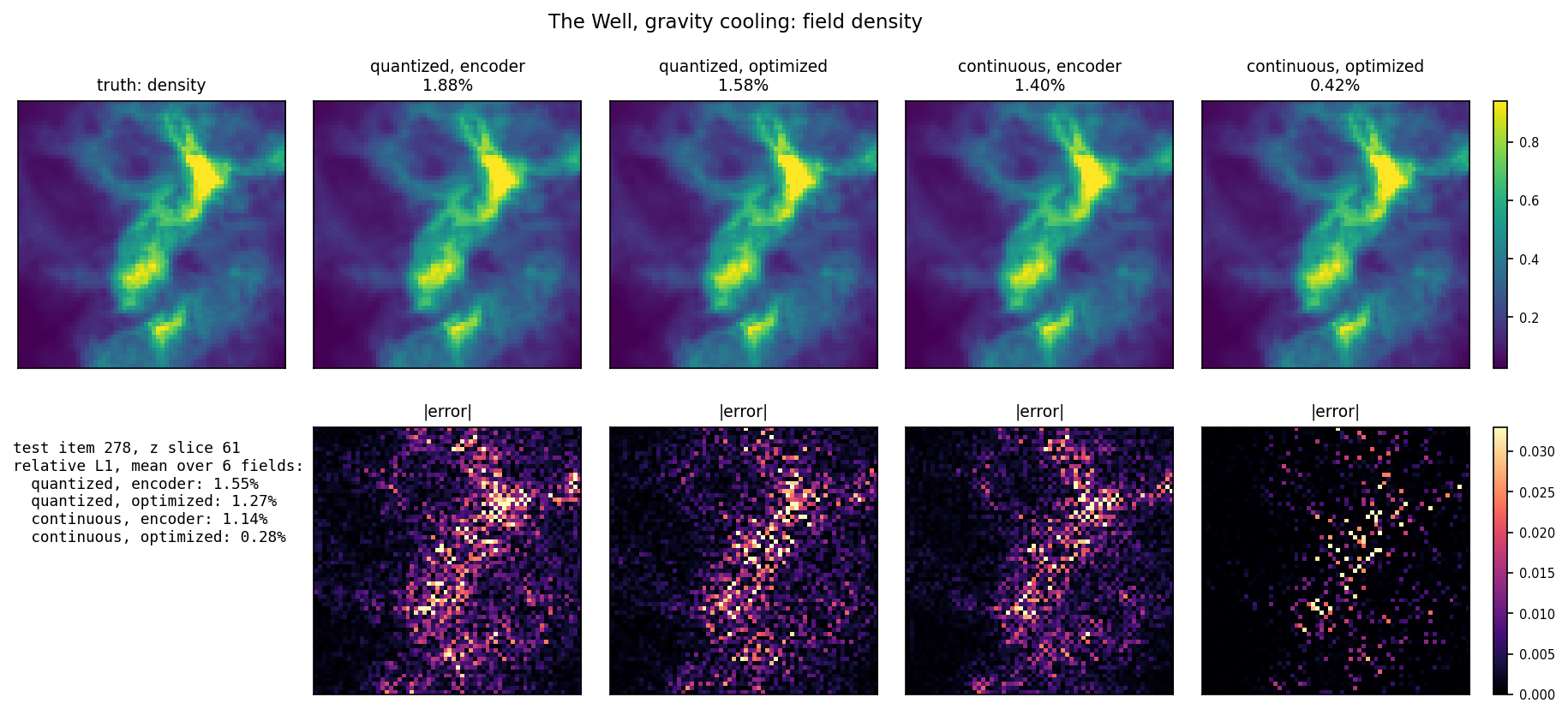}
    \caption{The Well, gravity cooling, test item 278, field \texttt{density}}
    \label{fig:ls-grid3d-well_tgc64}
  \end{subfigure}
  \par\medskip
  \begin{subfigure}{\textwidth}
    \centering
    \includegraphics[width=0.88\textwidth,height=0.27\textheight,keepaspectratio]{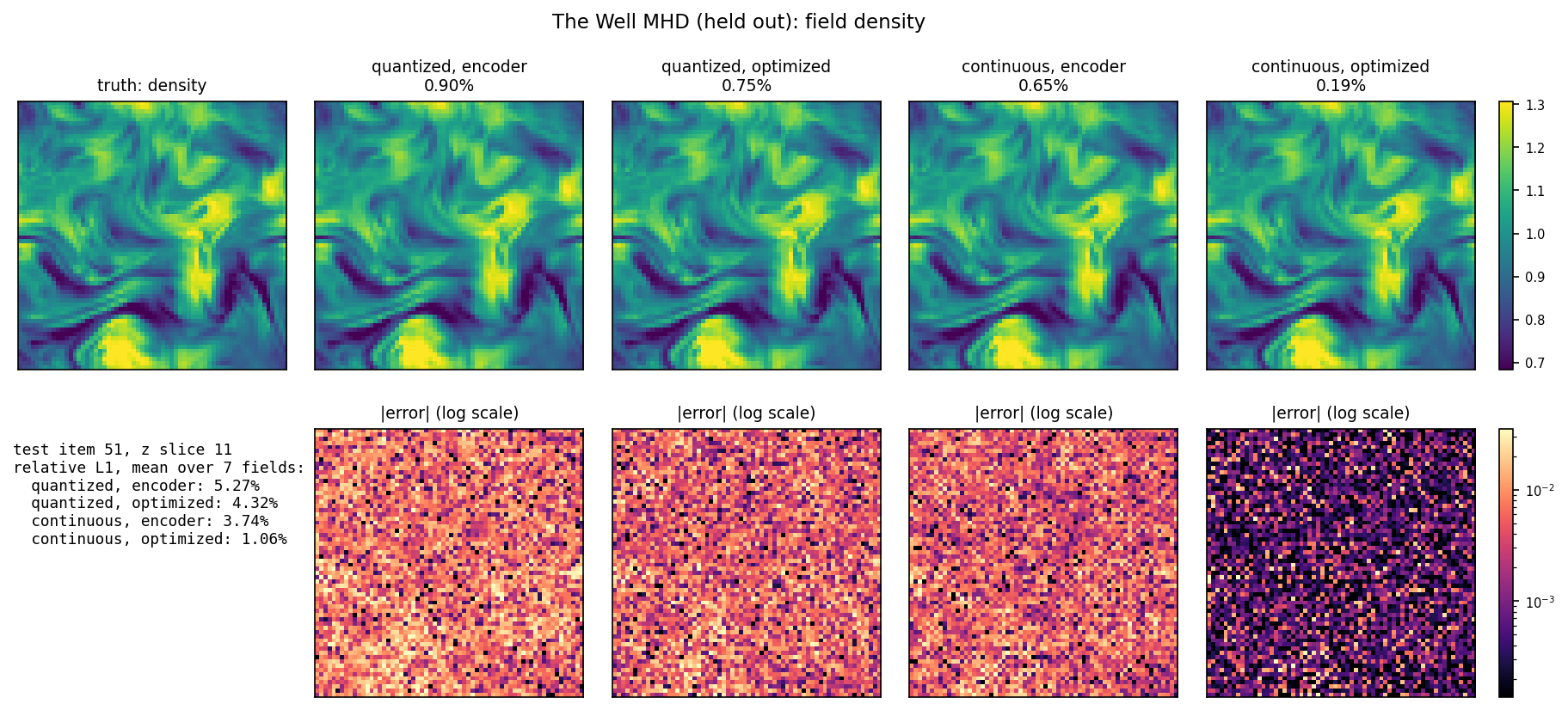}
    \caption{The Well MHD (held out), test item 51, field \texttt{density}}
    \label{fig:ls-grid3d-well_mhd64}
  \end{subfigure}
  \caption[]{3D grids (continued).}
\end{figure}

\begin{figure}[p]
  \centering
  \begin{subfigure}{\textwidth}
    \centering
    \includegraphics[width=0.88\textwidth,height=0.27\textheight,keepaspectratio]{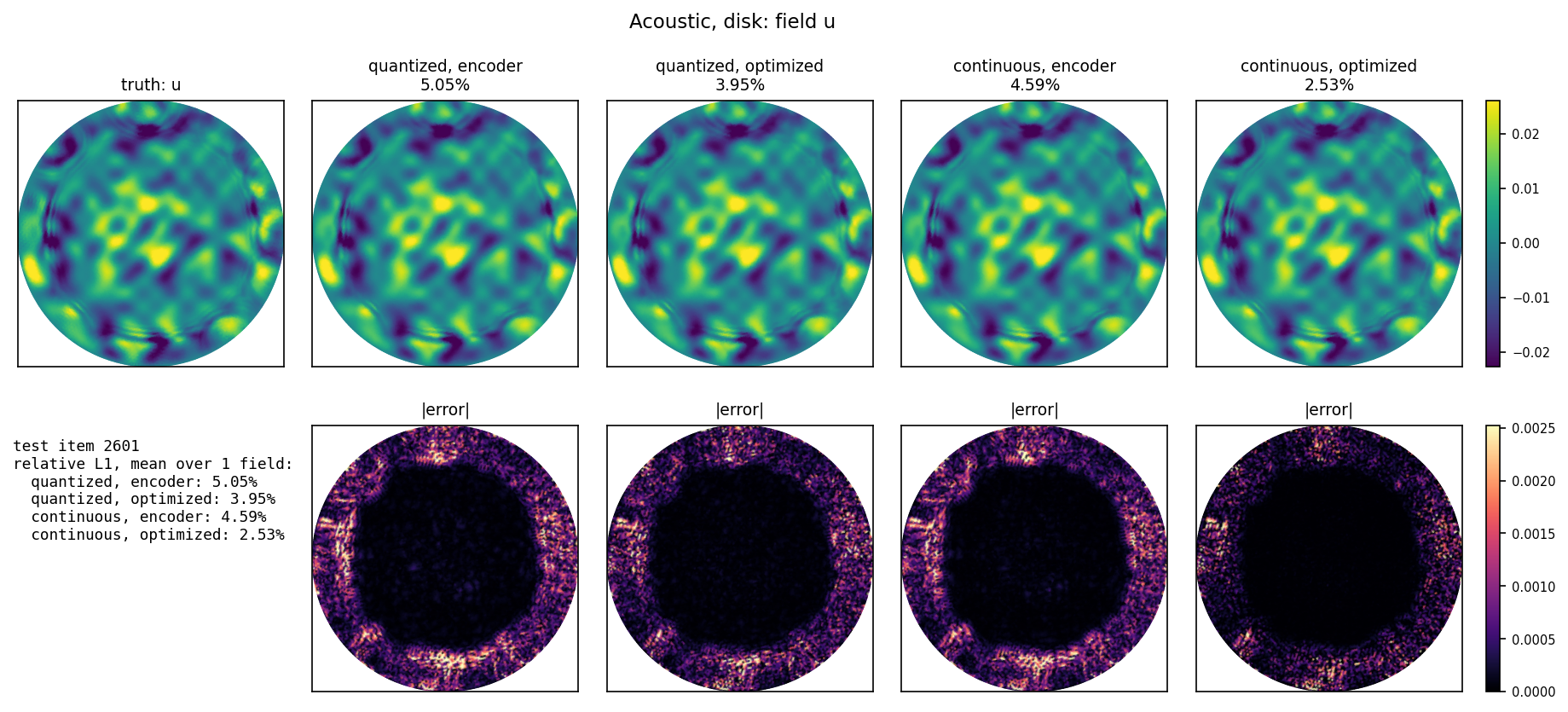}
    \caption{Acoustic, disk, test item 2601, field \texttt{u}}
    \label{fig:ls-mesh2d-awa2d_csin}
  \end{subfigure}
  \par\medskip
  \begin{subfigure}{\textwidth}
    \centering
    \includegraphics[width=0.88\textwidth,height=0.27\textheight,keepaspectratio]{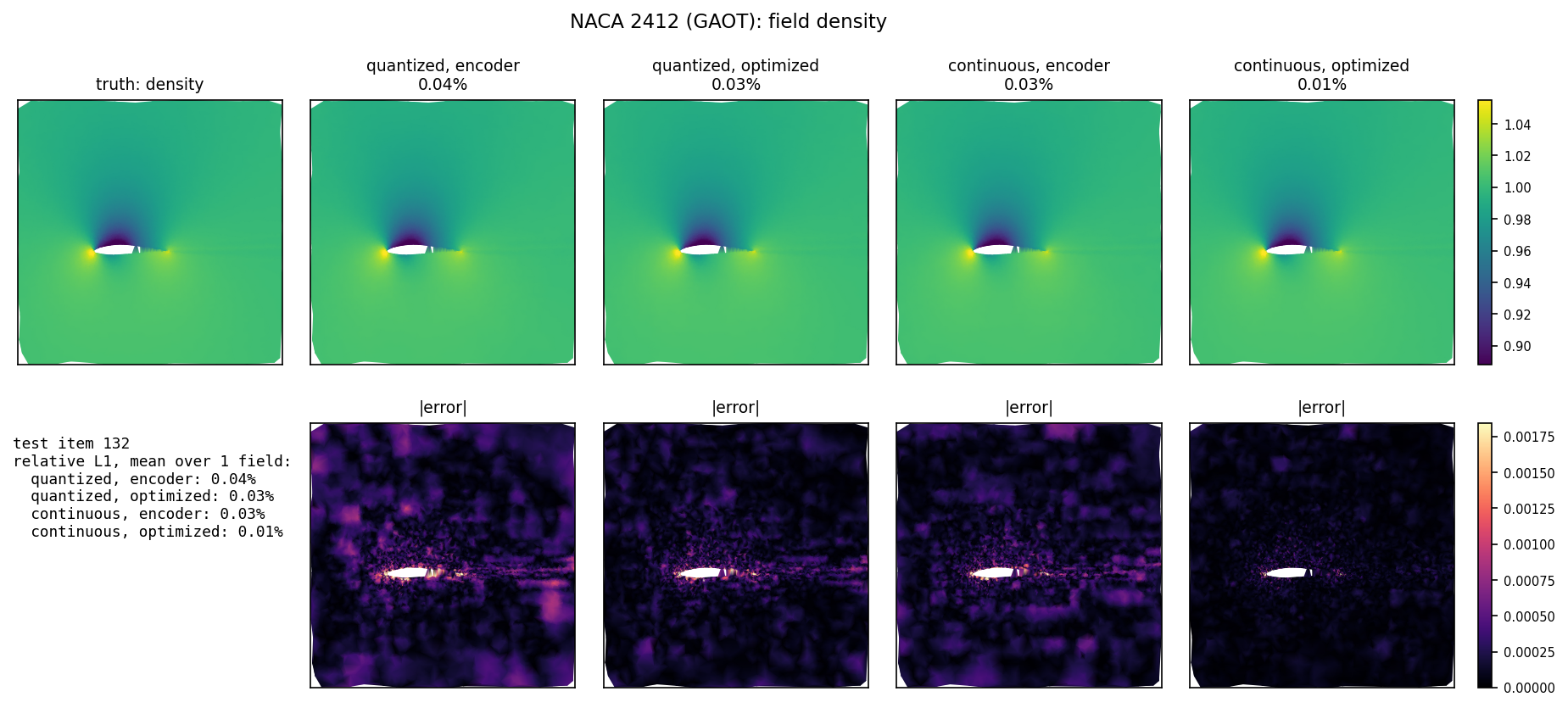}
    \caption{NACA 2412 (GAOT), test item 132, field \texttt{density}}
    \label{fig:ls-mesh2d-gaot_naca2412}
  \end{subfigure}
  \par\medskip
  \begin{subfigure}{\textwidth}
    \centering
    \includegraphics[width=0.88\textwidth,height=0.27\textheight,keepaspectratio]{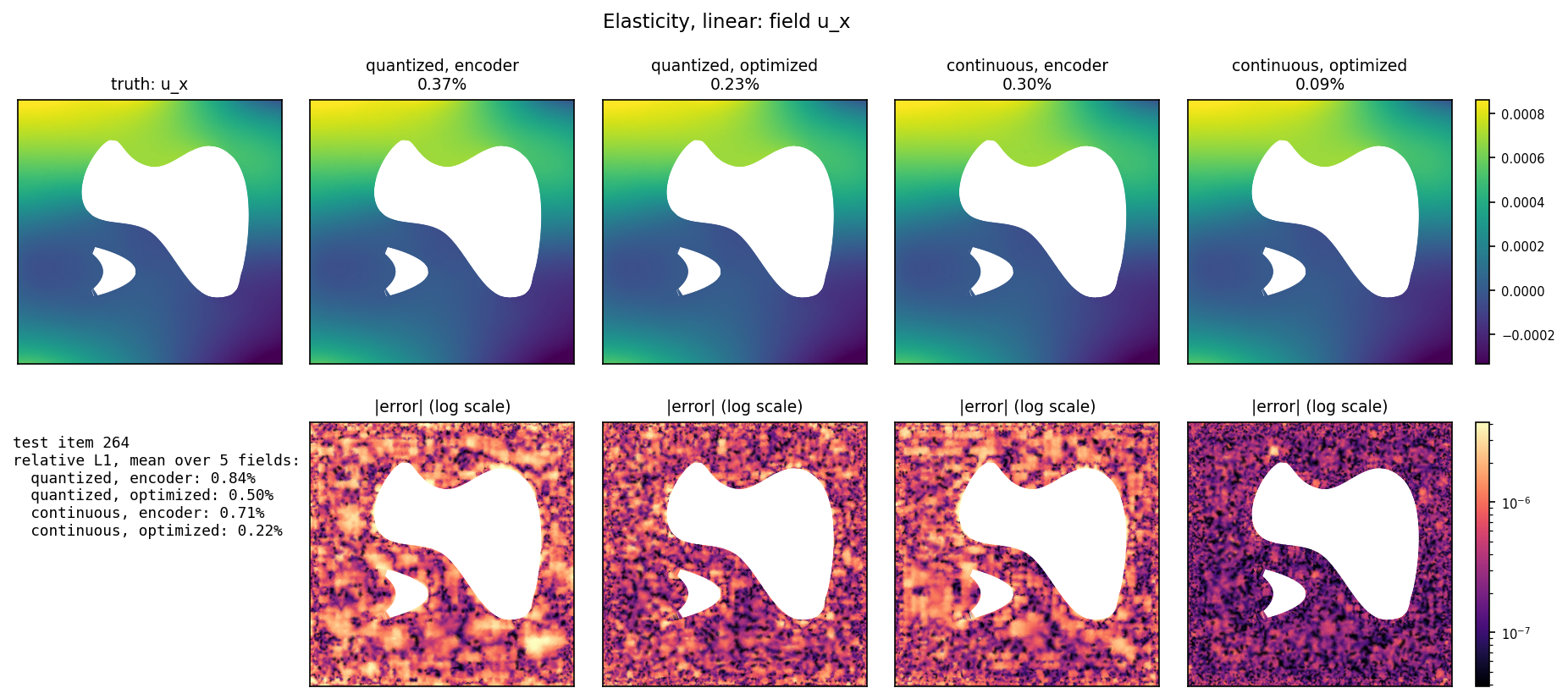}
    \caption{Elasticity, linear, test item 264, field \texttt{u\_x}}
    \label{fig:ls-mesh2d-olbc_sqh_linear}
  \end{subfigure}
  \caption{2D meshes and point clouds: one test item per dataset, reconstructed by Ariadne from the four latents of \cref{app:latent-settings}, showing the points, triangulated for display. Continued on the next page.}
  \label{fig:ls-mesh2d}
\end{figure}

\begin{figure}[p]
  \ContinuedFloat
  \centering
  \begin{subfigure}{\textwidth}
    \centering
    \includegraphics[width=0.88\textwidth,height=0.27\textheight,keepaspectratio]{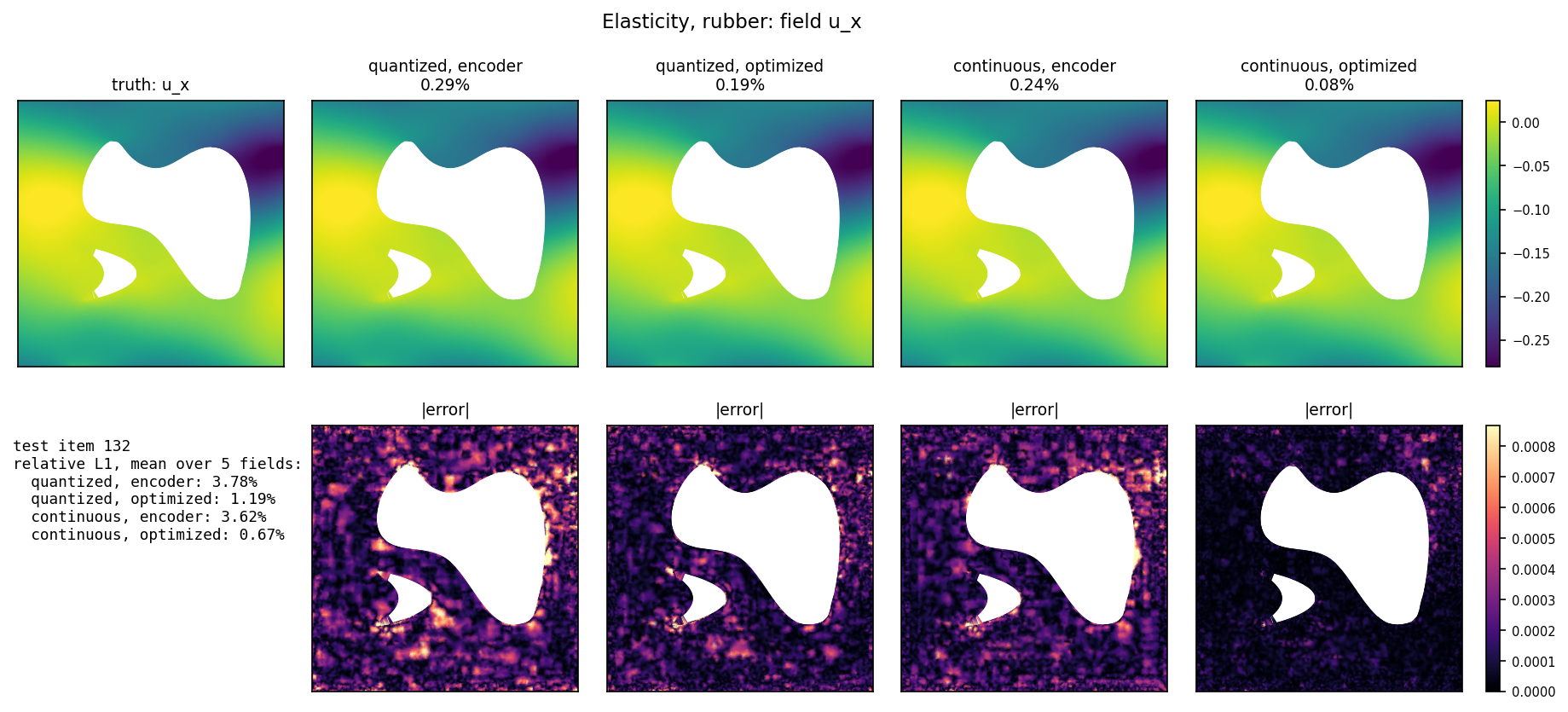}
    \caption{Elasticity, rubber, test item 132, field \texttt{u\_x}}
    \label{fig:ls-mesh2d-olbc_sqh_rubber}
  \end{subfigure}
  \par\medskip
  \begin{subfigure}{\textwidth}
    \centering
    \includegraphics[width=0.88\textwidth,height=0.27\textheight,keepaspectratio]{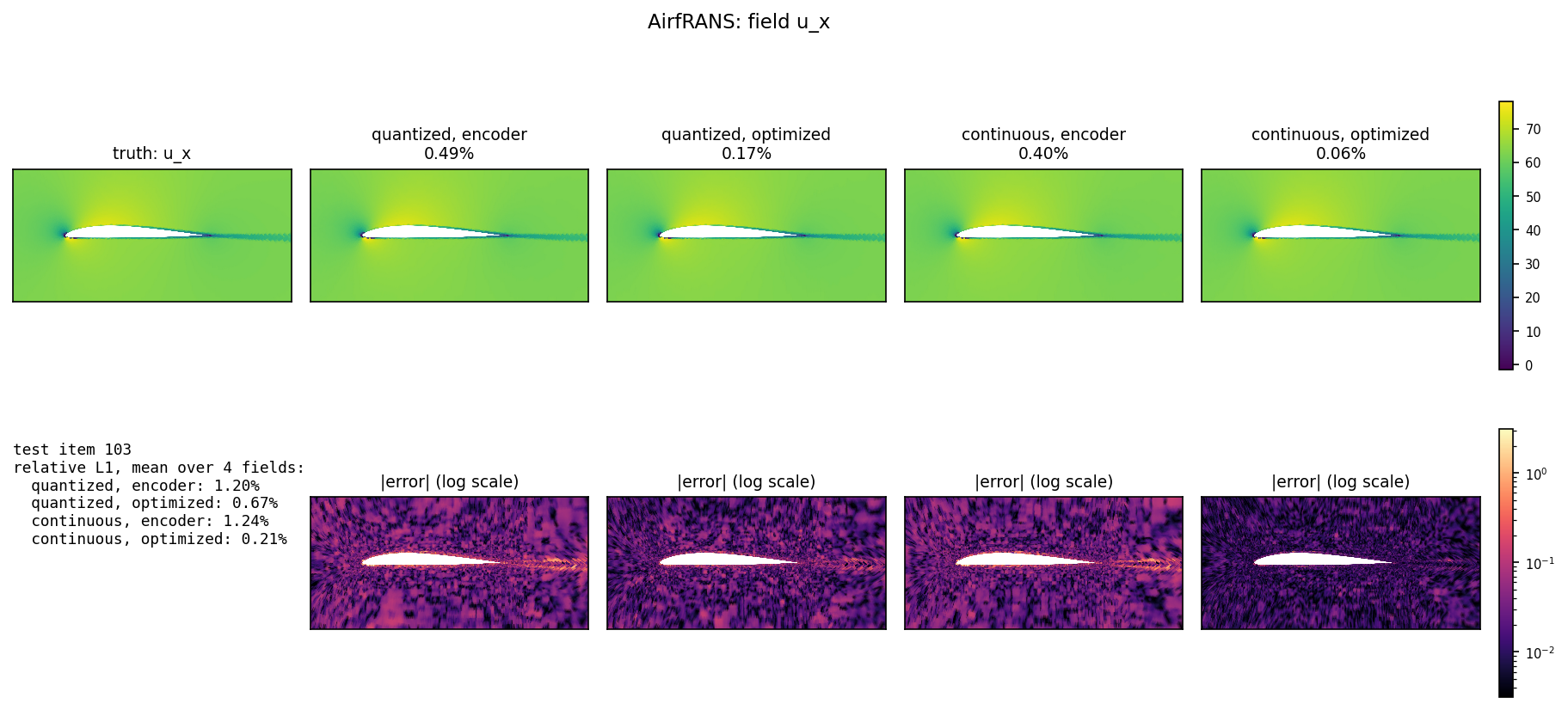}
    \caption{AirfRANS, test item 103, field \texttt{u\_x}}
    \label{fig:ls-mesh2d-airfrans}
  \end{subfigure}
  \par\medskip
  \begin{subfigure}{\textwidth}
    \centering
    \includegraphics[width=0.88\textwidth,height=0.27\textheight,keepaspectratio]{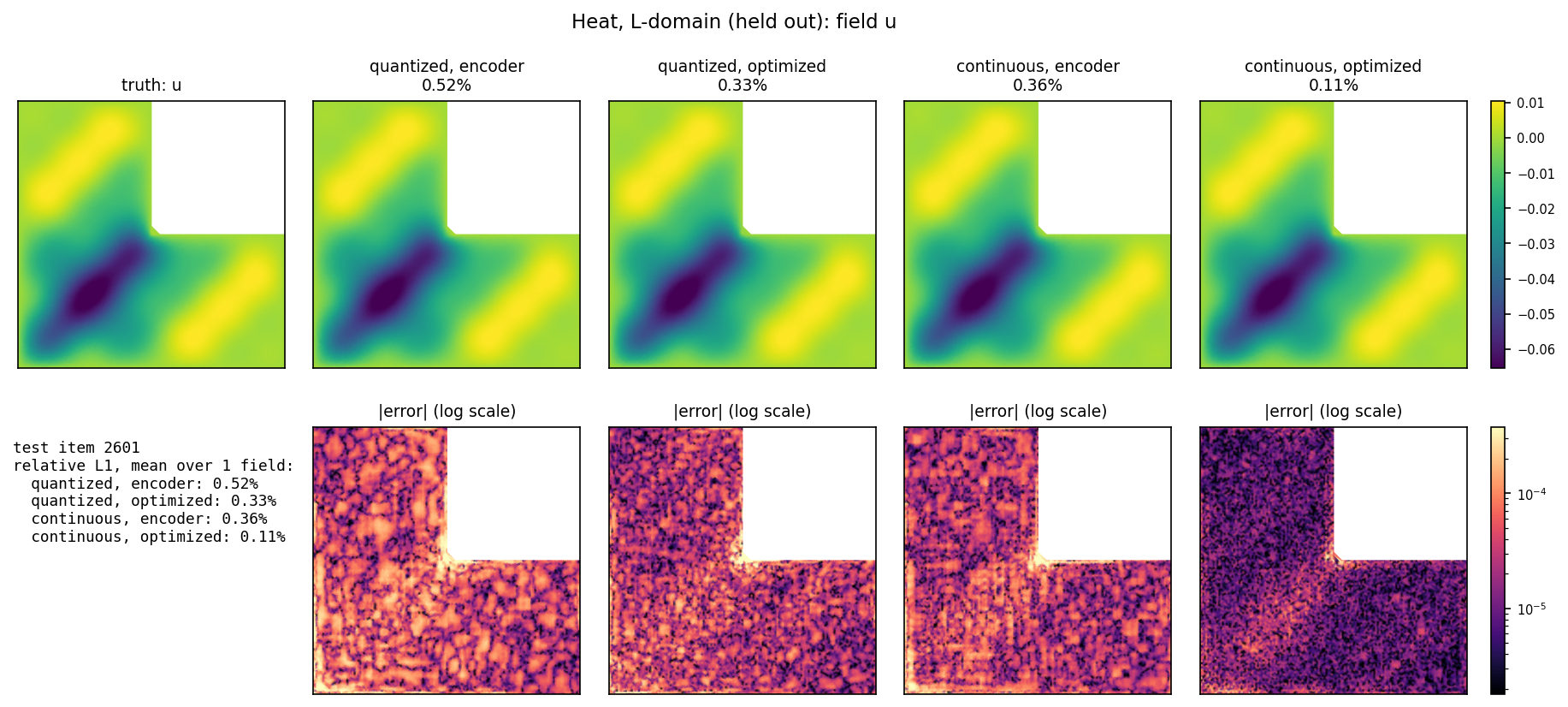}
    \caption{Heat, L-domain (held out), test item 2601, field \texttt{u}}
    \label{fig:ls-mesh2d-hea2d_lsin}
  \end{subfigure}
  \caption[]{2D meshes and point clouds (continued).}
\end{figure}

\begin{figure}[p]
  \centering
  \begin{subfigure}{\textwidth}
    \centering
    \includegraphics[width=0.88\textwidth,height=0.27\textheight,keepaspectratio]{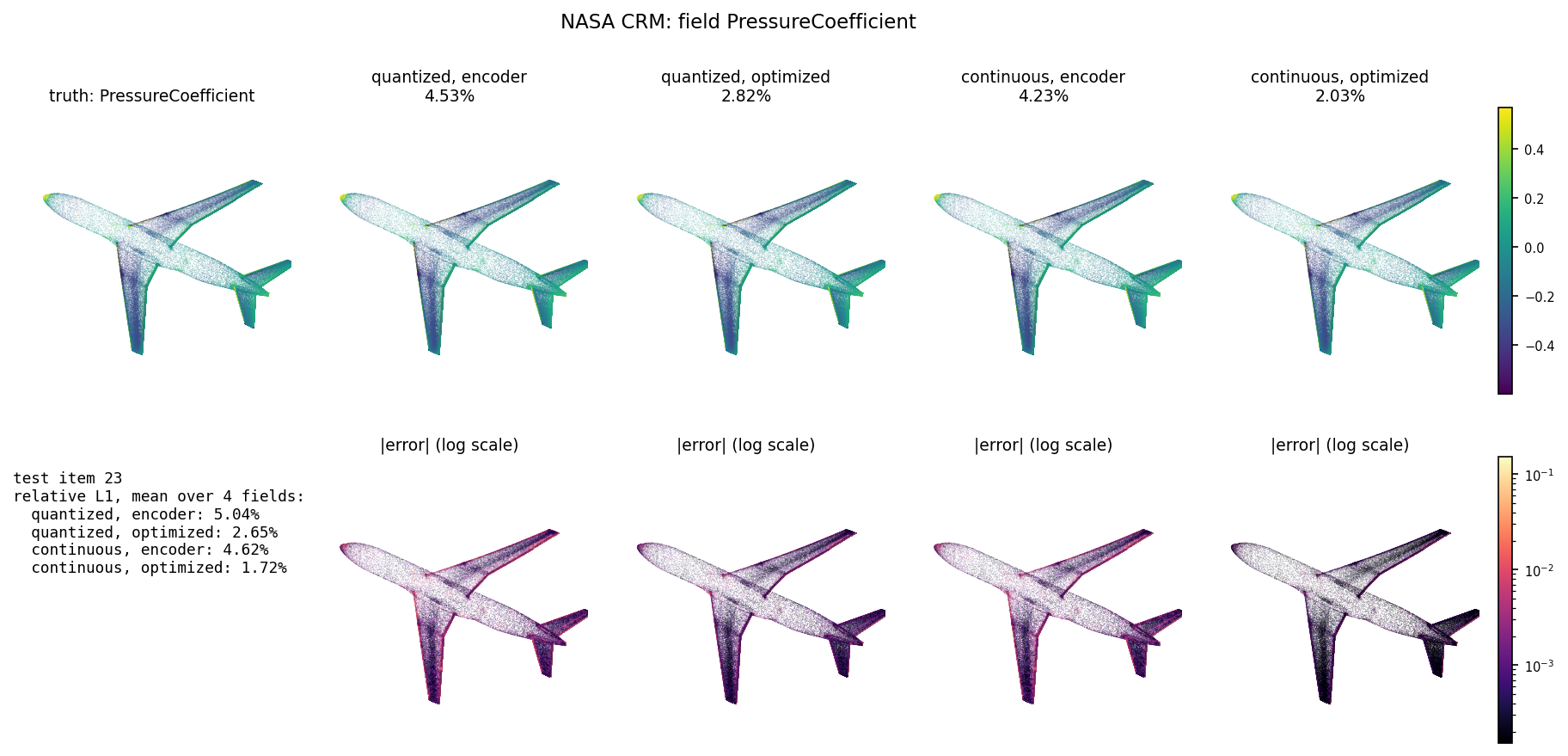}
    \caption{NASA CRM, test item 23, field \texttt{PressureCoefficient}}
    \label{fig:ls-surface3d-nasa_crm}
  \end{subfigure}
  \par\medskip
  \begin{subfigure}{\textwidth}
    \centering
    \includegraphics[width=0.88\textwidth,height=0.27\textheight,keepaspectratio]{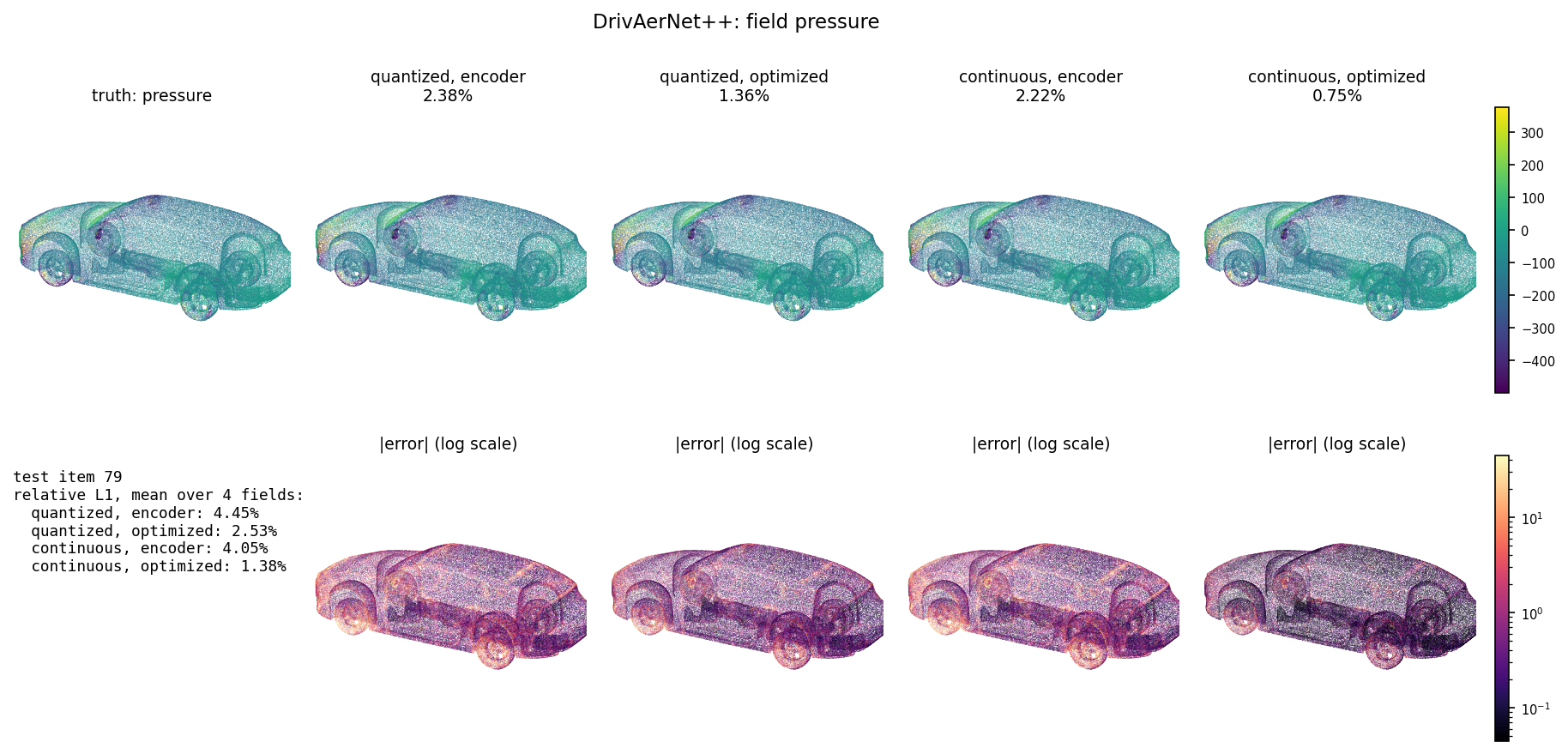}
    \caption{DrivAerNet++, test item 79, field \texttt{pressure}}
    \label{fig:ls-surface3d-drivaernet}
  \end{subfigure}
  \par\medskip
  \begin{subfigure}{\textwidth}
    \centering
    \includegraphics[width=0.88\textwidth,height=0.27\textheight,keepaspectratio]{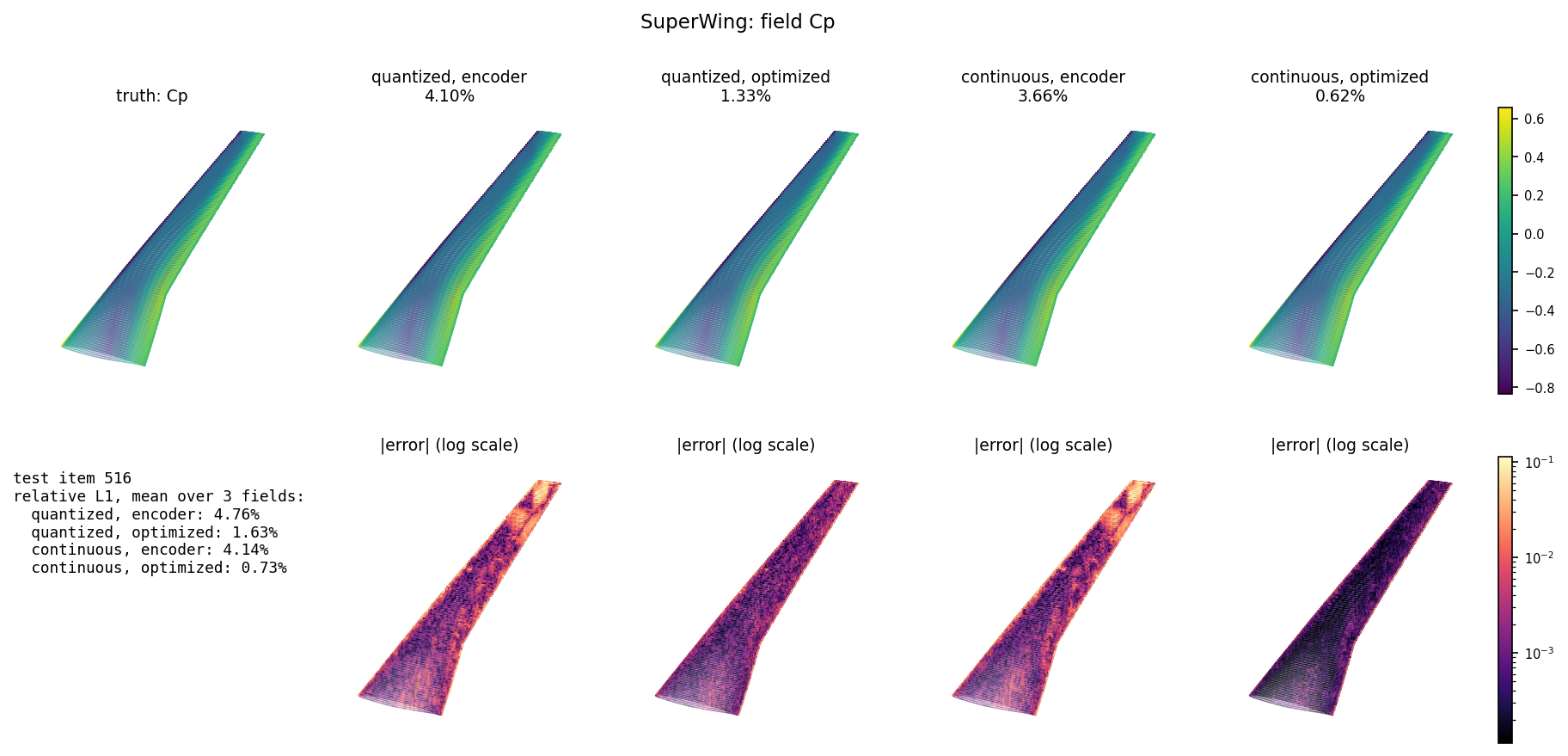}
    \caption{SuperWing, test item 516, field \texttt{Cp}}
    \label{fig:ls-surface3d-superwing}
  \end{subfigure}
  \caption{3D surfaces: one test item per dataset, reconstructed by Ariadne from the four latents of \cref{app:latent-settings}, showing a 3D view of the surface points. Continued on the next page.}
  \label{fig:ls-surface3d}
\end{figure}

\begin{figure}[p]
  \ContinuedFloat
  \centering
  \begin{subfigure}{\textwidth}
    \centering
    \includegraphics[width=0.88\textwidth,height=0.27\textheight,keepaspectratio]{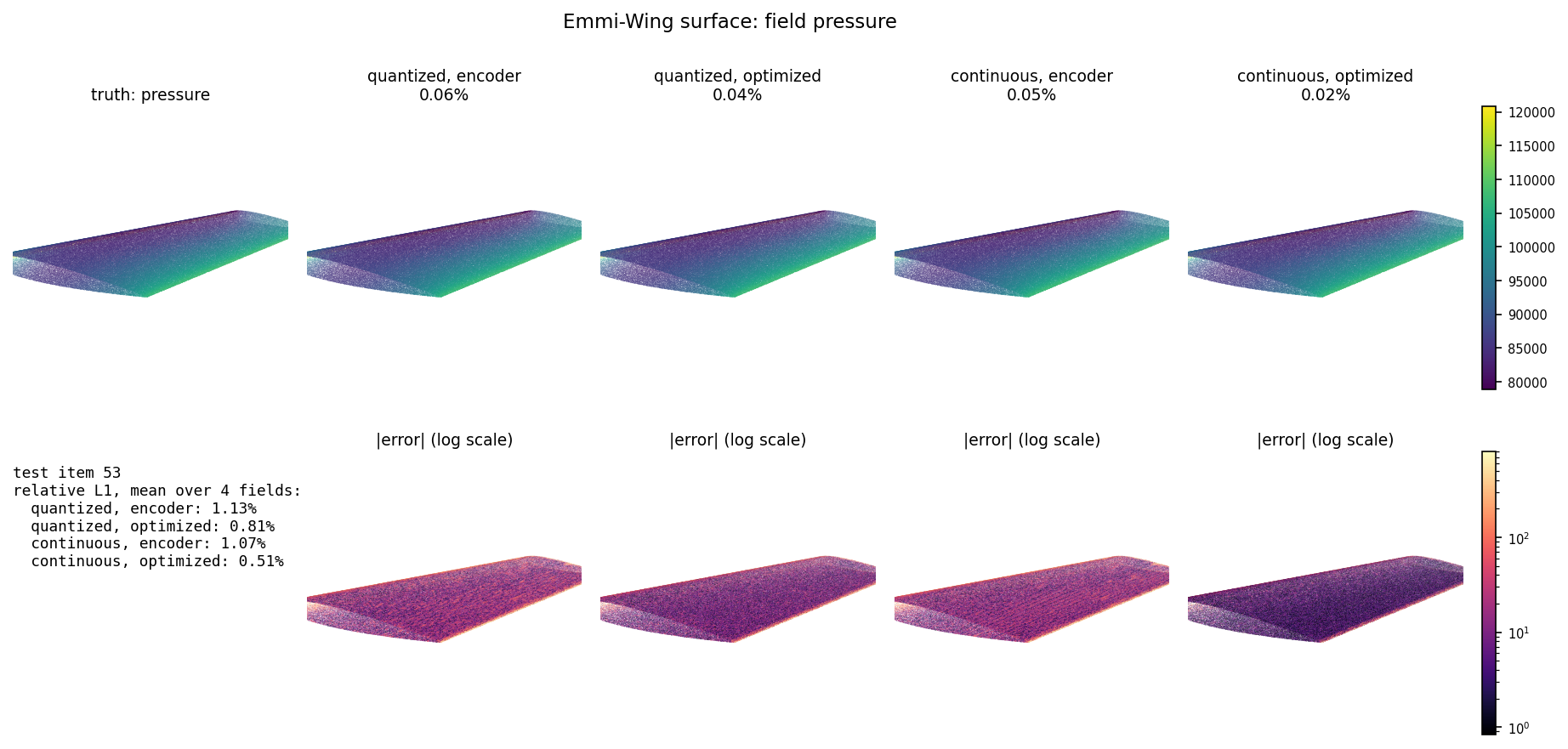}
    \caption{Emmi-Wing surface, test item 53, field \texttt{pressure}}
    \label{fig:ls-surface3d-emmi_wing_surf}
  \end{subfigure}
  \par\medskip
  \begin{subfigure}{\textwidth}
    \centering
    \includegraphics[width=0.88\textwidth,height=0.27\textheight,keepaspectratio]{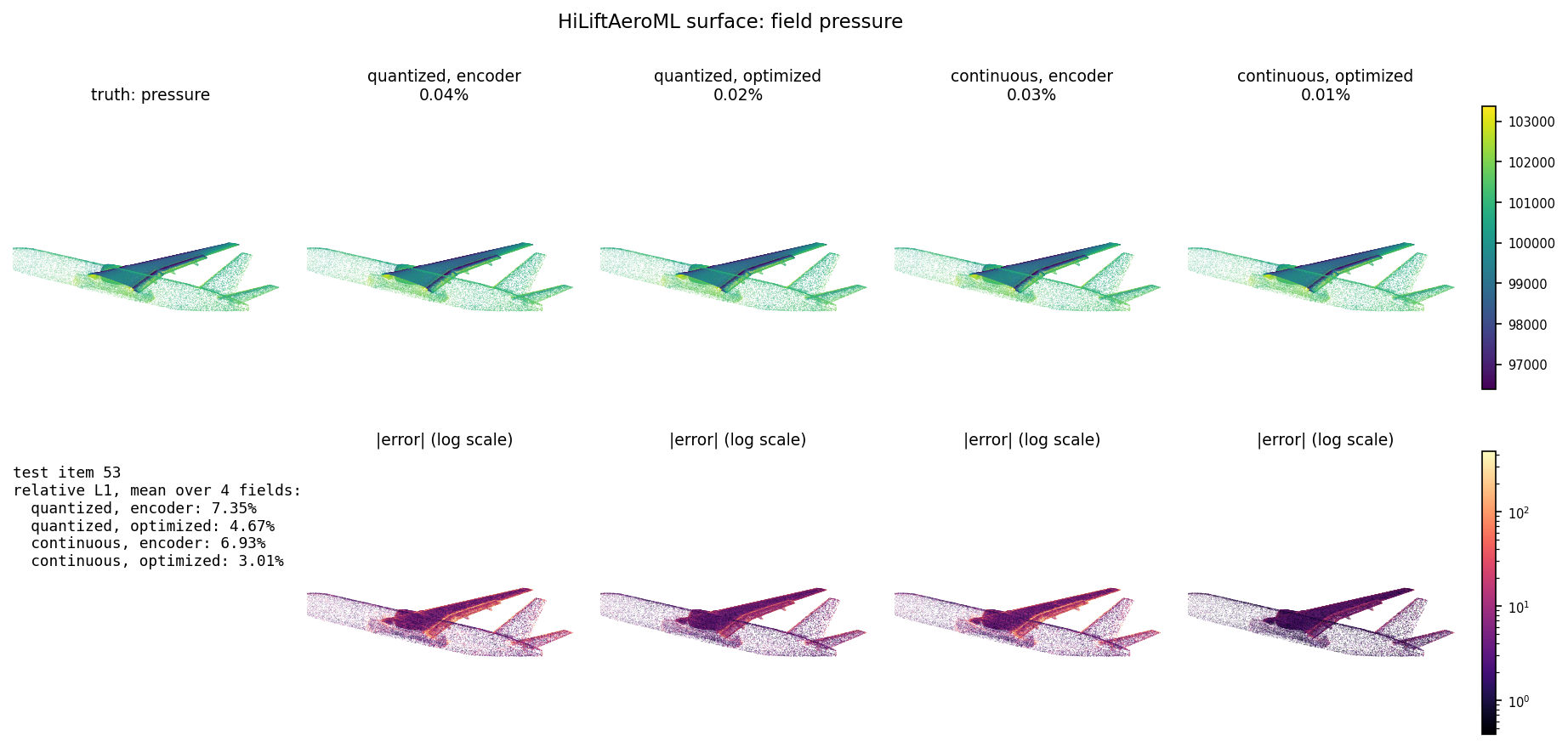}
    \caption{HiLiftAeroML surface, test item 53, field \texttt{pressure}}
    \label{fig:ls-surface3d-hiliftaeroml_surf}
  \end{subfigure}
  \par\medskip
  \begin{subfigure}{\textwidth}
    \centering
    \includegraphics[width=0.88\textwidth,height=0.27\textheight,keepaspectratio]{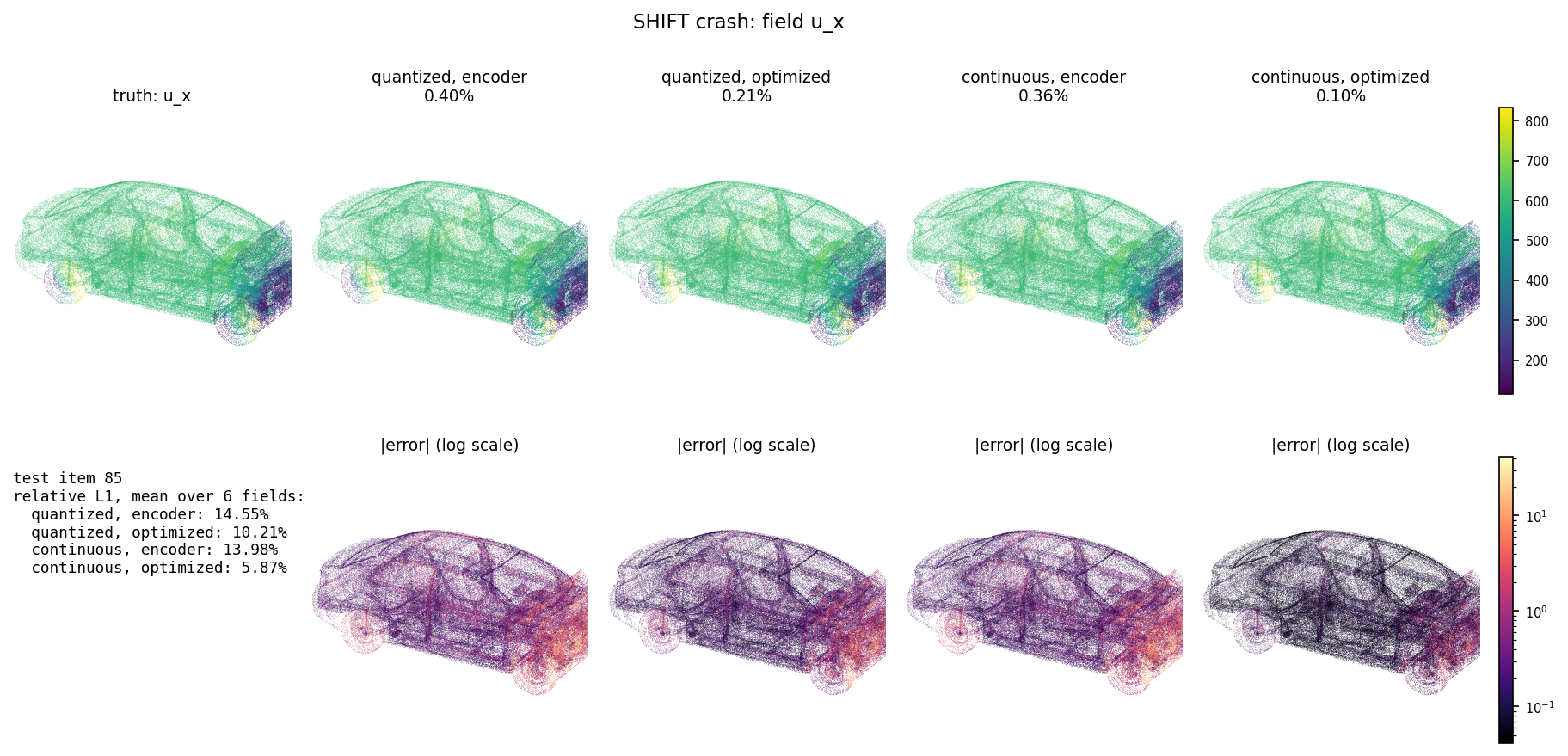}
    \caption{SHIFT crash, test item 85, field \texttt{u\_x}}
    \label{fig:ls-surface3d-shift_crash}
  \end{subfigure}
  \caption[]{3D surfaces (continued).}
\end{figure}

\begin{figure}[p]
  \ContinuedFloat
  \centering
  \begin{subfigure}{\textwidth}
    \centering
    \includegraphics[width=0.88\textwidth,height=0.27\textheight,keepaspectratio]{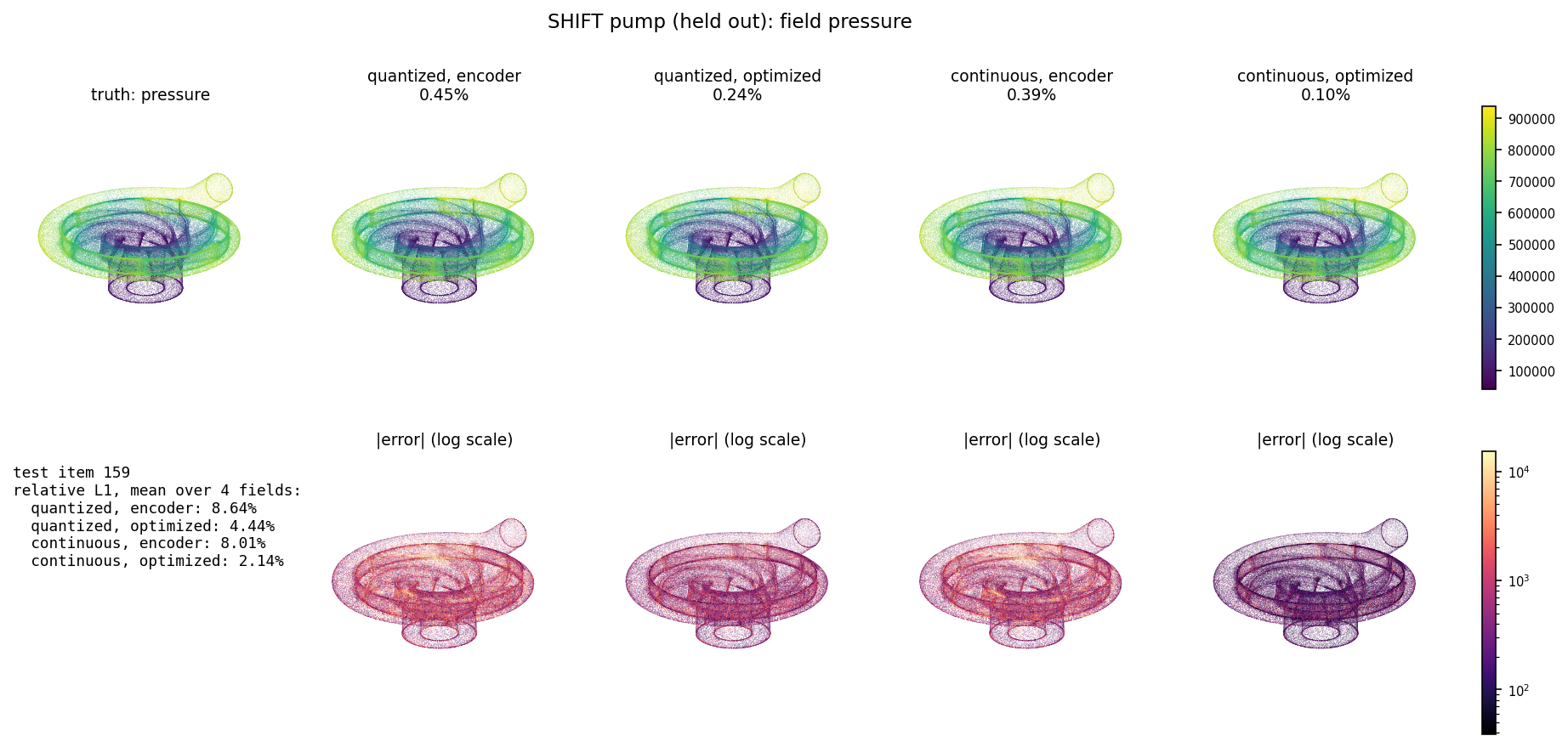}
    \caption{SHIFT pump (held out), test item 159, field \texttt{pressure}}
    \label{fig:ls-surface3d-shift_pump}
  \end{subfigure}
  \par\medskip
  \begin{subfigure}{\textwidth}
    \centering
    \includegraphics[width=0.88\textwidth,height=0.27\textheight,keepaspectratio]{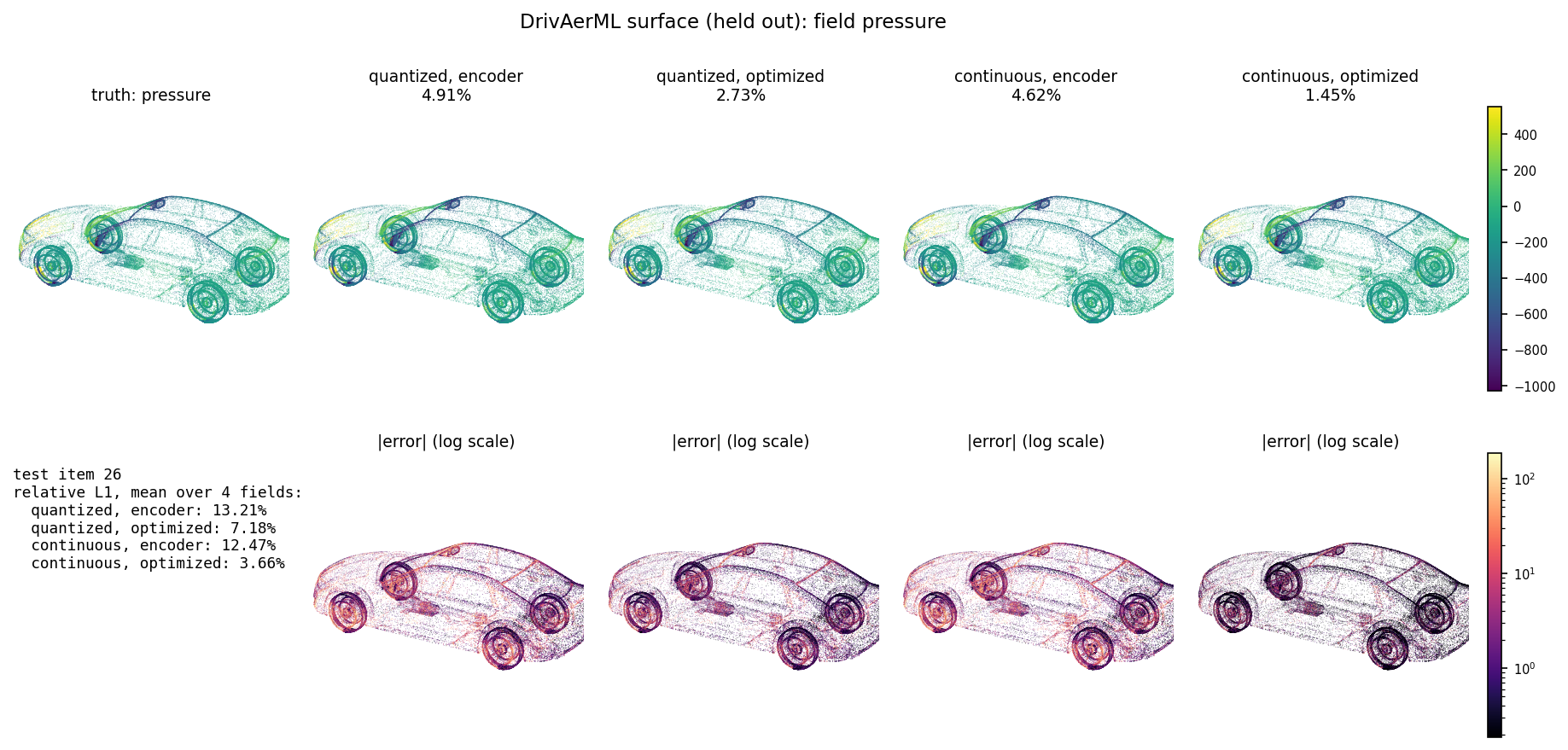}
    \caption{DrivAerML surface (held out), test item 26, field \texttt{pressure}}
    \label{fig:ls-surface3d-drivaerml_surf}
  \end{subfigure}
  \caption[]{3D surfaces (continued).}
\end{figure}

\begin{figure}[p]
  \centering
  \begin{subfigure}{\textwidth}
    \centering
    \includegraphics[width=0.88\textwidth,height=0.27\textheight,keepaspectratio]{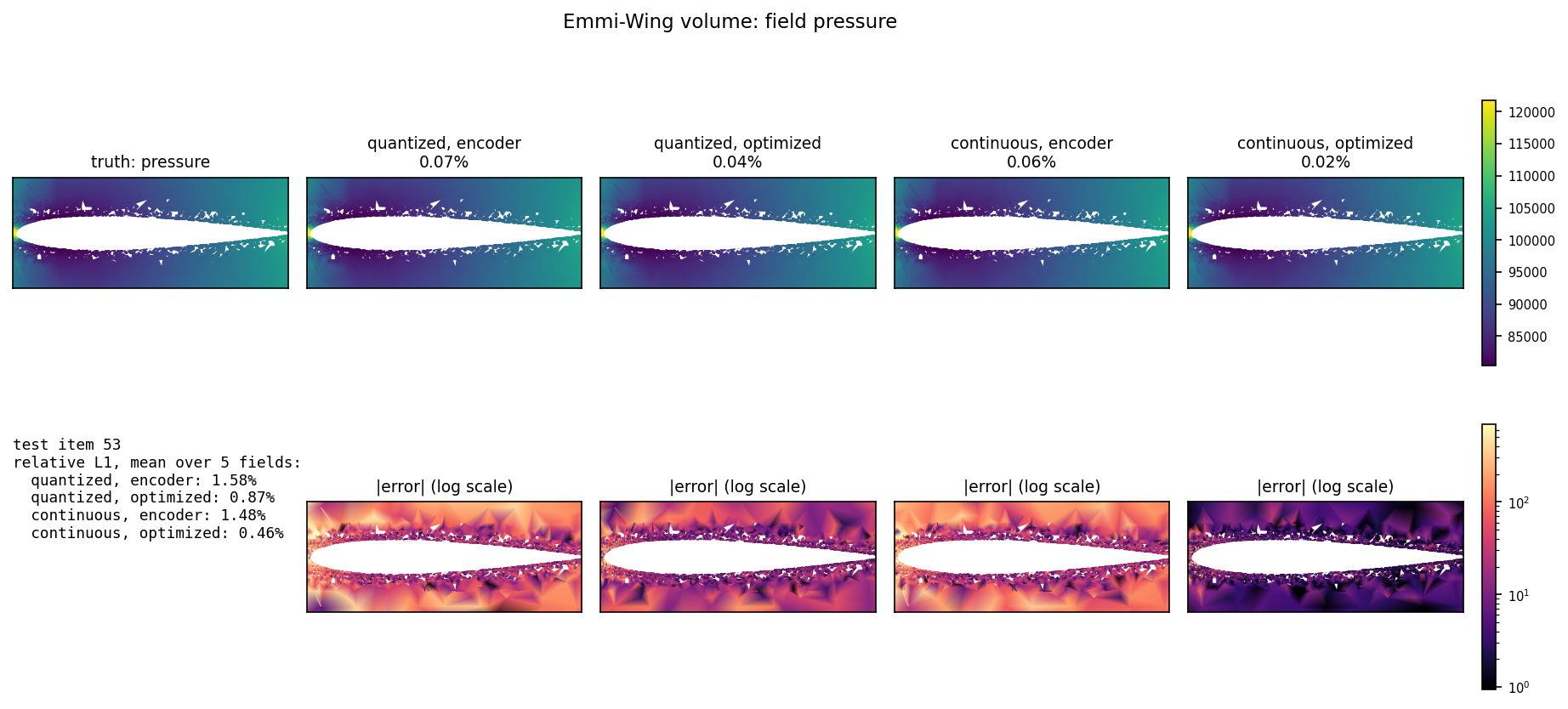}
    \caption{Emmi-Wing volume, test item 53, field \texttt{pressure}}
    \label{fig:ls-volume3d-emmi_wing_vol}
  \end{subfigure}
  \par\medskip
  \begin{subfigure}{\textwidth}
    \centering
    \includegraphics[width=0.88\textwidth,height=0.27\textheight,keepaspectratio]{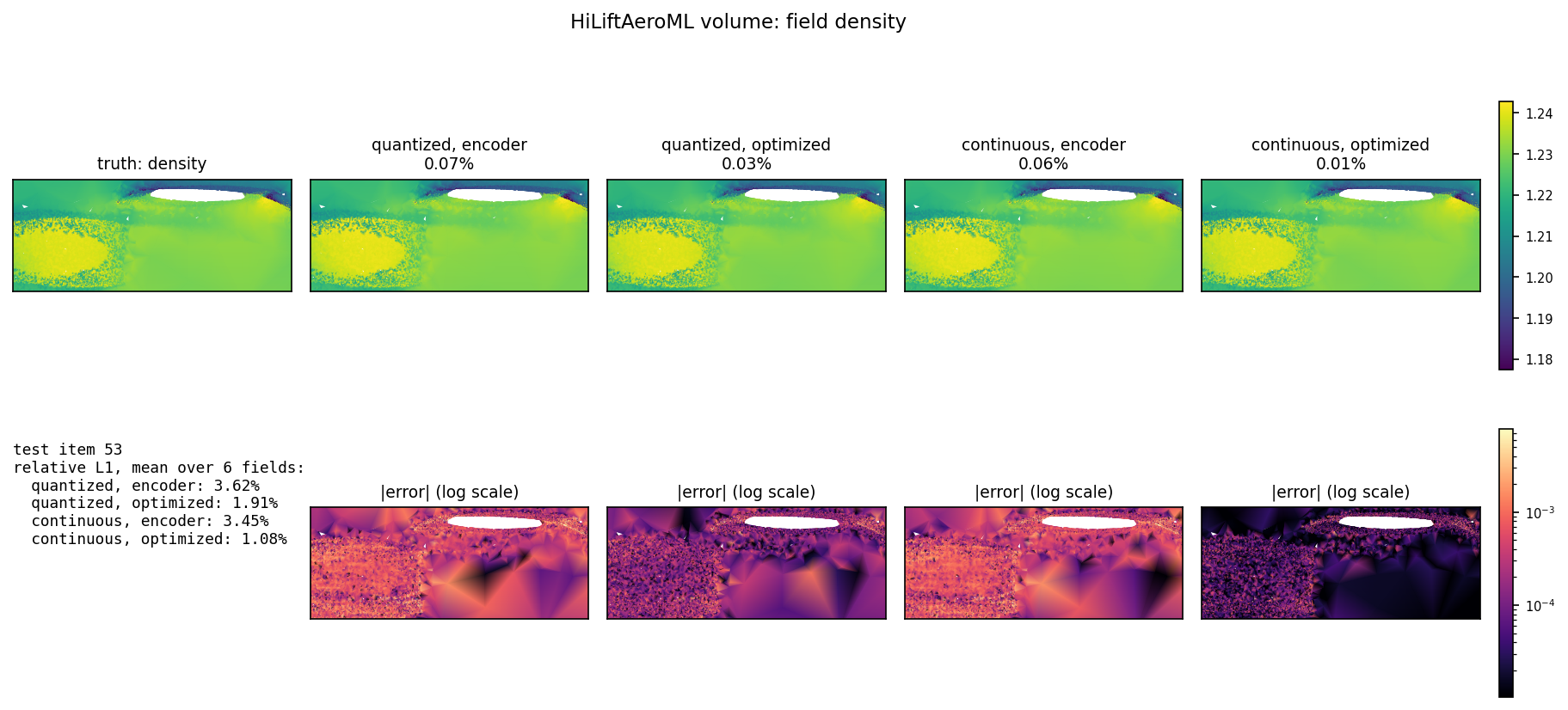}
    \caption{HiLiftAeroML volume, test item 53, field \texttt{density}}
    \label{fig:ls-volume3d-hiliftaeroml_vol}
  \end{subfigure}
  \par\medskip
  \begin{subfigure}{\textwidth}
    \centering
    \includegraphics[width=0.88\textwidth,height=0.27\textheight,keepaspectratio]{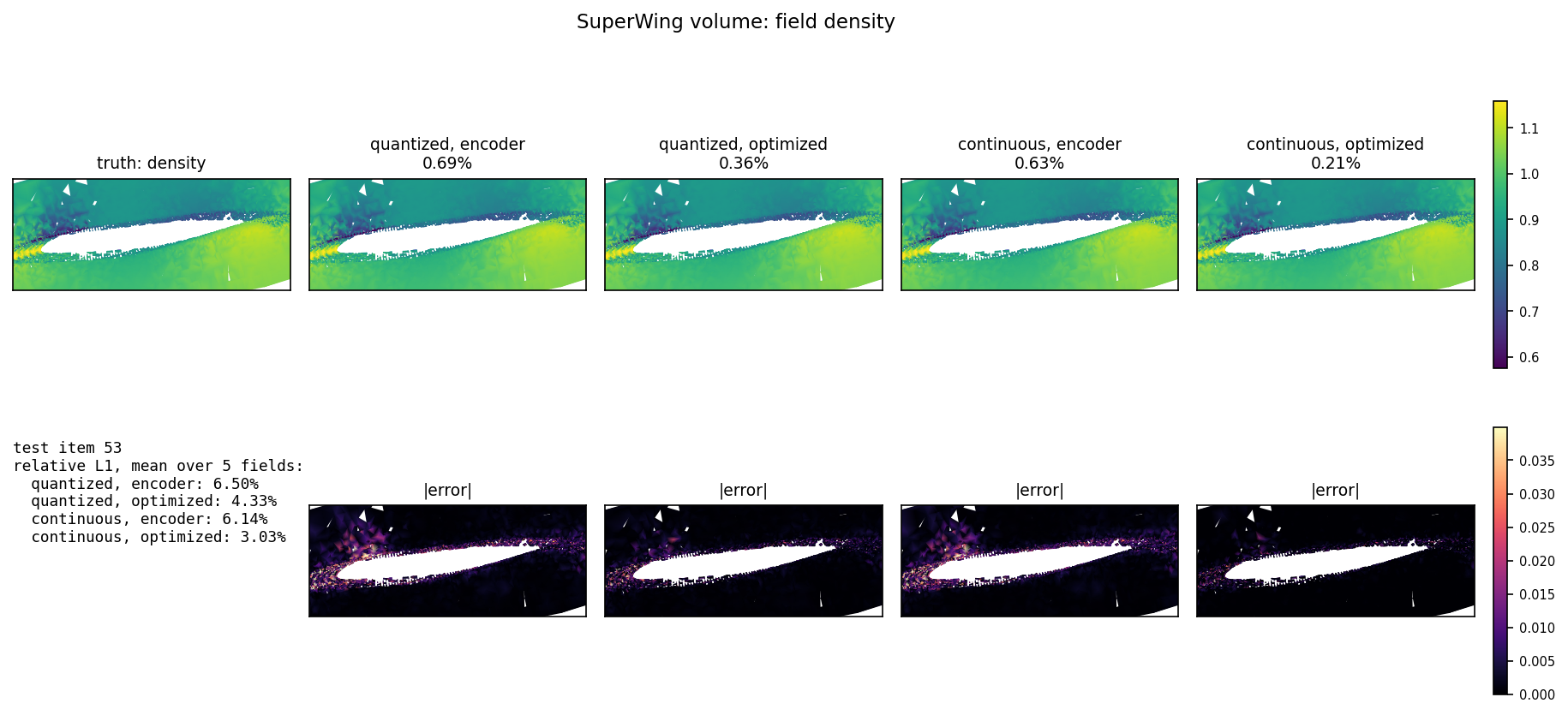}
    \caption{SuperWing volume, test item 53, field \texttt{density}}
    \label{fig:ls-volume3d-superwing_vol}
  \end{subfigure}
  \caption{3D volume point clouds: one test item per dataset, reconstructed by Ariadne from the four latents of \cref{app:latent-settings}, showing a slab of points around the mid plane, triangulated for display. Continued on the next page.}
  \label{fig:ls-volume3d}
\end{figure}

\begin{figure}[p]
  \ContinuedFloat
  \centering
  \begin{subfigure}{\textwidth}
    \centering
    \includegraphics[width=0.88\textwidth,height=0.27\textheight,keepaspectratio]{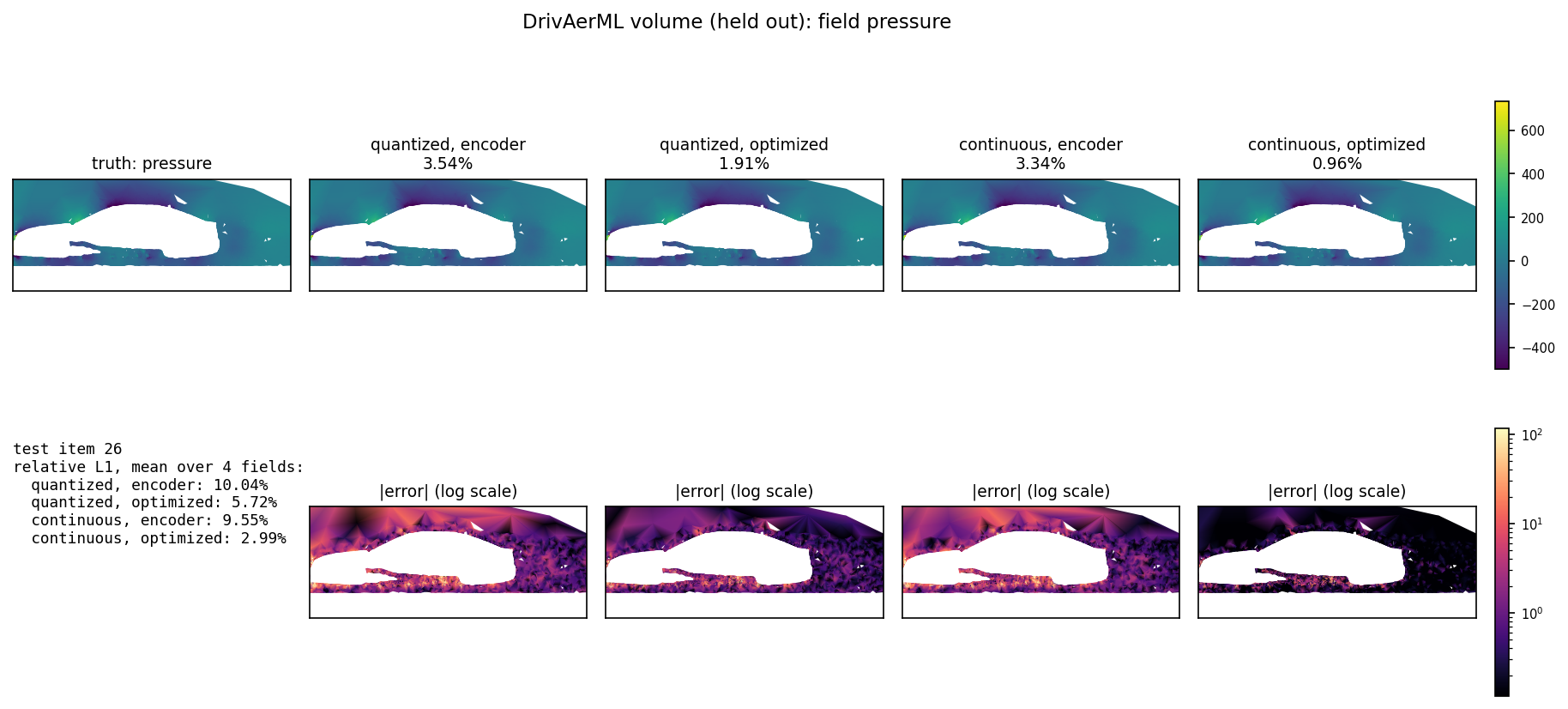}
    \caption{DrivAerML volume (held out), test item 26, field \texttt{pressure}}
    \label{fig:ls-volume3d-drivaerml_vol}
  \end{subfigure}
  \caption[]{3D volume point clouds (continued).}
\end{figure}

\begin{figure}[p]
  \centering
  \begin{subfigure}{\textwidth}
    \centering
    \includegraphics[width=0.95\textwidth,height=0.19\textheight,keepaspectratio]{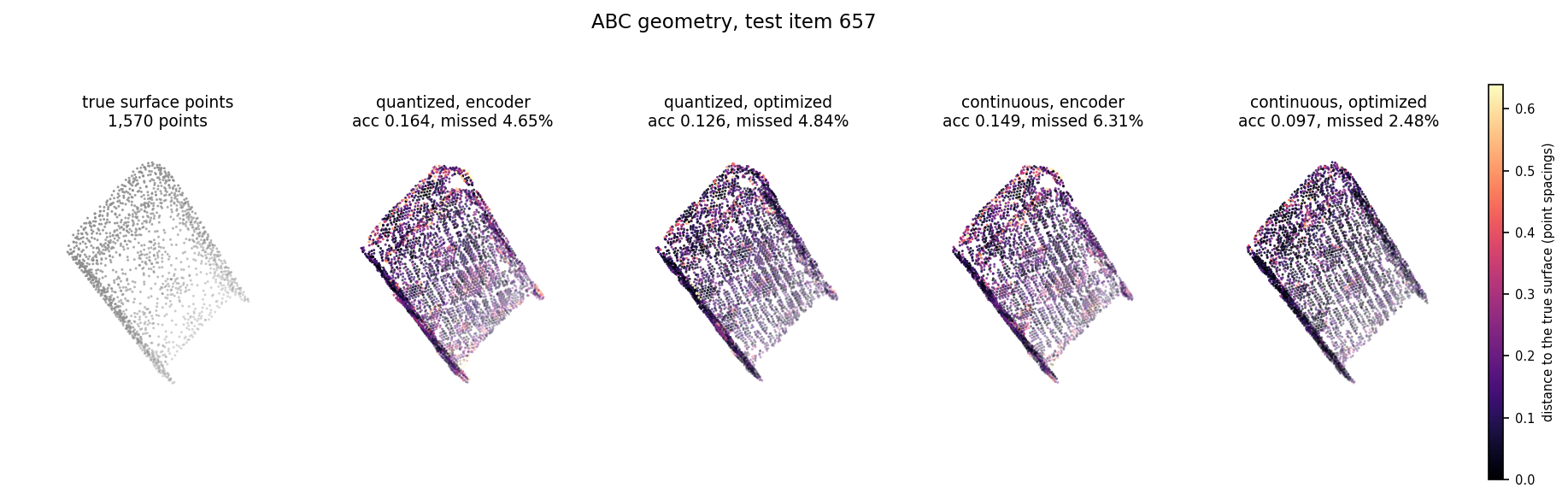}
    \caption{ABC, test item 657}
    \label{fig:ls-geometry-abc}
  \end{subfigure}
  \par\medskip
  \begin{subfigure}{\textwidth}
    \centering
    \includegraphics[width=0.95\textwidth,height=0.19\textheight,keepaspectratio]{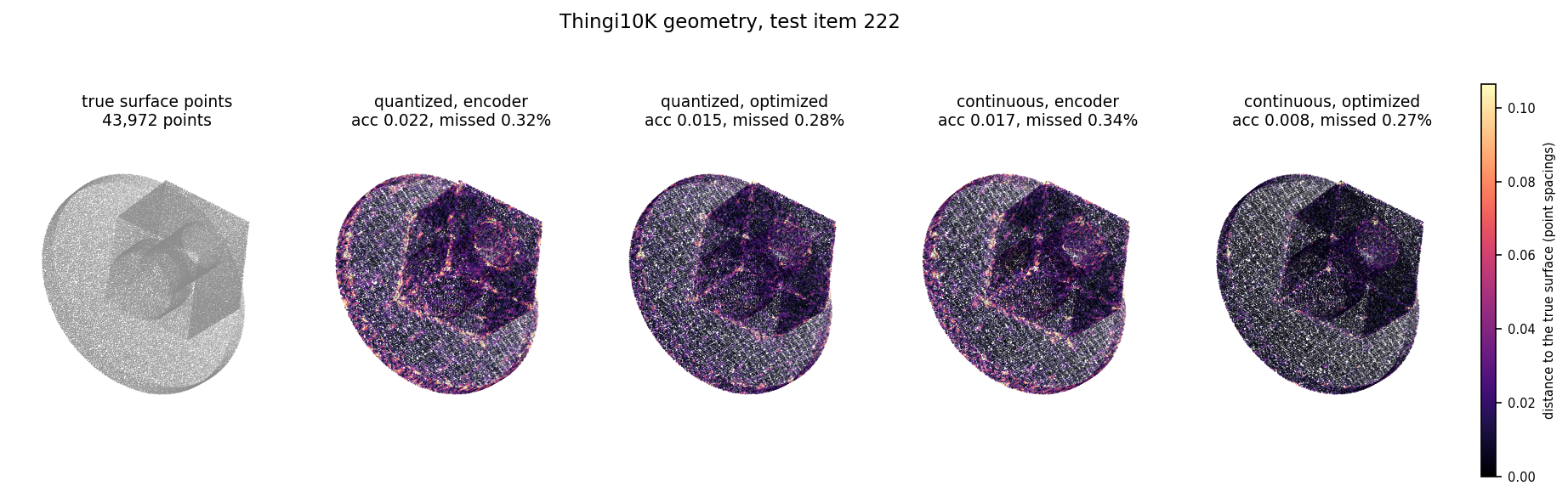}
    \caption{Thingi10K, test item 222}
    \label{fig:ls-geometry-thingi10k}
  \end{subfigure}
  \par\medskip
  \begin{subfigure}{\textwidth}
    \centering
    \includegraphics[width=0.95\textwidth,height=0.19\textheight,keepaspectratio]{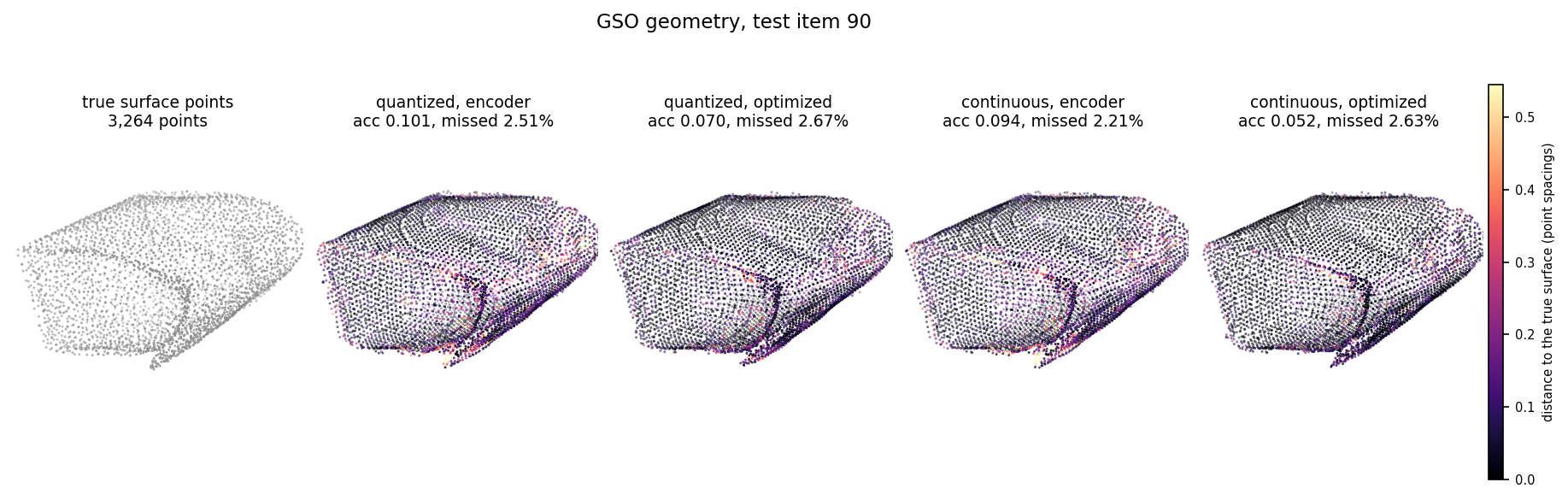}
    \caption{GSO, test item 90}
    \label{fig:ls-geometry-gso}
  \end{subfigure}
  \par\medskip
  \begin{subfigure}{\textwidth}
    \centering
    \includegraphics[width=0.95\textwidth,height=0.19\textheight,keepaspectratio]{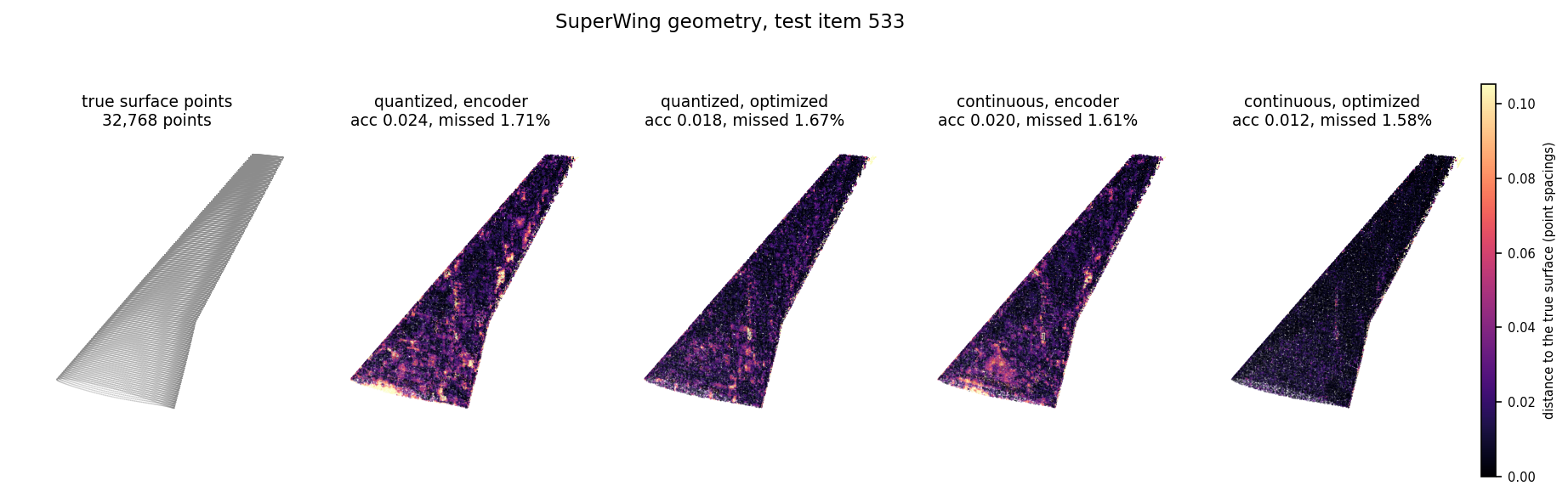}
    \caption{SuperWing, test item 533}
    \label{fig:ls-geometry-superwing}
  \end{subfigure}
  \caption{Geometry: one test item per dataset, decoded by Ariadne from the four latents of \cref{app:latent-settings}. Left: the true surface points. Then the decoded surface samples colored by their distance to the true surface, in point spacings, on one shared scale. Continued on the next page.}
  \label{fig:ls-geometry}
\end{figure}

\begin{figure}[p]
  \ContinuedFloat
  \centering
  \begin{subfigure}{\textwidth}
    \centering
    \includegraphics[width=0.95\textwidth,height=0.19\textheight,keepaspectratio]{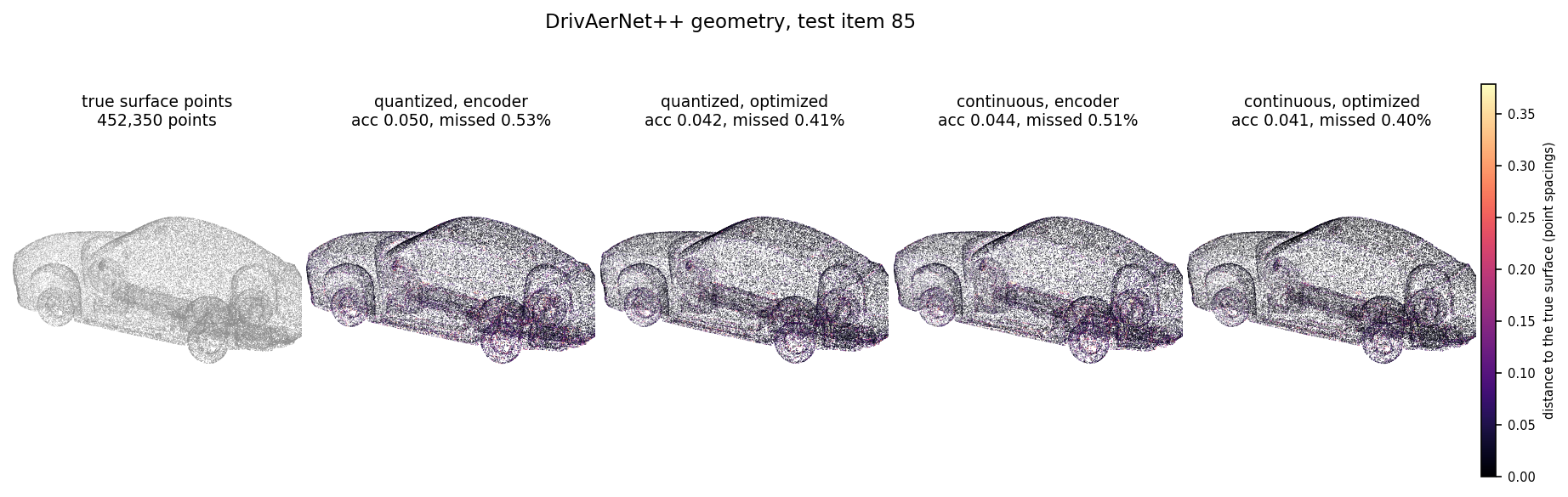}
    \caption{DrivAerNet++, test item 85}
    \label{fig:ls-geometry-drivaernet}
  \end{subfigure}
  \par\medskip
  \begin{subfigure}{\textwidth}
    \centering
    \includegraphics[width=0.95\textwidth,height=0.19\textheight,keepaspectratio]{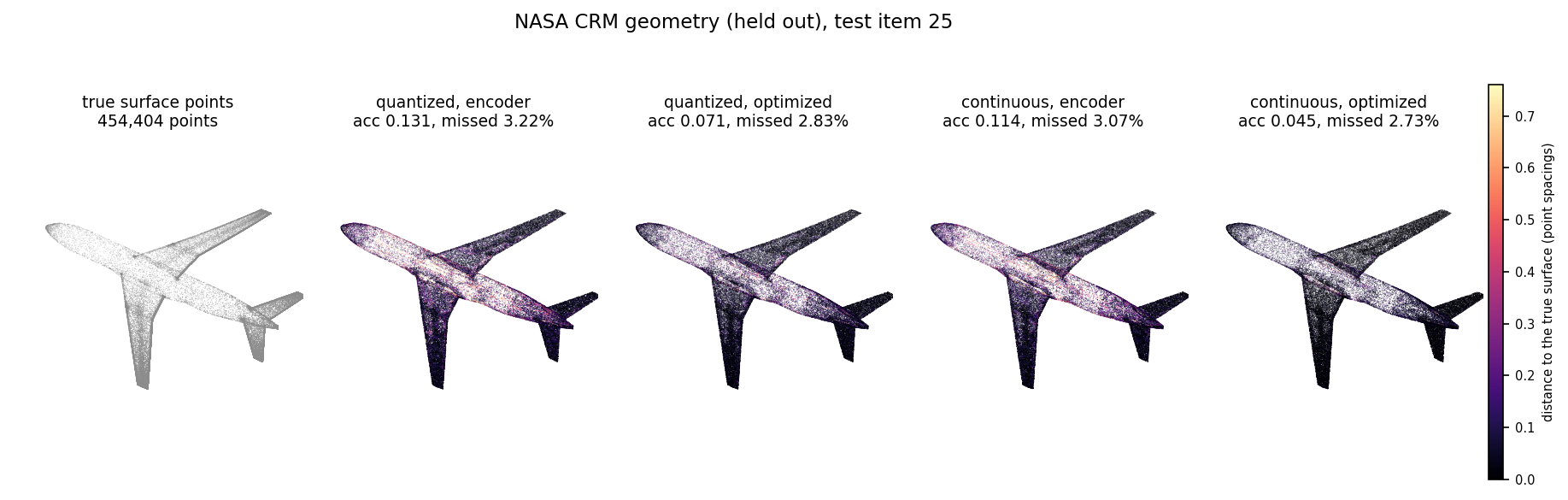}
    \caption{NASA CRM (held out), test item 25}
    \label{fig:ls-geometry-nasa_crm}
  \end{subfigure}
  \caption[]{Geometry (continued).}
\end{figure}

\clearpage

\end{document}